\pdfoutput=1
\documentclass[10pt,twocolumn,letterpaper]{article}
\usepackage[T1]{fontenc}

\usepackage[pagenumbers]{cvpr}

\usepackage{caption}

\newcommand{\tabfont}{\fontsize{7.5}{9}\selectfont}

\makeatletter
\renewcommand\paragraph{\@startsection{paragraph}{4}{\z@}{.5ex \@plus .5ex \@minus .2ex}{-1em}{\normalfont\normalsize\bfseries}}
\makeatother

\makeatletter
\let\suppcvprsection\cvprsection
\let\suppcvprsubsection\cvprsubsection
\let\suppparagraph\paragraph
\let\suppnormalsize\normalsize
\makeatother
\newlength{\suppTFS}
\newlength{\suppDTFS}
\newlength{\suppFS}
\newlength{\suppDFS}
\newlength{\suppITS}
\newlength{\suppACS}
\newlength{\suppBCS}
\newcount\suppDTN \suppDTN=\value{dbltopnumber}

\makeatletter
\def\cvprsection{\@startsection {section}{1}{\z@}{-7pt plus -2pt minus -1pt}{4pt} {\large\bf}}
\def\cvprsubsection{\@startsection {subsection}{2}{\z@}{-6pt plus -2pt minus -1pt}{3pt} {\elvbf}}
\renewcommand\paragraph{\@startsection{paragraph}{4}{\z@}{.2ex \@plus .2ex \@minus .1ex}{-1em}{\normalfont\normalsize\bfseries}}
\g@addto@macro\normalsize{%
  \setlength\abovedisplayskip{4pt plus 2pt minus 2pt}\setlength\belowdisplayskip{4pt plus 2pt minus 2pt}%
  \setlength\abovedisplayshortskip{2pt plus 1pt}\setlength\belowdisplayshortskip{2pt plus 1pt}}
\makeatother
\usepackage{enumitem}
\setlist[itemize]{nosep,leftmargin=1.2em}
\usepackage{booktabs}
\usepackage{multirow}
\usepackage{array}
\usepackage{amsmath,amssymb,mathtools}
\usepackage{graphicx}
\usepackage{xcolor}
\usepackage{tikz}
\usetikzlibrary{arrows.meta,positioning,fit,calc,backgrounds}
\usepackage{pgfplots}
\pgfplotsset{compat=1.17}
\usepackage{microtype}
\usepackage{xspace}
\usepackage{algorithm}
\usepackage{algpseudocode}
\usepackage[most]{tcolorbox}
\usepackage{placeins}

\definecolor{cvprblue}{rgb}{0.21,0.49,0.74}
\usepackage[pagebackref,breaklinks,colorlinks,allcolors=cvprblue]{hyperref}
\pdftrailerid{}
\hypersetup{pdftitle={The Camera Changes the Image, Not the Physics: Learning Robot Policies from View-Independent Consequences},pdfauthor={Tuan Van Vo, Anamika J H, Ian Reid},pdfsubject={},pdfkeywords={},pdfcreator={},pdfproducer={}}

\definecolor{baseC}{RGB}{140,140,140}
\definecolor{bcC}{RGB}{98,155,206}
\definecolor{bcxC}{RGB}{42,127,98}
\definecolor{oursC}{RGB}{210,112,32}
\definecolor{oursA}{RGB}{232,170,110}
\definecolor{cnC}{RGB}{70,130,85}
\definecolor{nvC}{RGB}{110,100,170}
\colorlet{vidC}{cvprblue}

\newcommand{\method}{ViCoL\xspace}
\newcommand{\pizero}{$\pi_0$\xspace}
\newcommand{\sg}{\operatorname{sg}}

\newcommand{\up}[1]{\,{\scriptsize\textcolor{green!50!black}{(+#1)}}}

\makeatletter
\newcommand{\supptoc}{\@starttoc{toc}}
\newcommand{\tocdepthmark}[1]{\immediate\write\@auxout{\string\@writefile{toc}{\string\setcounter{tocdepth}{#1}}}}
\newcommand{\suppsetup}{%
  \clearpage
  \let\cvprsection\suppcvprsection
  \let\cvprsubsection\suppcvprsubsection
  \let\paragraph\suppparagraph
  \let\normalsize\suppnormalsize
  \normalsize
  \setlength{\textfloatsep}{\suppTFS}%
  \setlength{\dbltextfloatsep}{\suppDTFS}%
  \setlength{\floatsep}{\suppFS}%
  \setlength{\dblfloatsep}{\suppDFS}%
  \setlength{\intextsep}{\suppITS}%
  \setlength{\abovecaptionskip}{\suppACS}%
  \setlength{\belowcaptionskip}{\suppBCS}%
  \setcounter{dbltopnumber}{\the\suppDTN}%
  \setlist[itemize]{}%
  \widowpenalty=10000
  \clubpenalty=10000
  \renewcommand{\dblfloatpagefraction}{0.8}%
  \setcounter{section}{0}%
  \setcounter{table}{0}%
  \setcounter{figure}{0}%
  \setcounter{equation}{0}%
  \setcounter{algorithm}{0}%
  \setcounter{footnote}{0}%
  \renewcommand{\thesection}{\Alph{section}}%
  \renewcommand{\thetable}{S\arabic{table}}%
  \renewcommand{\thefigure}{S\arabic{figure}}%
  \renewcommand{\theequation}{S\arabic{equation}}%
  \renewcommand{\thealgorithm}{S\arabic{algorithm}}%
  \renewcommand{\theHsection}{supp.\Alph{section}}%
  \renewcommand{\theHtable}{supp.\arabic{table}}%
  \renewcommand{\theHfigure}{supp.\arabic{figure}}%
  \renewcommand{\theHequation}{supp.\arabic{equation}}%
  \providecommand{\theHalgorithm}{}%
  \renewcommand{\theHalgorithm}{supp.\arabic{algorithm}}%
  \renewcommand{\theHfootnote}{supp.\arabic{footnote}}%
  \renewcommand\numberline[1]{##1\hskip1em}%
  \setcounter{tocdepth}{2}%
}
\makeatother

\title{The Camera Changes the Image, Not the Physics:\\Learning Robot Policies from View-Independent Consequences}

\author{Tuan Van Vo$^{1,*}$\qquad Anamika J H$^{1}$\qquad Ian Reid$^{1}$\\
$^{1}$Mohamed bin Zayed University of Artificial Intelligence\\
{\small $^{*}$Corresponding author: {\tt Tuan.Vo@mbzuai.ac.ae}\qquad Project page: \href{https://vovantuan1999a.github.io/vicol-project/}{\tt vovantuan1999a.github.io/vicol-project}}}

\begin{document}
\tocdepthmark{-10}
\twocolumn[{%
\renewcommand\twocolumn[1][]{#1}%
\maketitle
\vspace{-10mm}
\begin{center}
\captionsetup{type=figure}
\includegraphics[width=0.89\textwidth]{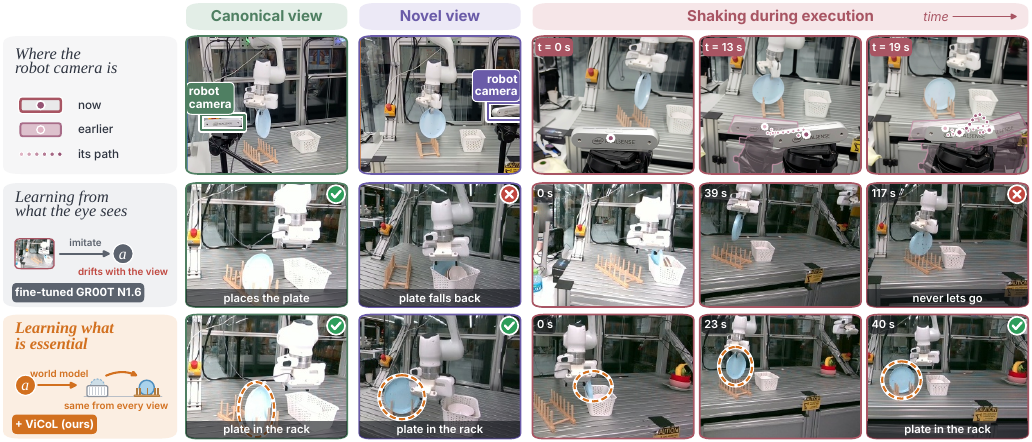}
\vspace{0mm}
\captionof{figure}{\textbf{A moving camera changes what the policy sees, but not what its actions do to the scene, and \method (View-independent Consequence Learning) learns from the latter.}
Top: the real robot with its third-person camera at the canonical pose, at a novel pose, and shaking during execution (copies and dots: where the camera was earlier). Below: what this camera shows two policies on the plate task. The fine-tuned GR00T~N1.6 imitates demonstrated actions from the image, so its actions drift once the view changes. With \method, the same policy is judged on the consequence of its own actions (dashed: the plate), which a video world model predicts and which is the same from every view. Neither policy saw a novel or moving camera in training.}
\label{fig:realworld}
\end{center}%
\vspace{-1.5mm}
}]

\begin{abstract}
Move the camera away from its training view, and a robot policy often fails, although the task has not changed. The move changes what the policy sees, not what its actions do to the scene. Existing methods treat this failure as a problem of perception. They imitate rendered views, re-render the test image, or align features and actions across views or with 3D geometry, but none judges whether the policy's own action is still correct under a novel view. Our key idea is to judge actions by the \emph{consequence of an action}, \ie what it does to the scene, which is the same from every view. Surprisingly, we observe that an action-conditioned video world model trained only on canonical views still predicts this consequence faithfully under novel views, so its predictions can supervise the policy under views the model has never seen. Based on this, we propose \textbf{\method} (\textbf{V}iew-\textbf{i}ndependent \textbf{Co}nsequence \textbf{L}earning). A Consequence Teacher pools the world model's predictions across cameras into a view-independent consequence, and a Consequence Critic learns to predict it from the state and action alone. The frozen critic then judges each action the policy proposes by its consequence, and the policy learns to produce the demonstrated consequence from the canonical view and from a second training view of the same state. Only the policy runs at test time. On 24 RoboCasa tasks, \method makes Diffusion Policy, \pizero and GR00T~N1.6 more robust to novel views than imitation on the same training views, without losing canonical success. \method also outperforms prior approaches built for camera changes under novel views. On a real robot, it raises success several-fold on three challenging multi-step tasks, with a moved camera and while the camera shakes. Beyond camera changes, it also raises success under all seven perturbation types of LIBERO-Plus. Our analysis shows that \method keeps the policy's actions consistent across views. These results suggest that policies become more robust to novel views when they learn what their actions do, not how the scene looks.
\vspace*{-12pt}
\end{abstract}

\section{Introduction}
\label{sec:intro}

{\small\raggedleft
\textit{``What is essential is invisible to the eye.''}\\
--- Antoine de Saint-Exup\'ery, \textit{The Little Prince}\par}
\vspace{0.2\baselineskip}

Robot policies are usually trained with cameras at fixed, canonical poses. Moving a camera to a novel view changes only the image, not what an action does to the scene, yet the policy often fails~\cite{pang2025reviwo}. Even large pretrained policies, from Vision-Language-Action (VLA) models~\cite{black2024pi0,bjorck2025groot,kim2024openvla} to world action models that jointly predict video and actions~\cite{kim2026cosmospolicy,xwam2026}, then issue a different action for the same physical state~\cite{pang2025reviwo,jeong2026vila}. On RoboCasa~\cite{nasiriany2024robocasa}, random 6-DoF camera shifts markedly reduce the success of GR00T~N1.6~\cite{bjorck2025groot}, \pizero~\cite{black2024pi0}, Cosmos-Policy~\cite{kim2026cosmospolicy} and X-WAM~\cite{xwam2026} (\cref{fig:teaser}).

Existing methods treat this failure as a problem of perception. They augment demonstrations with rendered views~\cite{tian2025vista,chen2024roviaug,gottam2026infinova}, re-render the test image to the canonical view~\cite{heo2026anycamvla,park2026gsvla}, or align features and actions across views~\cite{pang2025reviwo,jeong2026vila,huang2026crossview} or with 3D geometry~\cite{li2026spatialforcing}. All learn only from the demonstrated action, and none judges whether the policy's own action is still correct under a novel view.

We argue that what is essential is neither the image nor the demonstrated action, but the \emph{consequence of an action}, \ie what it does to the scene. The consequence is invisible in any single image, yet a door closed by $30^\circ$ is closed by $30^\circ$ from every camera. The camera changes the image, not the physics, so the consequence is the same from every view and can judge any action the policy proposes.

Judging the policy's own actions needs their consequences, but these actions were never executed, so no outcome is recorded. Action-conditioned video world models predict the future scene after any action~\cite{yang2024unisim,zhu2025irasim,guo2026ctrlworld}, yet they are trained on the same views as the policy. If their predictions changed with the camera as the policy's actions do, they would pass this bias on. Hence our first question: \textbf{does an action-conditioned video world model trained only on canonical views still predict what an action does to the scene when the camera moves?} (RQ1). Surprisingly, it does, while policies trained on the same views fail. Under novel views, its rollouts stay faithful to the real outcome (\cref{sec:wm_exp}). The reason is its input. The world model is conditioned on the action, which no camera changes, so its future is tied to the motion, whereas a policy reads the image, which every camera changes. Joint video--action models learn this link on the training cameras and lose more fidelity under novel views (\cref{tab:prediction}).

RQ1 tells us that the signal exists. Yet a predicted video still shows the consequence through one camera, and it does not say whether an action is right. This raises our second question: \textbf{can a policy become robust to novel views by learning what its own actions do, instead of imitating the demonstrated action?} (RQ2).

\definecolor{jvaC}{RGB}{128,100,178}
\begin{figure}[t]
\centering
\begin{tikzpicture}
\begin{axis}[
  width=\columnwidth, height=0.74\columnwidth,
  xmin=10, xmax=92, ymin=0, ymax=75,
  xtick={10,20,30,40,50,60,70,80,90}, ytick={0,10,20,30,40,50,60,70},
  xlabel={Canonical-view success (\%)}, ylabel={Novel-view success (\%)},
  xlabel style={font=\small\bfseries}, ylabel style={font=\small\bfseries},
  tick label style={font=\scriptsize},
  axis lines=left, axis line style={line width=0.8pt},
  grid=major, grid style={dashed, gray!25},
  legend style={font=\scriptsize, at={(0.03,0.995)}, anchor=north west, draw=gray!50, rounded corners=1pt,
                row sep=0pt, inner sep=2pt},
  legend cell align=left,
  clip=false]
\addlegendimage{only marks, mark=*, mark size=3pt, mark options={fill=gray!40, draw=black!70}}
\addlegendentry{Pretrained policy}
\addlegendimage{only marks, mark=*, mark size=3pt, mark options={fill=bcC, draw=black!80}}
\addlegendentry{+ imitation fine-tuned}
\addlegendimage{only marks, mark=*, mark size=3pt, mark options={fill=oursC, draw=black}}
\addlegendentry{+ \method}
\addlegendimage{only marks, mark=diamond*, mark size=3.6pt, mark options={fill=jvaC, draw=black!80}}
\addlegendentry{Joint video--action generation}

\draw[-{Latex[length=1.3mm, width=1.5mm]}, line width=1.1pt, bcC, dash pattern=on 1.6pt off 0.9pt, shorten <=0pt, shorten >=3.7pt]
  (axis cs:64.72,48.33) -- (axis cs:70.14,47.36);
\addplot[only marks, mark=triangle*, mark size=4.2pt, mark options={fill=bcC, draw=black!80}, forget plot]
  coordinates {(70.14,47.36)};

\draw[-{Latex[length=2.2mm, width=1.9mm]}, line width=1.1pt, bcC, dashed, shorten <=5pt, shorten >=6pt]
  (axis cs:23.8,9.3) -- (axis cs:42.01,14.58);

\draw[-{Latex[length=2.6mm, width=2.2mm]}, line width=1.5pt, oursC, shorten <=5pt, shorten >=7pt]
  (axis cs:70.14,47.36) -- (axis cs:71.1,60.3);
\addplot[only marks, mark=triangle*, mark size=4.2pt, mark options={fill=gray!40, draw=black!70}, forget plot]
  coordinates {(64.72,48.33)};
\addplot[only marks, mark=triangle*, mark size=4.2pt, mark options={fill=oursC, draw=black}, forget plot]
  coordinates {(71.1,60.3)};
\node[font=\small\bfseries, anchor=north] at (axis cs:68.0,42.9) {GR00T N1.6};
\node[draw=gray!50, rounded corners=2pt, fill=white, font=\scriptsize, align=left, anchor=south west, inner sep=2.5pt]
  at (axis cs:57.5,64.0) {$\boldsymbol{\Delta}$\,\textbf{canonical} $+1.0$\\ $\boldsymbol{\Delta}$\,\textbf{novel view} $+12.9$};

\draw[-{Latex[length=2.6mm, width=2.2mm]}, line width=1.5pt, oursC, shorten <=5pt, shorten >=7pt]
  (axis cs:42.01,14.58) -- (axis cs:51.7,39.2);
\addplot[only marks, mark=*, mark size=3.6pt, mark options={fill=gray!40, draw=black!70}, forget plot]
  coordinates {(23.8,9.3)};
\addplot[only marks, mark=*, mark size=3.6pt, mark options={fill=bcC, draw=black!80}, forget plot]
  coordinates {(42.01,14.58)};
\addplot[only marks, mark=*, mark size=3.6pt, mark options={fill=oursC, draw=black}, forget plot]
  coordinates {(51.7,39.2)};
\node[font=\small\bfseries, anchor=north] at (axis cs:42.2,11.6) {$\boldsymbol{\pi_0}$};
\node[draw=gray!50, rounded corners=2pt, fill=white, font=\scriptsize, align=left, anchor=north west, inner sep=2.5pt]
  at (axis cs:53.6,35.6) {$\boldsymbol{\Delta}$\,\textbf{canonical} $+9.7$\\ $\boldsymbol{\Delta}$\,\textbf{novel view} $+24.6$};

\draw[-{Latex[length=2.6mm, width=2.2mm]}, line width=1.5pt, oursC, shorten <=5pt, shorten >=7pt]
  (axis cs:16.25,7.64) -- (axis cs:28.89,31.11);
\addplot[only marks, mark=square*, mark size=3.0pt, mark options={fill=gray!40, draw=black!70}, forget plot]
  coordinates {(16.25,7.64)};
\addplot[only marks, mark=square*, mark size=3.0pt, mark options={fill=oursC, draw=black}, forget plot]
  coordinates {(28.89,31.11)};
\node[font=\small\bfseries, anchor=north west, inner sep=1pt] at (axis cs:11.0,4.9) {Diffusion Policy};
\node[draw=gray!50, rounded corners=2pt, fill=white, font=\scriptsize, align=left, anchor=south, inner sep=2.5pt]
  at (axis cs:28.9,33.6) {$\boldsymbol{\Delta}$\,\textbf{canonical} $+12.6$\\ $\boldsymbol{\Delta}$\,\textbf{novel view} $+23.5$};

\addplot[only marks, mark=diamond*, mark size=4.4pt, mark options={fill=jvaC, draw=black!80}, forget plot]
  coordinates {(58.19,20.42) (78.5,52.1)};
\node[font=\scriptsize\bfseries, anchor=north] at (axis cs:58.19,17.6) {Cosmos-Policy};
\node[font=\scriptsize\bfseries, anchor=west] at (axis cs:80.6,52.1) {X-WAM};
\end{axis}
\end{tikzpicture}
\caption{\small \textbf{Learning view-independent consequences makes policies more robust to novel views without losing canonical success.}
Success on 24 RoboCasa tasks with canonical cameras ($x$) and under novel views ($y$). Pretrained policies (gray) and joint video--action models (purple) lose success under novel views, and imitation fine-tuning on the same canonical and rendered training views (blue) mostly raises canonical success. \method (orange) raises both on all three backbones ($\Delta$: change along each arrow).}
\label{fig:teaser}
\end{figure}
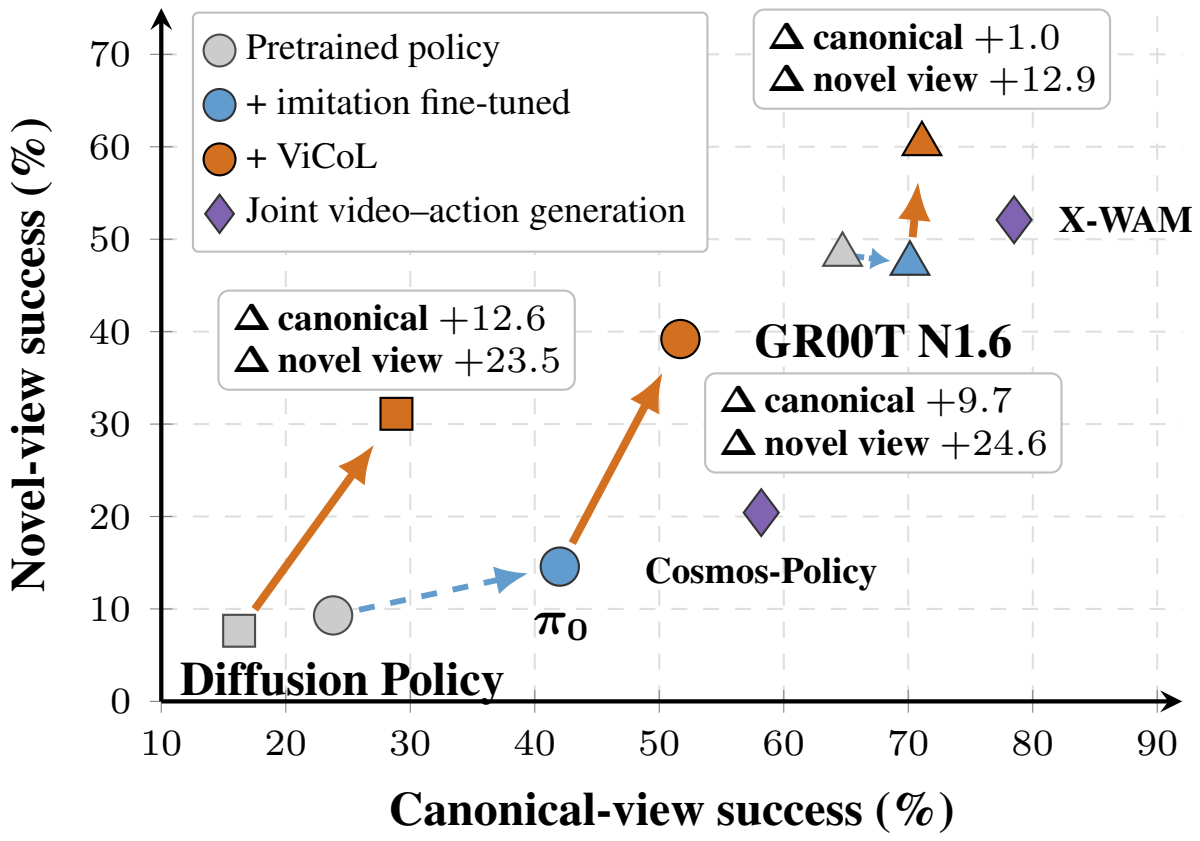

\begin{figure*}[t]
  \centering
  \includegraphics[width=0.92\textwidth]{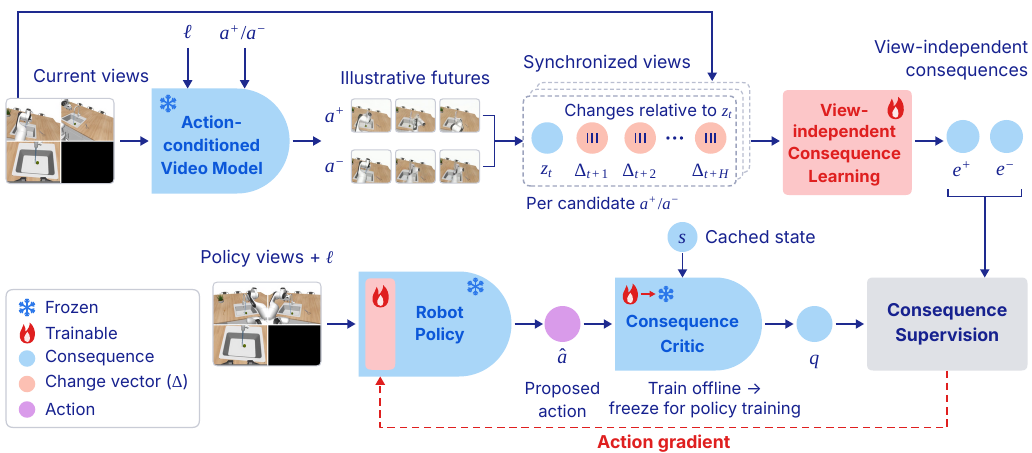}
  \vspace{0.9mm}
  \caption{\small \textbf{\method judges the policy's own actions by consequences that are the same from every camera.}
  A frozen action-conditioned video model predicts futures under the demonstrated action $a^+$ and an alternative $a^-$, which are encoded across synchronized views into view-independent consequences $e^+,e^-$. A Consequence Critic fitted to these targets is frozen and maps the policy's proposed actions to consequences $q$, whose supervision reaches the trainable policy layers (pink box) through the critic's action input.}
  \label{fig:framework}
\end{figure*}

We answer with \textbf{\method} (\cref{fig:framework}) in three steps. First, a Consequence Teacher removes the camera by pooling predicted futures across cameras into a consequence that agrees across views and separates the demonstrated action from an alternative. Second, a Consequence Critic removes the need for video, predicting it from the state and action alone. Third, the frozen critic judges the policy's own actions from two training views, and trains the policy to produce the demonstrated consequence from both. The policy is thus judged from every view by a view-independent signal. The second view is never imitated, and only the policy runs at test time.

A natural concern is that the gain comes from more training. It does not. Imitation on the same training views levels off early, whereas learning consequences from the same checkpoint lifts novel-view success well above it (\cref{fig:curves}). Our contributions are (i) the finding that action-conditioned video prediction trained only on canonical views stays faithful under novel views, (ii) \method, which turns these predictions into view-independent consequences that judge the policy's own actions, and (iii) evidence that \method makes three pretrained policies more robust to novel views than every prior approach we compare, without losing canonical success (\cref{tab:main}), and raises real-robot success several-fold with a moved or shaking camera (\cref{fig:realworld,fig:realworld_bars}).

\section{Related Work}
\label{sec:related}

\paragraph{Viewpoint-robust robot learning.}
Imitation-learning policies~\cite{florence2021ibc,mandlekar2021robomimic,chi2023diffusionpolicy,zhao2023act} and VLA models~\cite{kim2024openvla,black2024pi0,bjorck2025groot} are trained with fixed cameras, and camera perturbations cost them much of their success~\cite{pumacay2024colosseum,fei2026liberoplus,nakura2026empirical}. Existing methods follow four directions. (i) Novel-view synthesis adds rendered views to the demonstrations~\cite{tian2025vista,chen2024roviaug,wang2026gensplat,gottam2026infinova,vasudevan2025vantage}, so every new view becomes an action target. (ii) Test-time re-rendering converts each test image back to the training view~\cite{heo2026anycamvla,gu2026vistabot,park2026gsvla}, so the robustness lives in a synthesis model. (iii) Cross-view alignment learns view-invariant latents~\cite{sermanet2018tcn,pang2025reviwo,seo2023mvmwm,yuan2024maniwhere} or aligns latent actions~\cite{jeong2026vila} and action outputs~\cite{huang2026crossview,huang2026scvc,zhang2026ocvlapp}, and camera-aware policies take camera poses as input~\cite{han2026versacamvla,li2026camvla}. (iv) 3D approaches use depth~\cite{ze2024dp3,ke2024diffuseractor,li2025manivid3d} or align 2D features with a 3D foundation model~\cite{li2026spatialforcing}. All four learn only from the demonstrated action, and alignment never judges the generated action, so two views can agree on a wrong one. \method supervises the policy's own actions with a signal shared by every camera.

\paragraph{World models and learned critics.}
Action-conditioned world models predict the outcome of robot commands~\cite{finn2016physical,babaeizadeh2018sv2p,yang2024unisim,zhu2025irasim,assran2025vjepa2}. DreamGen labels language-conditioned futures with an inverse dynamics model as demonstrations~\cite{jang2025dreamgen}, other systems fine-tune policies on multi-view rollouts~\cite{guo2026ctrlworld,xu2026univiewvla}, and policies build world modeling in by joint prediction of frames and actions~\cite{huang2026a2world,kim2026cosmospolicy,li2025uva,zhu2025uwm,pan2026selfwam,yuan2026fastwam,qiu2026vid2wam,zhou2026tau0wm} or distill predictive representations, tracks and flow~\cite{hu2025vpp,zheng2025flare,zhao2026frappe,fang2026pfd,ma2026foretime,vuong2026world2act,bharadhwaj2024track2act,xu2024im2flow2act}. These futures live in the pixels or features of the training cameras, and conditioning does not guarantee they depend on the action~\cite{chen2026worldecho}. We use the world model only to learn a view-independent consequence, never at test time.

Reinforcement learning instead scores the actions a policy generates~\cite{ren2025dppo,zhang2025reinflow}, also inside world models~\cite{zhu2025wmpo,jiang2026wovr,worldgymnast2026}, but needs a reward and camera-dependent critics. The critic of \method is learned offline from view-independent consequences and needs neither.

\section{Method}
\label{sec:method}

\subsection{Overview}
\label{sec:overview}

\method asks the policy's actions to have the same \emph{consequence}, \ie to change the scene in the same way, whichever camera observes it (\cref{fig:framework}). It learns the consequence from an action-conditioned video world model and transfers it into a pretrained flow-matching policy $\pi_\theta$. Given synchronized observations $\mathcal{O}_t=\{o_t^v\}_{v\in\mathcal V}$ from the robot's cameras, an instruction $\ell$, a demonstrated control sequence $\mathbf U^{+}$ and an alternative sequence $\mathbf U^{-}$ from another demonstration of the same task, \method is trained in three stages:
\begin{equation}
\begin{aligned}
&\text{(1) World model:} && \widetilde{\mathcal O}^{k}\sim W_\phi(\cdot\mid \mathcal O_t,\ell,\mathbf U^{k}),\\
&\text{(2) Consequence:} && \mathbf e^{k}=T_\psi(\widetilde{\mathcal O}^{k}),\ \ C_\chi(\mathbf s,\mathbf a^{k})\approx\mathbf e^{k},\\
&\text{(3) Policy:} && \theta^\star=\arg\min\nolimits_\theta\ \mathcal L_{\text{\method}}(\theta;C_\chi),
\end{aligned}
\label{eq:stages}
\end{equation}
with $k\in\{+,-\}$. The world model predicts the future $\widetilde{\mathcal O}^{k}$ of each candidate (\cref{sec:wm}), a Consequence Teacher $T_\psi$ turns it into a view-independent consequence $\mathbf e^{k}$, and a Consequence Critic $C_\chi$ predicts this consequence from a state descriptor $\mathbf s$ and the action chunk $\mathbf a^{k}$ of $\mathbf U^{k}$ (\cref{sec:learn}). The frozen critic then supervises the actions that the policy proposes itself (\cref{sec:onpath}), and only the policy is used at inference.

\begin{figure*}[t]
  \centering
  \includegraphics[width=0.92\textwidth]{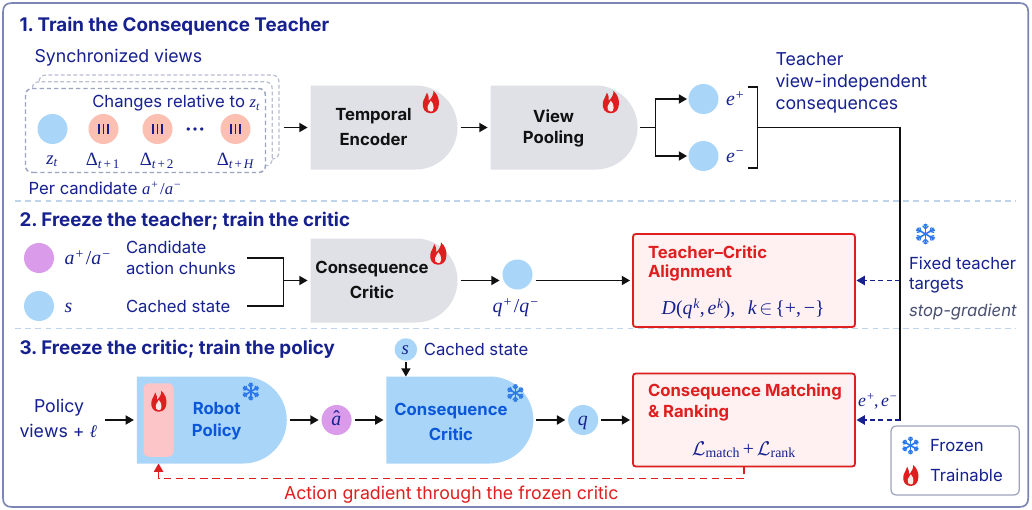}
  \vspace{1.9mm}
  \caption{\small \textbf{View-independent consequence learning in three steps.}
(1) The Consequence Teacher encodes the current descriptor $z_t$ and the predicted changes $\Delta_{t+1..t+H}$ of every view and pools the views into consequences $e^+,e^-$. (2) With the teacher frozen, the Consequence Critic maps a state $s$ and a candidate action chunk to $q^\pm$, aligned with the teacher targets. (3) With the critic frozen, the policy's proposed action $\hat a$ is mapped to $q$ and supervised by matching and ranking, and the gradient reaches only the trainable policy parameters (pink box).}
  \label{fig:steps}
\end{figure*}

\subsection{Predicting Consequences with a World Model}
\label{sec:wm}

A consequence is useful only if it depends on the action. We post-train a video generator~\cite{nvidia2025cosmos} with action adapters~\cite{hu2022lora} to predict the recorded future of canonical-view demonstrations from the current observations, instruction and demonstrated controls. An instruction does not fix the exact motion, so a generator can learn to ignore the controls. To prevent this, the demonstrated controls $\mathbf U^{+}$ must explain the recorded future better than the alternative $\mathbf U^{-}$ under the same frame, instruction and noise. The frozen model predicts the future of each candidate with shared noise, giving a current descriptor $\mathbf z^v_t$ and future descriptors $\widetilde{\mathbf z}^{v,k}_{t+h}$, $h=1,\dots,H$, for every view. Post-training details are in the supplementary material (\cref{sec:s_wm_train,tab:s_wm_settings,fig:s_rollout}).

\subsection{Learning View-Independent Consequences}
\label{sec:learn}

The predicted futures are videos from particular cameras, and they describe the demonstrated and alternative actions, not those the policy will propose. A teacher removes the camera, and a critic removes the need for video (\cref{fig:steps}).

\paragraph{Consequence Teacher.}
\label{sec:teacher}
A consequence should change with the action but not with the camera. For each candidate $k$ and view $v$, the teacher reads the current descriptor followed by the predicted changes relative to it:
\begin{equation}
\begin{aligned}
\mathcal T^{v,k}&=\big(\mathbf z^v_t,\ \Delta^{v,k}_{t+1},\ \dots,\ \Delta^{v,k}_{t+H}\big),\\
\Delta^{v,k}_{t+h}&=\widetilde{\mathbf z}^{v,k}_{t+h}-\mathbf z^v_t,\\
\mathbf e^k&=\operatorname{norm}\big[G_\psi\big(P_\psi(\{F_\psi(\mathcal T^{v,k})\}_{v\in\mathcal V'})\big)\big].
\end{aligned}
\label{eq:teacher}
\end{equation}
A causal temporal encoder $F_\psi$ summarizes each view, an order-free pooling $P_\psi$ combines a subset $\mathcal V'$ of views, and a head $G_\psi$ outputs a unit-norm consequence. Consequences of the same candidate must \emph{agree across views}~\cite{sermanet2018tcn}, which makes them independent of the camera. Agreement alone is solved by ignoring the action, so the teacher must also \emph{discriminate actions}, separating $\mathbf e^{+}$ from $\mathbf e^{-}$~\cite{oord2018cpc}. A temporal objective preserves how the change unfolds.

\paragraph{Consequence Critic.}
\label{sec:critic}
The teacher needs predicted video, whereas a policy produces only actions. We freeze the teacher and train a critic $C_\chi$ to predict its consequence from a state descriptor $\mathbf s$ and an action chunk:
\begin{equation}
\begin{aligned}
  \mathbf q^{k}&=\operatorname{norm}\big(C_\chi(\mathbf s,\mathbf a^{k})\big),\\
  \mathcal L_{\mathrm{critic}}&=\textstyle\sum_{k\in\{+,-\}} D\big(\mathbf q^{k},\sg(\mathbf e^{k})\big),
\end{aligned}
  \label{eq:critic}
\end{equation}
where $D$ is a distance between unit vectors and $\sg$ stops the gradient. The critic, a differentiable model of what an action does and not a reward, also assigns each state a reliability $\rho\in[0,1]$ and is then frozen. The architecture and training settings of the teacher and critic are in \cref{sec:s_teacher} (\cref{tab:s_arch,tab:s_teacher}). \Cref{tab:s_checks} tests each link from the world model to the policy, and \cref{fig:s_critic} shows that the frozen critic points the policy toward the demonstrated action (\cref{sec:s_chain}).

\subsection{Supervising the Policy's Own Actions}
\label{sec:onpath}
\label{sec:policy}

Once the camera moves, the policy must be judged on the actions it proposes, not on demonstrated ones. Let $v_\theta(x,t\mid o)$ be the velocity field of a flow-matching policy~\cite{lipman2023flowmatching} over noisy action chunks and $\hat a(x,t,v)$ the clean chunk it implies. We run the policy's own sampler on the canonical observation $o^1$ without gradients, keep $K$ of its intermediate states, and score each of them with gradients from two training views $o^j$, $j\in\{1,2\}$, of the same scene:
\begin{equation}
\begin{aligned}
&\{(x_n,t_n)\}_{n=1}^{K}=\operatorname{sg}\big(\mathrm{Sampler}_\theta(o^1,\epsilon)\big),\\
&\mathbf q^{j}_n=\operatorname{norm}\,C_\chi\big(\mathbf s,\ \hat a(x_n,t_n,v_\theta(x_n,t_n\mid o^j))\big).
\end{aligned}
\label{eq:onpath}
\end{equation}
The consequence of each proposed action is then supervised by three terms:
\begin{equation}
\begin{aligned}
  \mathcal L^{n}_{\mathrm{match}}&=\textstyle\sum_{j}w^m\big(1-\langle\mathbf q^j_n,\mathbf e^+\rangle\big),\\
  \mathcal L^{n}_{\mathrm{rank}}&=\textstyle\sum_{j}w^r\big[\mu-\langle\mathbf q^j_n,\mathbf e^+\rangle+\langle\mathbf q^j_n,\mathbf e^-\rangle\big]_+,\\
  \mathcal L^{n}_{\mathrm{view}}&=\lambda_\times w^m\big(1-\langle\mathbf q^2_n,\sg(\mathbf q^1_n)\rangle\big)\\
  &\quad+\lambda_v\operatorname{SL1}\big(v^2_n,\sg(v^1_n)\big).
\end{aligned}
\label{eq:consequence}
\end{equation}
The matching term asks the proposed action to produce the demonstrated consequence, and the ranking term requires it to be closer to the demonstrated outcome than to a plausible alternative. The cross-view term asks for the same consequence, and a similar velocity ($\operatorname{SL1}$: smooth-$\ell_1$), from both views, and is also applied in the reverse direction with a smaller weight. The weights $w^m$ and $w^r$ scale each state by the reliability $\rho$ and by how well the teacher separates $\mathbf e^{+}$ from $\mathbf e^{-}$, and $\mathcal C$ averages the terms over sampler points and batch. Apart from the velocity agreement, its gradient reaches the policy only through the action input of the frozen critic, so no dataset action serves as a regression target. The second view $o^2$ is the other training view of the same state and is never an action target.

The policy keeps its native flow-matching imitation loss $\mathcal L_{\mathrm{BC}}$ on the canonical cameras, and the full objective is
\begin{equation}
  \mathcal L_{\text{\method}}=\mathcal L_{\mathrm{BC}}+s(u)\,\mathcal C+\mathcal A,
  \label{eq:objective}
\end{equation}
where $s(u)$ ramps in the consequence term over updates $u$ and $\mathcal A$ keeps the velocity field close to that of the initialization, so that the judged proposals stay near the actions the critic has seen. A camera changes the image, not what an action does, so only the vision encoder and the lower language layers, through which the image enters, are trained. By design, the policy learns what its own actions do from a view-independent consequence, as RQ2 asks, not by imitating the second view, and only the policy runs at test time. One full update and the policy settings are in \cref{sec:s_policy} (\cref{alg:s_update,tab:s_hparams}).

\section{Experiments}
\label{sec:experiments}

We ask four questions. (Q1) Is action-conditioned video generation reliable under novel views when trained on canonical views only? (Q2) Does \method make policies robust to novel views, versus prior approaches? (Q3) Does the gain come from consequences, and how does it change the actions? (Q4) Does \method help a real robot? Q1 answers RQ1, and Q2 to Q4 answer RQ2.

\subsection{Experimental Setup}
\label{sec:setup}

\textbf{RoboCasa simulation benchmark.} RoboCasa~\cite{nasiriany2024robocasa} has 24 kitchen tasks for a Franka Emika Panda arm, observed by two external cameras and a wrist camera at their \emph{canonical} poses $C_{\text{can}}$. We evaluate under two camera conditions. \emph{Canonical} uses $C_{\text{can}}$. \emph{Random-6D} tests novel views. It renders each test episode $e$ with all external cameras moved rigidly by a random 6-DoF offset, the translation $(r,u,f)$ and rotation $(\psi,\theta,\phi)$ in the canonical camera frame,
\begin{equation}
C_e=C_{\text{can}}\oplus\boldsymbol\delta_e,\quad \boldsymbol\delta_e=(r,u,f,\psi,\theta,\phi)_e=\boldsymbol\delta_0+\boldsymbol\epsilon_e,
\label{eq:random6d}
\end{equation}
where the base offset $\boldsymbol\delta_0$ is a large displacement drawn at random and the jitter $\boldsymbol\epsilon_e$ is Gaussian ($0.02$\,m, $2^\circ$). The wrist camera does not move, and the offset is fixed within an episode. Success is averaged over 24 tasks with 30 episodes each (720 per condition, three seeds shared by all methods), and success under Random-6D is the novel-view success. The base offsets $\boldsymbol\delta_0$ and further evaluation details are in \cref{sec:s_eval} (\cref{tab:s_offsets}).

\textbf{Training data.} Each task has 50 human-teleoperated demonstrations recorded with the canonical cameras $C_{\text{can}}$. Every demonstration also has a copy rendered from its own random 6-DoF camera pose, drawn once, kept fixed for training and never used in the Random-6D novel-view test. These two copies are the training views, 100 per task in total, and imitation baselines and prior methods are fine-tuned on both. \method trains its world model, teacher and critic on canonical demonstrations only, and uses the rendered copy only as the policy's second view $o^2$, never as an action target.

\begin{table}[t]
\centering
\small
\caption{\small \textbf{Does action conditioning improve the world model's predicted future?} Rollout errors ($\downarrow$), similarity and DreamGen Bench scores ($\uparrow$, IF: instruction following, PA: physics alignment, as \% of the recorded video's score~\cite{bai2025qwen,bansal2025videophy}). Lang.: language-only, Joint: joint video--action generation (Cosmos-Policy~\cite{kim2026cosmospolicy}), Ours: action-conditioned. Bold: best per row and view.}
\label{tab:prediction}
\tabfont
\setlength{\tabcolsep}{2pt}
\begin{tabular*}{\columnwidth}{@{\extracolsep{\fill}}lcccccc}
\toprule
 & \multicolumn{6}{c}{Same backbone for all generators: Cosmos~\cite{nvidia2025cosmos}} \\
\cmidrule(lr){2-7}
 & \multicolumn{3}{c}{Canonical view} & \multicolumn{3}{c}{Random-6D novel view} \\
\cmidrule(lr){2-4}\cmidrule(lr){5-7}
Metric & Lang. & Joint & Ours & Lang. & Joint & Ours \\
\midrule
Motion-weighted MSE $\downarrow$ & 0.0732 & 0.0693 & \textbf{0.0669} & 0.0810 & 0.0747 & \textbf{0.0711} \\
LPIPS $\downarrow$ & 0.298 & 0.235 & \textbf{0.204} & 0.300 & 0.244 & \textbf{0.186} \\
DINOv2 Sim.\ $\uparrow$ & 44.3 & 66.5 & \textbf{66.9} & 39.9 & 51.5 & \textbf{54.4} \\
SSIM $\uparrow$ & 61.1 & 52.1 & \textbf{63.9} & 64.3 & 51.9 & \textbf{65.9} \\
IF $\uparrow$ & 62.8 & 75.6 & \textbf{76.1} & 63.4 & 66.9 & \textbf{72.5} \\
PA $\uparrow$ & 41.9 & 66.1 & \textbf{66.7} & 34.1 & 48.6 & \textbf{52.1} \\
\bottomrule
\end{tabular*}
\end{table}

\definecolor{cnC}{RGB}{70,130,85}\definecolor{nvC}{RGB}{110,100,170}
\ifdefined\wmbox\else\newsavebox{\wmbox}\newlength{\imh}\fi
\setlength{\imh}{0.084\textwidth}
\newcommand{\wmi}[1]{{\setlength{\fboxsep}{0pt}\setlength{\fboxrule}{0.4pt}\fcolorbox{black!30}{white}{\includegraphics[height=\dimexpr\imh-0.8pt\relax]{fig/wm_rollouts/#1}}}}
\newcommand{\wmo}[1]{{\setlength{\fboxsep}{0pt}\setlength{\fboxrule}{0.9pt}\fcolorbox{oursC}{white}{\includegraphics[height=\dimexpr\imh-1.8pt\relax]{fig/wm_rollouts/#1}}}}
\newcommand{\wml}[2]{\rotatebox{90}{\parbox{\imh}{\centering\scriptsize\bfseries #1\\[-1pt] #2}}}
\begin{figure*}[t]
\centering
\sbox{\wmbox}{\footnotesize%
\setlength{\tabcolsep}{1pt}%
\renewcommand{\arraystretch}{1.0}%
\begin{tabular}{@{}m{30pt}*{4}{>{\centering\arraybackslash}m{\imh}}@{\hspace{15pt}}m{15pt}*{4}{>{\centering\arraybackslash}m{0.9167\imh}}@{}}
\multicolumn{5}{c}{\small\textbf{Simulation (RoboCasa)}}
& & \multicolumn{4}{c}{\small\textbf{Real robot (Franka Research 3)}}\\[-1pt]
\multicolumn{5}{c}{``turn off the sink faucet'' (novel view)}
& & \multicolumn{4}{@{}>{\centering\arraybackslash}p{\dimexpr3.667\imh+6pt\relax}@{}}{``pick up the blue plate from the white basket\par and place it in the dish rack''}\\[1pt]
& $t=1$\,s & $t=2$\,s & $t=4$\,s & $t=8$\,s & & grasp & lift & place & release\\[1pt]
\wml{\textcolor{nvC}{novel view}}{Ground truth} & \wmi{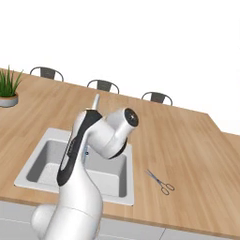} & \wmi{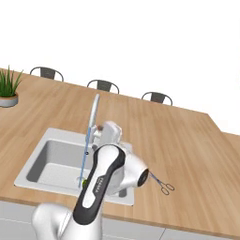} & \wmi{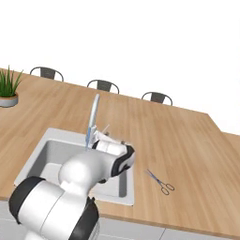} & \wmi{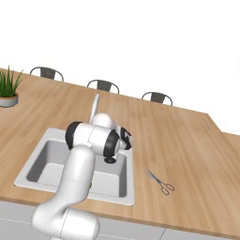}
& \wml{Observed}{\textcolor{cnC}{canonical}} & \wmi{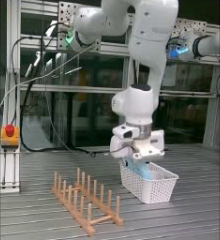} & \wmi{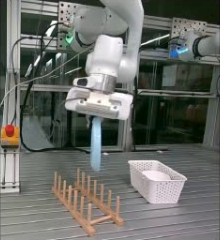} & \wmi{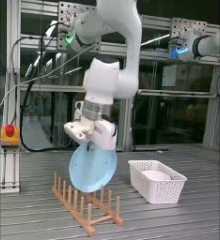} & \wmi{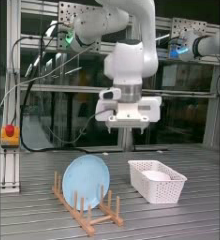}\\[1pt]
\wml{\textcolor{nvC}{novel view}}{Language-only} & \wmi{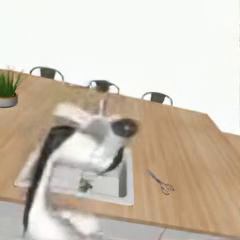} & \wmi{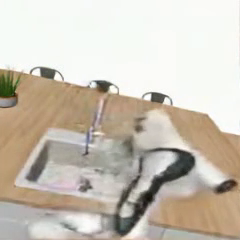} & \wmi{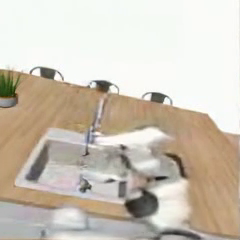} & \wmi{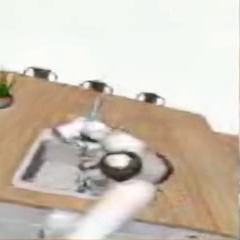}
& \wml{\textcolor{oursC}{Ours}}{\textcolor{cnC}{canonical}} & \wmo{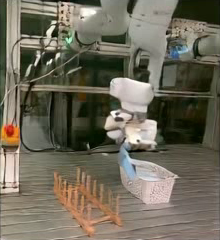} & \wmo{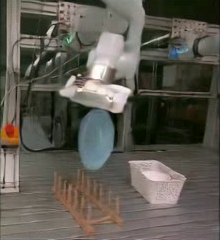} & \wmo{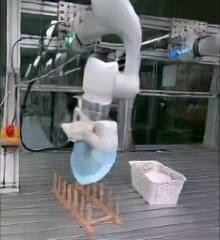} & \wmo{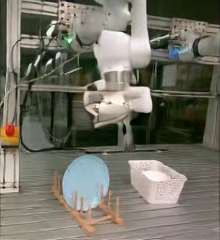}\\[1pt]
\wml{\textcolor{nvC}{novel view}}{Cosmos-Policy (joint)} & \wmi{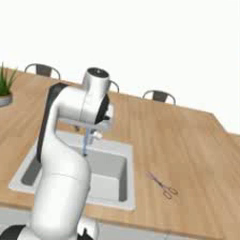} & \wmi{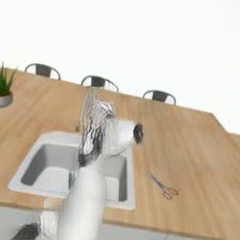} & \wmi{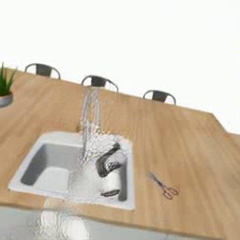} & \wmi{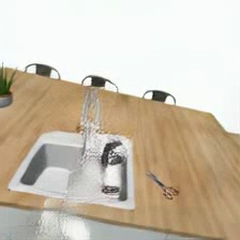}
& \wml{Observed}{\textcolor{nvC}{novel view}} & \wmi{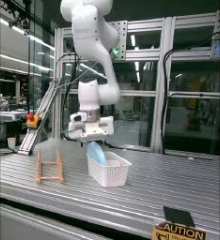} & \wmi{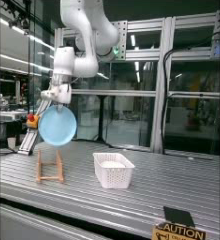} & \wmi{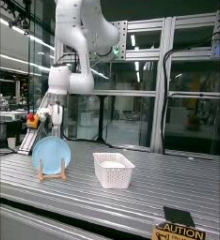} & \wmi{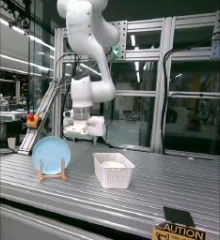}\\[1pt]
\wml{\textcolor{nvC}{novel view}}{\textcolor{oursC}{Ours}} & \wmo{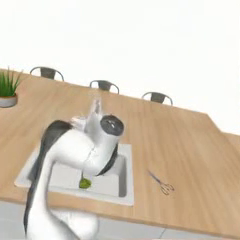} & \wmo{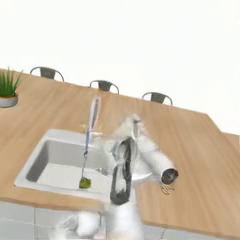} & \wmo{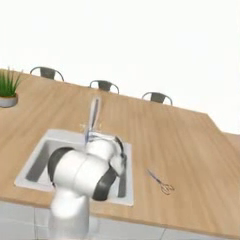} & \wmo{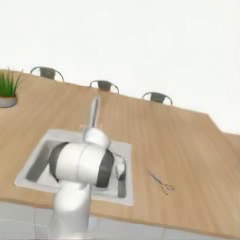}
& \wml{\textcolor{oursC}{Ours}}{\textcolor{nvC}{novel view}} & \wmo{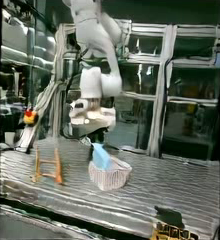} & \wmo{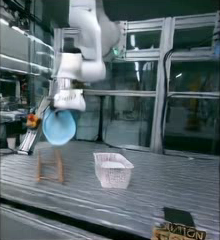} & \wmo{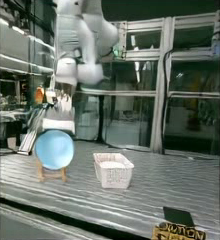} & \wmo{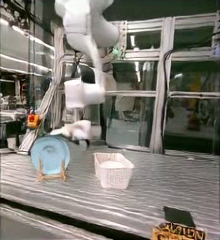}
\end{tabular}}%
\leavevmode\rlap{\hspace{\dimexpr 46pt+4\imh\relax}\textcolor{black!35}{\vrule width 0.5pt height \ht\wmbox depth \dp\wmbox}}\usebox{\wmbox}
\vspace{0.5mm}
\caption{\small \textbf{New camera, same consequence: given the actions, our world model predicts what they do from a view it was never trained on.}
Left: from the same first frame and instruction under a novel view, each generator continues from its own predictions (as in \cref{tab:prediction}). Language-only generation smears the arm, Cosmos-Policy loses it by 4\,s, and our model keeps it on the demonstrated reach. Right: our world model on the real robot, each predicted frame 1.5\,s after the last observed frame (every 1.6\,s chunk restarts from observed frames). More tasks are shown in the supplementary material (\cref{fig:s_wm,fig:s_wm_real}) and video.}
\label{fig:wm_rollouts}
\end{figure*}

\textbf{Real-world robot tasks.} A Franka Research~3 arm is observed by a wrist camera and a third-person camera, and policies predict chunks of 16 joint-position actions (1.6\,s). The three tasks are placing a thin plate upright in a dish rack, placing a mug in a holder, and unscrewing a bottle cap, a contact-rich multi-step task. With a Lambda haptic device, we teleoperate 40 demonstrations per task, 20 from each of two \emph{canonical} poses of the third-person camera. \emph{Canonical} keeps the camera at the training pose, \emph{Novel view} moves it before each episode to a random new position, and in \emph{Shaking} an operator moves it during execution. The GR00T~N1.6 baseline and \method use the same demonstrations, and neither sees a novel or moving camera. Each method runs 50 trials per task and condition. The hardware, task instructions and success criteria are in \cref{sec:s_real_setup} (\cref{fig:s_setup}).

\subsection{\texorpdfstring{Is Action-Conditioned Video Generation\\ Reliable under Novel Views?}{Is Action-Conditioned Video Generation Reliable under Novel Views?}}
\label{sec:wm_exp}

\textbf{Methods in comparison.} We compare language-only video generation, joint video--action generation (Cosmos-Policy~\cite{kim2026cosmospolicy}) and our action-conditioned world model, all on the Cosmos backbone~\cite{nvidia2025cosmos}, trained on canonical views only and tested on ten demonstrations per task replayed from the canonical and a novel view. All start from the same observation and instruction, the last two also receive the demonstrated controls, and each continues from its own predictions. We report motion-weighted MSE~\cite{xue2026acwmphys}, LPIPS~\cite{zhang2018perceptual}, DINOv2~\cite{oquab2024dinov2}, SSIM~\cite{wang2004ssim} and DreamGen Bench~\cite{jang2025dreamgen}.

\begin{table}[t]
\centering
\caption{\small \textbf{Comparison with prior approaches and imitation baselines.} Success rates (\%) on 24 RoboCasa tasks, 720 episodes per condition. Parentheses: change in points over imitation fine-tuning on the same backbone and data. Bold: best per column.}
\label{tab:main}
\vspace{-0.5mm}
\tabfont
\setlength{\tabcolsep}{2.5pt}\renewcommand{\arraystretch}{0.88}
\begin{tabular*}{\columnwidth}{@{\extracolsep{\fill}}llcc}
\toprule
& & Canonical & Random-6D \\
Policy & Venue & view $\uparrow$ & novel view $\uparrow$ \\
\midrule
\multicolumn{4}{l}{\emph{Imitation and view-invariant features}} \\
Diffusion Policy~\cite{chi2023diffusionpolicy} & RSS'23 & 16.3 & \phantom{0}7.6 \\
ReViWo~\cite{pang2025reviwo} & ICLR'25 & 22.9 & 10.7 \\
VILA~\cite{jeong2026vila} & CVPR'26 & 23.5 & 12.1 \\
\midrule
\multicolumn{4}{l}{\emph{Vision-language-action models}} \\
GR00T~N1.6~\cite{bjorck2025groot} & arXiv'25 & 64.7 & 48.3 \\
GR00T~N1.6 + imitation fine-tuning & -- & 70.1 & 47.4 \\
\pizero~\cite{black2024pi0} & RSS'25 & 23.8 & \phantom{0}9.3 \\
\pizero + imitation fine-tuning & -- & 42.0 & 14.6 \\
\midrule
\multicolumn{4}{l}{\emph{Test-time re-rendering}} \\
GR00T~N1.6 + AnyCamVLA~\cite{heo2026anycamvla} & IROS'26 & 66.8 & 53.8 \\
\pizero + AnyCamVLA~\cite{heo2026anycamvla} & IROS'26 & 44.2 & 15.6 \\
\midrule
\multicolumn{4}{l}{\emph{3D-aligned features}} \\
\pizero + Spatial Forcing~\cite{li2026spatialforcing} & ICLR'26 & 39.0 & 15.7 \\
GR00T~N1.6 + Spatial Forcing~\cite{li2026spatialforcing} & ICLR'26 & 68.7 & 49.2 \\
\midrule
\multicolumn{4}{l}{\emph{Joint video--action models}} \\
Cosmos-Policy~\cite{kim2026cosmospolicy} & ICLR'26 & 58.2 & 20.4 \\
X-WAM~\cite{xwam2026} & arXiv'26 & \textbf{78.5} & 52.1 \\
\midrule
\multicolumn{4}{l}{\emph{Imitation of generated videos}} \\
GR00T~N1.6 + DreamGen~\cite{jang2025dreamgen} & CoRL'25 & 69.2 & 48.1 \\
\midrule
Diffusion Policy + \method (ours) & -- & 28.9\up{12.6} & 31.1\up{23.5} \\
\pizero + \method (ours) & -- & 51.7\up{9.7} & 39.2\up{24.6} \\
GR00T~N1.6 + \method (ours) & -- & 71.1\up{1.0} & \textbf{60.3}\up{12.9} \\
\bottomrule
\end{tabular*}
\end{table}

\begin{figure*}[t]
\centering
\includegraphics[width=0.86\textwidth]{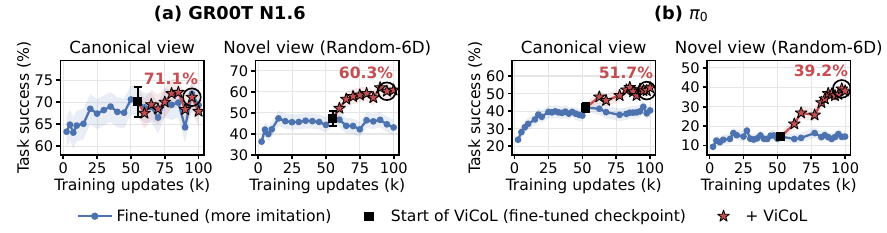}
\vspace{-1mm}
\caption{\small \textbf{More imitation does not make a policy robust to novel views, but learning view-independent consequences does.}
Success with canonical cameras and under the novel view (Random-6D) against training updates for GR00T~N1.6 (a) and \pizero (b), 720 episodes per point. Blue: more imitation on the same data. Red: \method, from the checkpoint in black. Circled: the checkpoint in \cref{tab:main}.}
\label{fig:curves}
\end{figure*}

\definecolor{pcCan}{RGB}{31,119,180}\definecolor{pcMov}{RGB}{214,39,40}
\definecolor{cnC}{RGB}{70,130,85}\definecolor{nvC}{RGB}{110,100,170}\definecolor{shC}{RGB}{170,70,100}
\newcommand{\pan}[1]{\includegraphics[width=\linewidth]{#1}}
\newcommand{\thumb}[3]{\begin{tabular}{@{}c@{}}\includegraphics[height=0.066\textwidth]{#1}\\[-1pt]\textcolor{#2}{\textbf{#3}}\end{tabular}}
\newcommand{\rowlab}[1]{\rotatebox{90}{\parbox{0.099\textwidth}{\centering\bfseries #1}}}
\newcommand{\hd}[3]{\begin{tabular}{@{}c@{}}\textbf{\textcolor{#1}{#2}}\\[-1pt]\textbf{\textcolor{#1}{#3}}\end{tabular}}
\ifdefined\pairsbox\else\newsavebox{\pairsbox}\fi
\begin{figure*}[t]
\centering
\sbox{\pairsbox}{\footnotesize%
\setlength{\tabcolsep}{1.2pt}%
\renewcommand{\arraystretch}{1.0}%
\newcolumntype{P}{>{\centering\arraybackslash}m{0.101\textwidth}}%
\begin{tabular}{@{}m{18pt}PPP@{\hspace{10pt}}PP@{\hspace{6pt}}PP@{}}
& \multicolumn{3}{c}{\small\textbf{Simulation (RoboCasa)}} & \multicolumn{4}{c}{\small\textbf{Real robot (Franka Research 3)}}\\[-1pt]
& \multicolumn{3}{c}{CloseDoubleDoor: ``close the cabinet doors''}
& \multicolumn{4}{c}{``pick up the blue plate from the white basket and place it in the dish rack''}\\[1pt]
& \multicolumn{3}{c}{\thumb{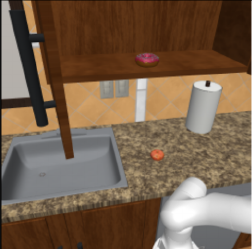}{cnC}{canonical view}\hspace{3pt}%
\thumb{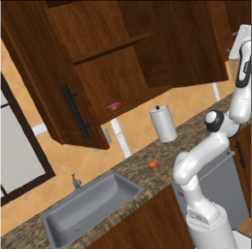}{nvC}{novel view}}
& \multicolumn{4}{c}{\thumb{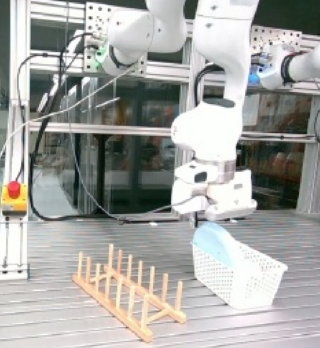}{cnC}{canonical view}\hspace{3pt}%
\thumb{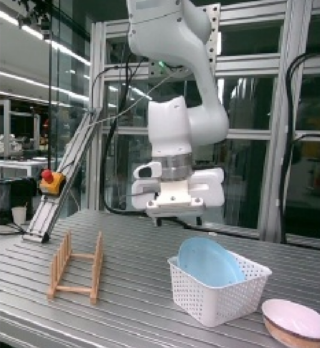}{nvC}{novel view}\hspace{3pt}%
\thumb{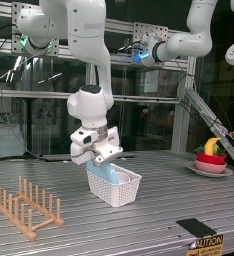}{shC}{shaking camera}}\\
\cmidrule(l{0.5em}r{9.2pt}){2-4}\cmidrule(l{0pt}r{0.5em}){5-8}
& \multicolumn{3}{c}{canonical vs \textcolor{nvC}{\textbf{novel view}}} & \multicolumn{2}{c}{canonical vs \textcolor{nvC}{\textbf{novel view}}} & \multicolumn{2}{c}{canonical vs \textcolor{shC}{\textbf{shaking camera}}}\\
& \hd{black!70}{Pretrained}{} & \hd{bcC!80!black}{Imitation}{fine-tuned} & \hd{oursC}{+ \method}{(ours)}
& \hd{bcC!80!black}{Imitation}{fine-tuned} & \hd{oursC}{+ \method}{(ours)}
& \hd{bcC!80!black}{Imitation}{fine-tuned} & \hd{oursC}{+ \method}{(ours)}\\
\rowlab{(a) predicted actions} & \pan{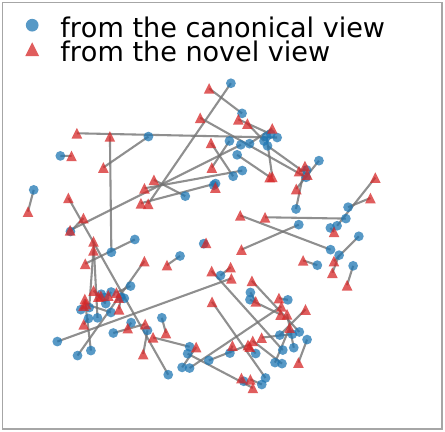} & \pan{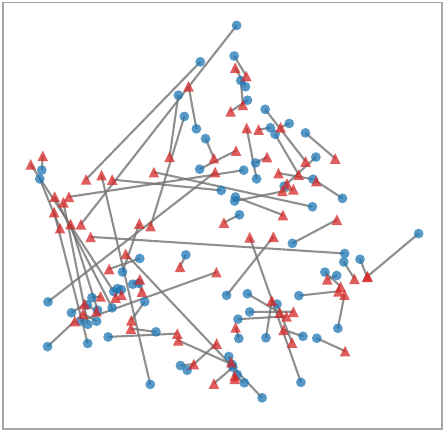} & \pan{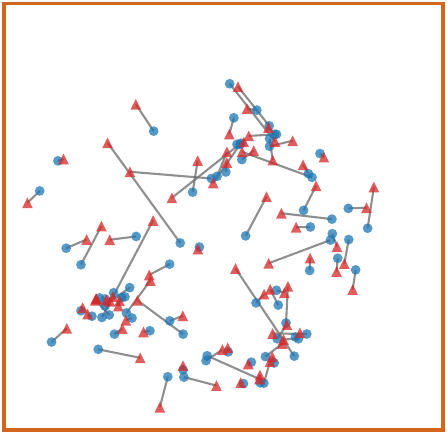}
& \pan{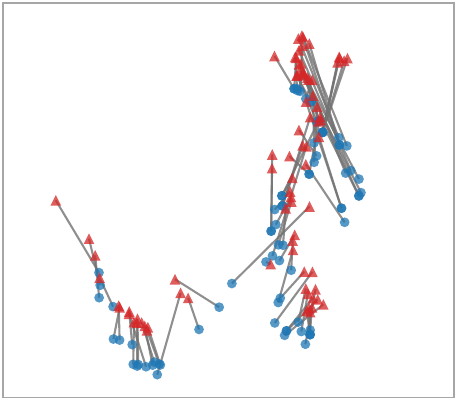} & \pan{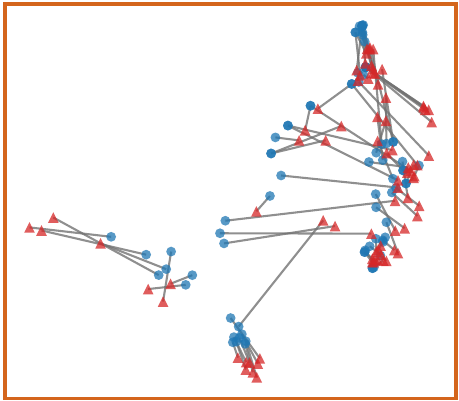} & \pan{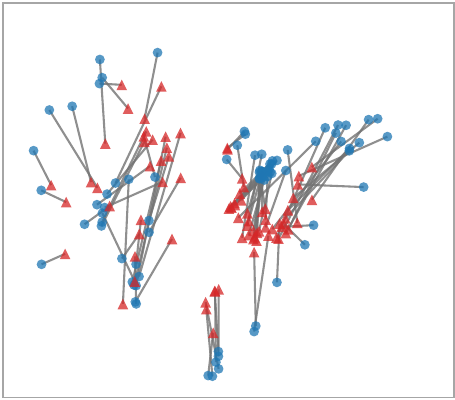} & \pan{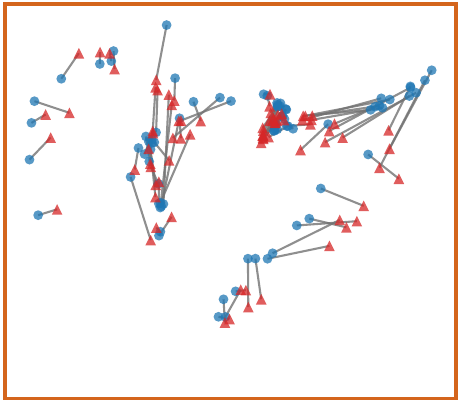}\\[1pt]
\rowlab{(b) action distance} & \pan{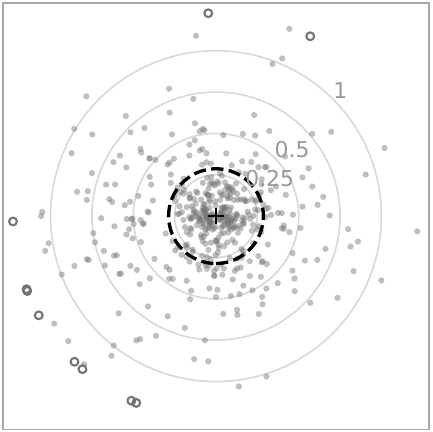} & \pan{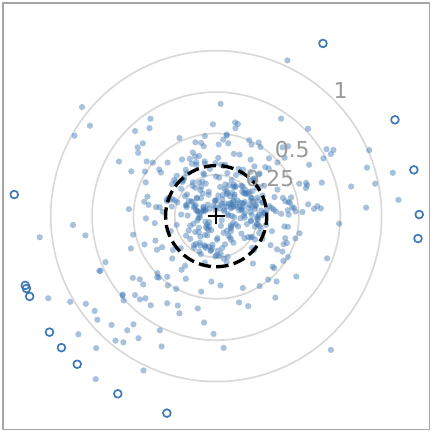} & \pan{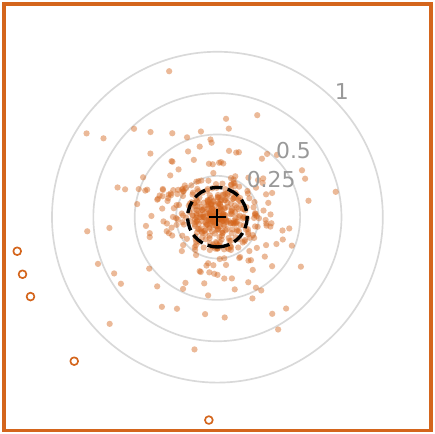}
& \pan{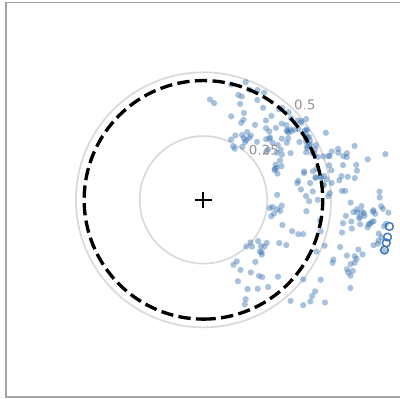} & \pan{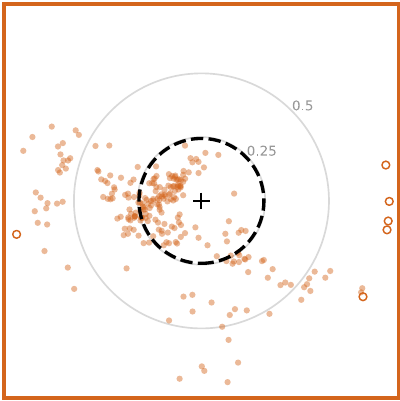} & \pan{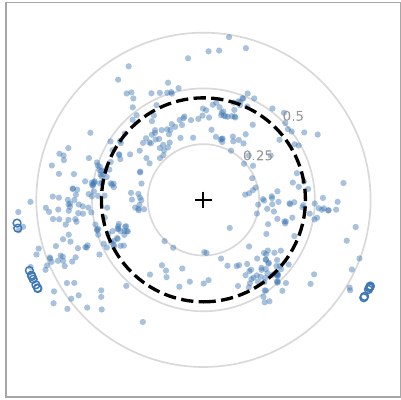} & \pan{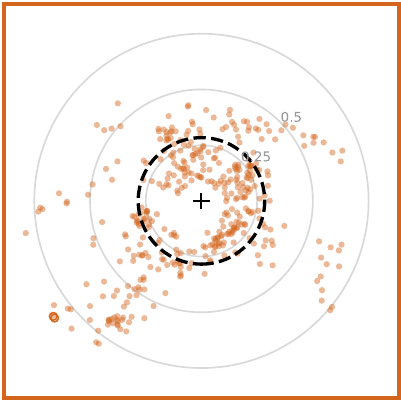}\\[1pt]
& median 0.29 & median 0.31 & \textcolor{oursC}{\textbf{median 0.18}} & median 0.47 & \textcolor{oursC}{\textbf{median 0.24}} & median 0.46 & \textcolor{oursC}{\textbf{median 0.28}}\\
& success 43\% & success 20\% & \textcolor{oursC}{\textbf{success 60\%}} & success 16\% & \textcolor{oursC}{\textbf{success 54\%}} & success 6\% & \textcolor{oursC}{\textbf{success 40\%}}
\end{tabular}}%
\leavevmode\rlap{\hspace{\dimexpr 30.2pt+0.303\textwidth\relax}\textcolor{black!35}{\vrule width 0.5pt height \ht\pairsbox depth \dp\pairsbox}}\usebox{\pairsbox}
\vspace{0.5mm}
\caption{\small \textbf{Same state, new camera: imitation lets the action drift, \method keeps it close.}
Each GR00T~N1.6 policy predicts an action for the same robot state from the canonical camera ({\color{pcCan}$\bullet$}) and a moved camera ({\color{pcMov}$\blacktriangle$}).
(a) A line joins the two actions of a state (2D projection). (b) Each dot is one state at the distance between its two actions (1: as far apart as two different states), dashed circle: median.
Imitation fine-tuning and \method use the same data. More tasks are shown in the supplementary material (\cref{fig:s_pairs_a,fig:s_pairs_b,fig:s_real_pairs}) and video.}
\label{fig:pairs}
\end{figure*}

\begin{figure}[t]
\centering
\input{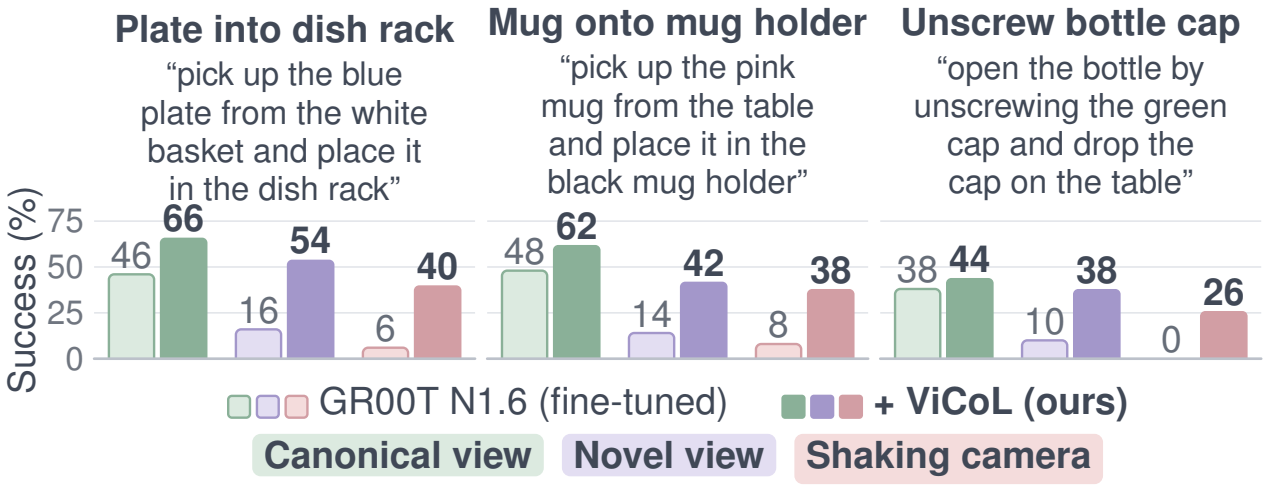}
\vspace{-2.5mm}
\caption{\small \textbf{On the real robot, \method raises success on every task and with every camera.} Both use the same data, 50 trials per bar.}
\label{fig:realworld_bars}
\end{figure}

\begin{figure*}[t]
\centering
\begin{minipage}[c]{0.670\textwidth}
\includegraphics[width=\linewidth]{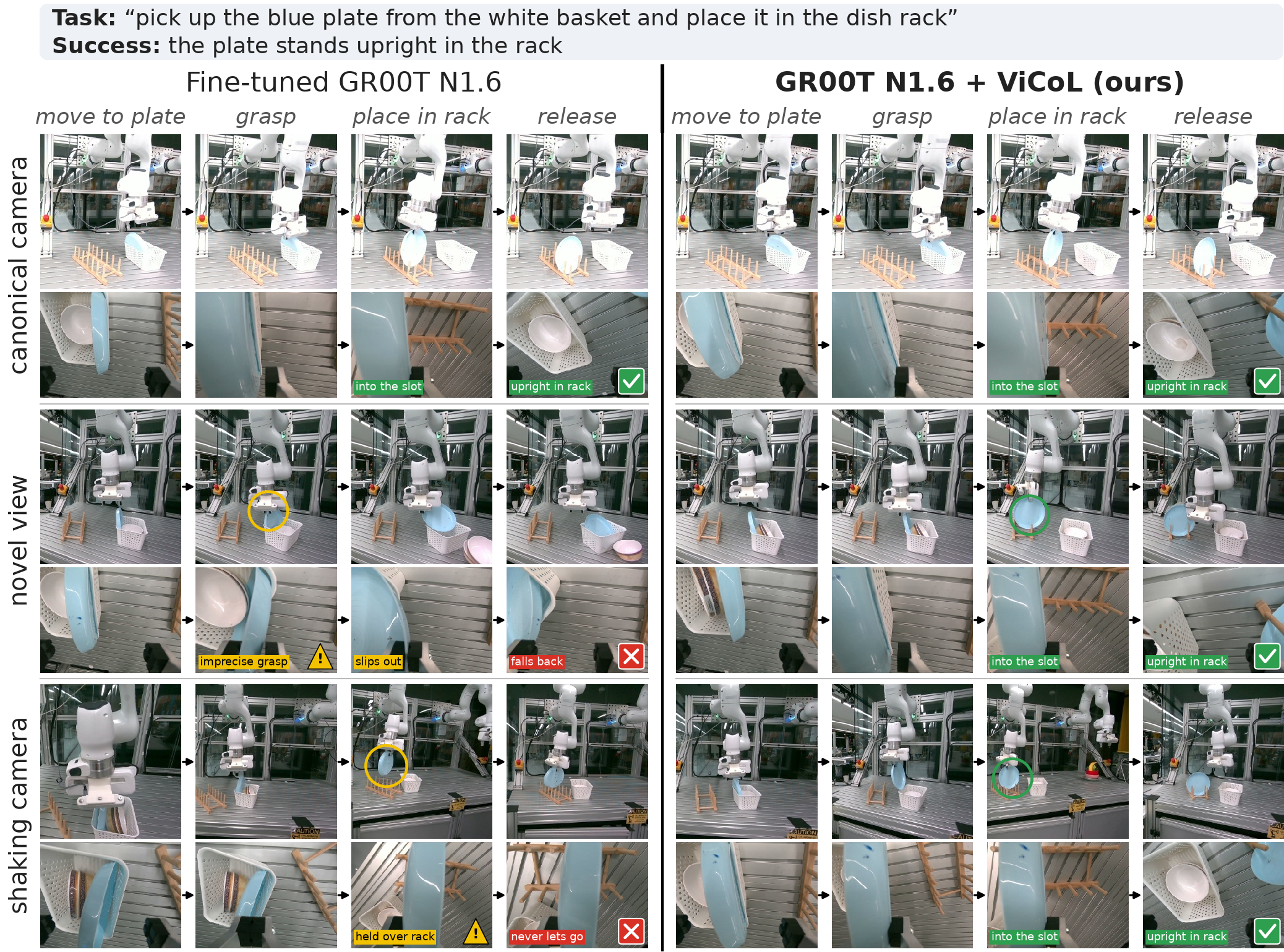}
\end{minipage}\hfill
\begin{minipage}[c]{0.315\textwidth}
\captionsetup{font=small,justification=justified}
\caption{\textbf{Under a moved or shaking camera, the fine-tuned GR00T~N1.6 loses the plate, whereas \method still stands it upright in the rack.}
The robot takes the thin plate out of the basket and stands it in a slot of the rack.
Left: GR00T~N1.6 fine-tuned by imitation, right: + \method, both on the same demonstrations. Rows: canonical camera, novel view and shaking camera, each with the third-person (top) and wrist view (bottom) at four stages: move to the plate, grasp, place in the rack and release.
With the novel view, the baseline grasps the plate imprecisely and it falls back into the basket. With the shaking camera, it never lets go. Yellow: where the baseline goes wrong. Green: the same stage with \method. More tasks are shown in the supplementary material (\cref{fig:s_mug,fig:s_bottle}) and video.}
\label{fig:rollouts_plate}
\end{minipage}
\end{figure*}

\textbf{Under novel views, action conditioning predicts the most faithful future.} Of the three generators, our model has the lowest errors and the highest similarity, IF and PA (\cref{tab:prediction}), and relative to joint generation LPIPS drops from 0.244 to 0.186 and IF rises from 66.9 to 72.5. Single rollouts show the same ranking, and on the real robot our predictions follow the observed frames from both views (\cref{fig:wm_rollouts}). Our world model also keeps the arm on the demonstrated motion on six more RoboCasa tasks (\cref{fig:s_wm}), and action conditioning again predicts the most faithful future on the larger Wan2.2-TI2V-5B backbone (\cref{tab:s_wm_wan}) and on the real robot (\cref{tab:s_wm_real,fig:s_wm_real}).

\textbf{Joint generation depends more on the training cameras than action conditioning.} With canonical views, joint generation scores less than one point below our model on DINOv2, IF and PA (\cref{tab:prediction}). From canonical to novel views, these three scores fall by 15.0, 8.7 and 17.5 points for joint generation but only by 12.5, 3.6 and 14.6 for our model, which matches the fall of Cosmos-Policy in closed-loop success (\cref{tab:main}). We attribute it to how actions are linked to frames. Joint generation learns this link on the training cameras, whereas explicit conditioning ties the future to the supplied motion. This answers RQ1 on RoboCasa: the world model still predicts what an action does under novel views.

\subsection{\texorpdfstring{Does \method Make Policies Robust to\\ Novel Views, versus Prior Approaches?}{Does ViCoL Make Policies Robust to Novel Views, versus Prior Approaches?}}
\label{sec:main_comparison}

\textbf{Methods in comparison.} We compare with test-time re-rendering (AnyCamVLA~\cite{heo2026anycamvla}), view-invariant features (ReViWo~\cite{pang2025reviwo}, VILA~\cite{jeong2026vila}), 3D-aligned features (Spatial Forcing~\cite{li2026spatialforcing}), joint video--action models (Cosmos-Policy~\cite{kim2026cosmospolicy}, X-WAM~\cite{xwam2026}) and imitation of generated videos (DreamGen~\cite{jang2025dreamgen}), each following its protocol (\cref{tab:s_baselines}). We train \method with GR00T~N1.6~\cite{bjorck2025groot}, \pizero~\cite{black2024pi0} and Diffusion Policy~\cite{chi2023diffusionpolicy}, and compare each with imitation on the same data.

\textbf{\method is the most robust to novel views on all three backbones, without losing canonical success.} Every prior method and baseline loses success under Random-6D (\cref{tab:main,fig:teaser}). Under the Random-6D novel view, \method raises success over imitation on all three backbones: from 47.4\% to 60.3\% for GR00T~N1.6, the highest of all methods, from 14.6\% to 39.2\% for \pizero and from 7.6\% to 31.1\% for Diffusion Policy. These novel-view gains have 95\% intervals above zero on all three backbones (\cref{tab:s_ci}). Canonical success also rises, so the drop from the canonical to the novel view shrinks from 22.7 to 10.8 points for GR00T~N1.6 and from 27.4 to 12.5 points for \pizero, and disappears for Diffusion Policy. Imitation sees the same training views, so the gain comes from judging the policy's own actions, which answers RQ2 in simulation. Results on LIBERO-Plus~\cite{fei2026liberoplus} are in the supplementary material (\cref{sec:s_libero}). There \method raises success under all seven perturbation types on both backbones, most under a camera change and sensor noise (\cref{tab:s_libero7,fig:s_libero_gain}), with the setup in \cref{sec:s_libero_setup}.

\textbf{Each prior approach falls short for a reason that \mbox{\method} avoids.} Re-rendering raises the novel-view success of fine-tuned GR00T~N1.6 but lowers its canonical success and needs a test-time synthesis model. Feature alignment never judges the policy's own action, so ReViWo and VILA stay below 13\%, and Spatial Forcing stays close to imitation with \pizero and GR00T~N1.6. Joint video--action models depend on the training cameras, so Cosmos-Policy loses almost two thirds of its success and X-WAM, the best with canonical cameras, falls below GR00T~N1.6 with \method. DreamGen imitates generated videos, so it stays close to imitation.

\subsection{\texorpdfstring{Does the Gain Come from Consequences,\\ and How Does It Change the Actions?}{Does the Gain Come from Consequences, and How Does It Change the Actions?}}
\label{sec:groot}

\textbf{The gain comes from learning consequences, not from more training on the same views.} Under the Random-6D novel view, imitation of GR00T~N1.6 stays at 42--47\% from 10k to 100k updates, whereas \method from the same checkpoint exceeds 56\% within 10k and keeps canonical success (\cref{fig:curves}). For \pizero, imitation stays near 15\%, whereas \method reaches 39.2\%.

\textbf{\method makes the policy less likely to mistake a novel view for a different moment of the task.}
\label{sec:analysis}
We hypothesize that such mistakes cause the failures, since the policy then executes the action of that moment. Producing the demonstrated consequence from both training views should prevent them. We test it on the five tasks where \method gains at least 20 points of novel-view success over imitation. For each of their 1{,}598 demonstration states, the pretrained, imitation and \method versions of GR00T~N1.6 predict an action from the canonical and a novel view. A state counts as mistaken when its novel-view action is closer to the canonical action of another state than to its own. Imitation sees the same views, yet it raises the share of mistaken states from 28.5\% for the pretrained policy to 41.3\%, whereas \method lowers it to 16.1\% and has the smallest distance between the two views' actions on all five tasks. \Cref{fig:pairs} (left) shows CloseDoubleDoor, where \method cuts this distance from 0.31 to 0.18 and triples the novel-view success of imitation, and the supplementary material shows the other four tasks (\cref{fig:s_pairs_a,fig:s_pairs_b}). \Cref{tab:s_analysis} reports the distance, the share of mistaken states and the success on each of the five tasks (\cref{sec:s_analysis}). We chose these tasks by their gain, so this test explains where the gain comes from, not how often it occurs.

\subsection{\texorpdfstring{Does \method Help a Real Robot with a\\ Moved or Shaking Camera?}{Does ViCoL Help a Real Robot with a Moved or Shaking Camera?}}
\label{sec:real}

\textbf{On three real-robot tasks, the gain holds with the camera moved and while it shakes.} \method raises success in all nine task and camera conditions (\cref{fig:realworld_bars}). With the novel view, success at least triples, from 10--16\% to 38--54\%, and with the shaking camera it rises from 0--8\% to 26--40\%, although neither policy saw a novel or moving camera in training. \Cref{tab:s_real} lists the success of each task and condition. With objects unseen in training, such as a new plate color or a rack that already holds plates, \method keeps most of its novel-view success, whereas the baseline loses most of it (\cref{fig:s_plate_obj_bars,fig:s_plate_obj}).

\textbf{On the real robot, too, \method keeps the action close when the camera moves.} \Cref{fig:pairs} (right) shows the plate task, and the supplementary material (\cref{fig:s_real_pairs}) and video show the other two. From a moved or shaking camera, the actions of \method stay close to its canonical-camera actions, whereas those of the baseline move apart. With the moved camera, the median distance between the two actions falls from 0.47 for the baseline to 0.24 for \method, and with the shaking camera from 0.46 to 0.28. The baseline then grasps the plate imprecisely or never releases it, whereas \method completes every stage (\cref{fig:realworld,fig:rollouts_plate}). On the mug and bottle-cap tasks, the baseline likewise fails at the grasp or the release (\cref{fig:s_mug,fig:s_bottle}). This answers RQ2 in the real-robot setting: judging the policy's own actions by their consequences makes it more robust to novel views, even to a moving camera.

\section{Conclusion}
\label{sec:conclusion}

A camera changes the image, not the physics. Existing methods for camera changes work on the image, whereas we train the policy on what its own action does to the scene. We found that an action-conditioned video world model trained only on canonical views still predicts this consequence under novel views (RQ1). \method turns these predictions into a view-independent critic of the policy's own actions. Policies trained with it are more robust to novel views than imitation on the same training views or prior approaches built for camera changes, and the gain holds on a real robot with a moved or shaking camera (RQ2). Judging a policy by what its actions do, not by how the scene looks, gives it a signal that every camera shares.

\paragraph{Limitations.}
\label{sec:limitations}
Robots whose cameras move with them, such as mobile manipulators and humanoids, see a new view at every step, so they stand to gain the most from \method. It learns from a video world model, so it should grow stronger as these models improve. We train the world model and critic once per robot setup, and sharing them across robots is a natural next step. At test time, only the policy runs, at no extra cost. The same critic could also guide the robot while it acts, and let it keep learning from its own practice. \Cref{sec:s_limits} gives a longer discussion, with failure cases of the world model (\cref{fig:s_wm_fail}).

\section*{LLM Usage Statement}
We used Claude Opus 5.5 (Anthropic), a generative AI tool, to assist with the writing, including the related work, by editing, restructuring and improving the clarity of author-written text. It also assisted with the code and the analysis of results for our experiments and with the figures. We did not use generative AI tools to generate research ideas, hypotheses, data or experimental results. The authors reviewed and revised all AI-assisted text, code and figures, and take full responsibility for the final content of this paper, including all text, claims and artifacts.

{
    \small
    \bibliographystyle{ieeenat_fullname}
    \bibliography{main}
}

\suppsetup
\twocolumn[{%
\centering
{\Large\textbf{\thetitle}}\\[0.25em]
{\large\textbf{\textit{(Supplementary Material)}}}\\[1.4em]
\begin{minipage}{0.84\textwidth}
\rule{\linewidth}{0.4pt}\\[0.9em]
{\raggedright\Large\bfseries Contents\par}\vspace{0.7em}
\supptoc
\vspace{0.3em}\rule{\linewidth}{0.4pt}
\end{minipage}\\[1.6em]
}]
\tocdepthmark{2}

The paper asks two questions. RQ1: does an action-conditioned video world model trained only on canonical views still predict what an action does to the scene when the camera moves? RQ2: can a policy become robust to novel views by learning what its own actions do, instead of imitating the demonstrated action? Sec.~4.2 answers RQ1, and Secs.~4.3 to 4.5 answer RQ2. This supplement adds evidence to each answer.
\begin{table*}[t]
\centering
\caption{\textbf{LIBERO-Plus: \method adds robustness even when imitation trains on perturbed data} (success \%). Top: baselines fine-tuned on the original LIBERO suites, from Table~2 of~\cite{fei2026liberoplus} except GR00T~N1.6. OpenVLA-OFT$_w$ sees only the third-person view, OpenVLA-OFT$_m$ is trained jointly on the four suites, and PT is the perturbation training of LIBERO-Plus on 22{,}400 perturbed trajectories. Bottom: \pizero and GR00T~N1.6, each trained by imitation and with \method on the same training views of LIBERO-Plus (\cref{sec:s_libero_setup}). Parentheses: change over imitation, in points, from the task counts. Robot: initial state of the robot. Noise: sensor noise. Layout: object layout. Total: all 10{,}030 test tasks, none of them among the training views. Bold: best per column.}
\label{tab:s_libero7}
\tabfont
\setlength{\tabcolsep}{4pt}
\begin{tabular*}{\textwidth}{@{\extracolsep{\fill}}lcccccccc}
\toprule
Policy & Camera & Robot & Language & Light & Background & Noise & Layout & Total \\
\midrule
OpenVLA~\cite{kim2024openvla} & \phantom{0}0.8 & \phantom{0}3.5 & 23.0 & \phantom{0}8.1 & 34.8 & 15.2 & 28.5 & 15.6 \\
OpenVLA-OFT~\cite{kim2025openvlaoft} & 56.4 & 31.9 & 79.5 & 88.7 & 93.3 & 75.8 & 74.2 & 69.6 \\
OpenVLA-OFT$_w$~\cite{kim2025openvlaoft} & 10.4 & 38.7 & 70.5 & 76.8 & 93.6 & 49.9 & 69.9 & 55.8 \\
OpenVLA-OFT$_m$~\cite{kim2025openvlaoft} & 55.6 & 21.7 & 81.0 & 92.7 & 91.0 & 78.6 & 68.7 & 67.9 \\
NORA~\cite{hung2025nora} & \phantom{0}2.2 & 37.0 & 65.1 & 45.7 & 58.6 & 12.8 & 62.1 & 39.0 \\
WorldVLA~\cite{cen2025worldvla} & \phantom{0}0.1 & 27.9 & 41.6 & 43.7 & 17.1 & 10.9 & 38.0 & 25.0 \\
UniVLA~\cite{bu2025univla} & \phantom{0}1.8 & 46.2 & 69.6 & 69.0 & 81.0 & 21.2 & 31.9 & 42.9 \\
\pizero~\cite{black2024pi0} & 13.8 & \phantom{0}6.0 & 58.8 & 85.0 & 81.4 & 79.0 & 68.9 & 53.6 \\
\pizero-FAST~\cite{pertsch2025fast} & 65.1 & 21.6 & 61.0 & 73.2 & 73.2 & 74.4 & 68.8 & 61.6 \\
RIPT-VLA~\cite{tan2025ript} & 55.2 & 31.2 & 77.6 & 88.4 & 91.6 & 73.5 & 74.2 & 68.4 \\
GR00T~N1.6~\cite{bjorck2025groot} & 61.4 & 32.4 & 75.9 & 83.9 & 81.7 & 71.4 & 72.9 & 67.2 \\
OpenVLA-OFT$_m$ + PT~\cite{fei2026liberoplus} & 92.8 & 30.3 & 85.8 & 94.9 & 93.9 & 89.3 & 77.6 & 79.5 \\
\midrule
\pizero~\cite{black2024pi0} + imitation fine-tuning & 19.4 & \phantom{0}5.5 & 58.9 & 85.8 & 84.5 & 16.9 & 70.2 & 45.2 \\
\pizero + \method (ours) & 37.8\up{18.4} & 10.1\up{4.6} & 65.7\up{6.8} & 91.8\up{6.0} & 90.2\up{5.8} & 32.7\up{15.8} & 75.2\up{5.0} & 54.4\up{9.3} \\
\midrule
GR00T~N1.6~\cite{bjorck2025groot} + imitation fine-tuning & 79.9 & 83.4 & 83.3 & 93.1 & 92.2 & 83.0 & 70.2 & 82.8 \\
GR00T~N1.6 + \method (ours) & \textbf{93.9}\up{14.0} & \textbf{89.9}\up{6.5} & \textbf{86.8}\up{3.5} & \textbf{96.1}\up{3.0} & \textbf{97.8}\up{5.6} & \textbf{93.2}\up{10.2} & \textbf{79.9}\up{9.7} & \textbf{90.6}\up{7.8} \\
\bottomrule
\end{tabular*}
\end{table*}
{\setlength{\leftmargini}{10pt}\setlength{\topsep}{4pt plus 4pt}\setlength{\partopsep}{0pt}%
\begin{itemize}\setlength{\itemsep}{3pt plus 1pt}\setlength{\parsep}{0pt}
\item \textbf{\method makes policies more robust to every kind of input change in LIBERO-Plus, not only to a camera change} (\cref{sec:s_libero}, extending Sec.~4.3). On novel test tasks, it raises success on all seven types on both backbones, with every 95\% interval above zero, and gains most under a camera change and sensor noise, even though imitation trains on perturbed data. With \method, GR00T~N1.6 surpasses every baseline on every type (\cref{tab:s_libero7,fig:s_libero_gain}).
\item \textbf{A video world model trained only on canonical views still predicts what an action does to the scene under a novel view, on a second, larger backbone and on a real robot} (\cref{sec:s_chain}, extending Secs.~3 and 4.2). It follows the demonstrated motion on six more RoboCasa tasks (\cref{fig:s_wm}). Action conditioning again gives the most faithful future on Wan2.2-TI2V-5B (\cref{tab:s_wm_wan}) and on the real robot (\cref{tab:s_wm_real,fig:s_wm_real}), so the finding relies neither on the Cosmos backbone nor on simulation.
\item \textbf{Each link from the world model to the policy passes a direct test} (\cref{sec:s_chain}, extending Sec.~3). The world model responds to the controls, the teacher's consequence is specific to the action and nearly the same from every camera, and the critic tells the policy which way to correct its action and how far (\cref{tab:s_checks,fig:s_critic}).
\item \textbf{On RoboCasa, the novel-view gains are not evaluation noise, and the action analysis holds on each task} (\cref{sec:s_analysis}, extending Secs.~4.3 and 4.4). Their 95\% intervals lie above zero on all three backbones (\cref{tab:s_ci}), and on each analyzed task \method keeps the novel-view action closest and mistakes the moment least often (\cref{tab:s_analysis}, \cref{fig:s_pairs_a,fig:s_pairs_b}).
\item \textbf{On the real robot, \method raises success on all three tasks under each camera condition, and with objects unseen in training} (\cref{sec:s_real}, extending Sec.~4.5). It keeps most of its novel-view success with new plate colors or a filled rack (\cref{fig:s_plate_obj_bars,fig:s_plate_obj}) and keeps the action closer on the other two tasks (\cref{fig:s_real_pairs}). The rollouts show the baseline failing at the grasp or the release, as Sec.~4.4 predicts (\cref{fig:s_mug,fig:s_bottle}).
\end{itemize}}
\Cref{sec:s_impl} gives the implementation, including the post-training of the world model that Sec.~3.2 points to, and \cref{sec:s_exp} the evaluation details. \Cref{sec:s_limits} states the limits of our claims. Section, table and figure numbers without a letter or ``S'' refer to the paper.

\looseness=-1 \textcolor{vidC}{\textbf{A narrated video with real-world demos accompanies this supplement.} It follows the two research questions. For RQ1, it plays world-model rollouts on the real robot, observed and predicted, from the canonical camera and a novel view. For RQ2, it shows real-robot trials of the baseline and \method with the canonical camera, a novel view and the shaking camera, and with objects unseen in training. The real-robot results below each note what the video shows of them.}

\section{More Results}
\label{sec:s_results}

\subsection{Robustness on LIBERO-Plus}
\label{sec:s_libero}
A camera change is one case of a broader problem: the policy receives different inputs while the task stays the same. \method judges actions by their consequence, which does not depend on how the scene is observed, so its benefit should not be limited to camera changes. LIBERO-Plus~\cite{fei2026liberoplus} lets us test this on a second benchmark. It perturbs the four LIBERO suites~\cite{liu2023libero} along seven types in 10{,}030 test tasks, all novel: none of them is among its training views (\cref{sec:s_libero_setup}). Camera viewpoint, lighting, background and sensor noise change only what the policy sees. A new initial state of the robot, a changed instruction and a new object layout change its inputs further, while the task stays the same. LIBERO-Plus is also a harder test than RoboCasa in one respect. Its training views already include the demonstrations under camera, lighting, background and sensor-noise changes, so imitation can learn these from data, and \method must add robustness beyond what the data already gives. Here the world model, teacher and critic train on the same training views as imitation, so \method uses no data that imitation does not see (\cref{sec:s_libero_setup}). LIBERO-Plus therefore tests RQ2 beyond the camera.

\begin{figure*}[t]
\centering
\includegraphics[width=0.94\textwidth]{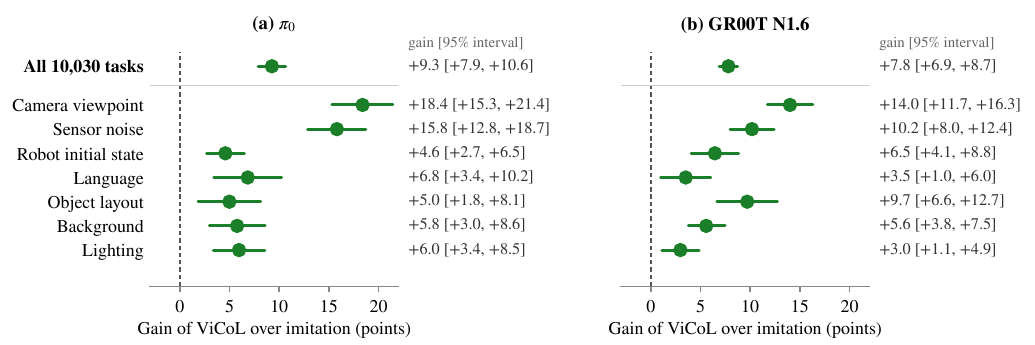}
\caption{\textbf{On both backbones, \method gains most under a camera change and sensor noise.} Gain of \method over imitation fine-tuning on each perturbation type of LIBERO-Plus (points, \cref{tab:s_libero7}), with 95\% intervals from the task counts of each type (\cref{sec:s_libero_setup}). Every interval lies above zero.}
\label{fig:s_libero_gain}
\end{figure*}

\textbf{\method makes the policy more robust beyond camera changes, even when imitation trains on perturbed data} (\cref{tab:s_libero7,fig:s_libero_gain}). We train \pizero and GR00T~N1.6 by imitation on the training views of LIBERO-Plus, and \method continues from each imitation model on the same views (\cref{sec:s_libero_setup}). \method raises total success from 45.2\% to 54.4\% for \pizero and from 82.8\% to 90.6\% for GR00T~N1.6, where it removes 45\% of the failures of imitation. On both backbones, the whole 95\% interval of the gain lies above zero (\cref{fig:s_libero_gain}), so the gain is not evaluation noise.

\looseness=-1 \textbf{With \method, GR00T~N1.6 surpasses every baseline, including the strongest one under a camera change} (\cref{tab:s_libero7}). Under a camera change, the strongest baseline is OpenVLA-OFT$_m$ with the perturbation training (PT) of LIBERO-Plus on 22{,}400 perturbed trajectories, at 92.8\%. GR00T~N1.6 with \method reaches 93.9\%, and the highest success in the table on every other perturbation type and in total. Imitation alone does not explain this. On the 13{,}672 training episodes, fewer than PT, imitation of GR00T~N1.6 already reaches a higher total but stays below OpenVLA-OFT$_m$ + PT on every type except the initial state of the robot. On these six types, \method is what lifts it to the top. The baselines of the top rows also differ from ours in training data and recipe, and most in backbone, so we measure \method by its gain over imitation on the same data, on each backbone.

\textbf{On both backbones, the largest gains come under a camera change and sensor noise} (\cref{fig:s_libero_gain}). There \method gains 18.4 and 15.8 points for \pizero and 14.0 and 10.2 points for GR00T~N1.6. In each case the policy receives different inputs, while what the task asks the action to do to the scene stays the same, which is the case the consequence is designed for (Sec.~1). For GR00T~N1.6, \method removes 70\% of the camera failures of imitation, and a new object layout gains almost as much as sensor noise. On both backbones, the interval of the gain lies above zero on all seven types, so the benefit of learning consequences is not specific to viewpoints.

\textbf{Where imitation is already strong, \method still adds robustness.} Under new lighting and backgrounds, imitation of GR00T~N1.6 succeeds in more than 92\% of the tasks, so little room is left. \method still removes 43\% and 71\% of the remaining failures there (\cref{tab:s_libero7,fig:s_libero_gain}).

\subsection{World Model, Teacher and Critic}
\label{sec:s_chain}
\newlength{\wsh}\setlength{\wsh}{0.081\textwidth}
\newcommand{\wsi}[1]{{\setlength{\fboxsep}{0pt}\setlength{\fboxrule}{0.4pt}\fcolorbox{black!30}{white}{\includegraphics[height=\dimexpr\wsh-0.8pt\relax]{sfig/wm_sim/#1}}}}
\newcommand{\wso}[1]{{\setlength{\fboxsep}{0pt}\setlength{\fboxrule}{0.9pt}\fcolorbox{oursC}{white}{\includegraphics[height=\dimexpr\wsh-1.8pt\relax]{sfig/wm_sim/#1}}}}
\newcommand{\wsl}[1]{{\scriptsize\bfseries #1}}
\newcommand{\wsblock}[5]{%
\begin{tabular}{@{}>{\raggedleft\arraybackslash}m{54pt}@{\hspace{3pt}}*{4}{>{\centering\arraybackslash}m{\wsh}}@{}}
& \multicolumn{4}{c}{\small\textbf{#1} (\textcolor{nvC}{novel view})}\\[1pt]
& $t=#2$\,s & $t=#3$\,s & $t=#4$\,s & $t=#5$\,s\\[1pt]
\wsl{Ground truth} & \wsi{#1_gt_0} & \wsi{#1_gt_1} & \wsi{#1_gt_2} & \wsi{#1_gt_3}\\[-1.5pt]
\wsl{Language-only} & \wsi{#1_lang_0} & \wsi{#1_lang_1} & \wsi{#1_lang_2} & \wsi{#1_lang_3}\\[-1.5pt]
\wsl{Cosmos-Policy\newline(joint)} & \wsi{#1_cos_0} & \wsi{#1_cos_1} & \wsi{#1_cos_2} & \wsi{#1_cos_3}\\[-1.5pt]
\wsl{\textcolor{oursC}{Ours}} & \wso{#1_ours_0} & \wso{#1_ours_1} & \wso{#1_ours_2} & \wso{#1_ours_3}
\end{tabular}}
\begin{figure*}[t]
\centering
{\footnotesize\setlength{\tabcolsep}{1pt}\renewcommand{\arraystretch}{1.0}%
\wsblock{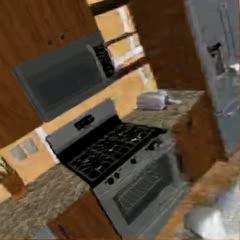}{3.2}{6.4}{8.0}{10.8}\hspace{12pt}\wsblock{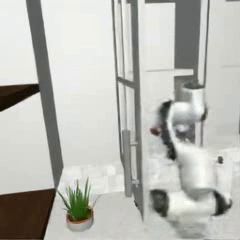}{3.2}{6.4}{11.2}{14.1}\\[9pt]
\wsblock{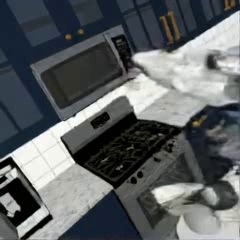}{3.2}{6.4}{9.6}{11.8}\hspace{12pt}\wsblock{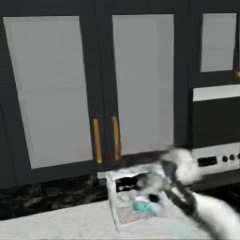}{1.6}{3.2}{4.8}{7.2}\\[9pt]
\wsblock{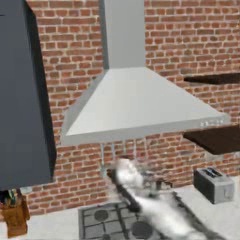}{1.6}{3.2}{4.8}{6.6}\hspace{12pt}\wsblock{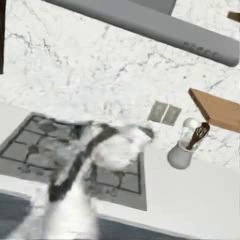}{1.6}{3.2}{4.8}{6.3}}
\caption{\textbf{Given the actions, our world model keeps the arm on the demonstrated motion under a novel view, on six more tasks.} Layout of Fig.~5 (left): the left external camera in the novel view, and from the same first frame each generator continues from its own predictions to the last frame (as in Tab.~1). The teacher needs only 0.6\,s ahead of the current frame (\cref{sec:s_wm_train}), so this is a much harder test. Columns are evaluation keyframes, taken every 1.6\,s plus the last frame, because Cosmos-Policy (joint) generates only these.}
\label{fig:s_wm}
\end{figure*}

The world model's predictions reach the policy through a chain (Sec.~3). The Consequence Teacher turns them into a view-independent consequence, and the Consequence Critic predicts it from the state and action alone. We first show more world-model predictions (RQ1), then test each link of the chain.

\textbf{In simulation, our world model follows the demonstrated motion under a novel view across tasks.} \Cref{fig:s_wm} extends Fig.~5 (left) to six more RoboCasa tasks: opening a drawer, moving an object from a cabinet to the counter, pressing the button of a microwave or a coffee machine, and turning a stove knob on and off. From the same first frame, language-only generation smears the arm, and joint video--action generation (Cosmos-Policy) blurs or misplaces it. Our model keeps the arm close to the recorded motion up to the last frame, so the answer to RQ1 holds across these tasks.

\textbf{On a second, larger backbone, action conditioning again gives the most faithful future} (\cref{tab:s_wm_wan}). Tab.~1 compares the generators on one backbone, Cosmos-Predict2-2B, so that they differ only in their input. Our finding is that action-conditioned video prediction trained only on canonical views stays faithful under novel views. To test whether it depends on Cosmos, we repeat the comparison on Wan2.2-TI2V-5B~\cite{wan2025wan}, the backbone of X-WAM~\cite{xwam2026}, the best prior method with canonical cameras in Tab.~2. We post-train Wan2.2-TI2V-5B as our action-conditioned video world model on the same canonical RoboCasa demonstrations as on Cosmos and compare it with language-only generation and the released X-WAM, which generates video and actions jointly, so the three generators again share one backbone. As on Cosmos, our action-conditioned world model is best on every metric, from the canonical view and under the Random-6D novel view. The finding therefore does not rely on Cosmos. \mbox{Cosmos-Predict2-2B} already shows it with 2B parameters, less than half of the 5B of Wan2.2-TI2V-5B, so \method uses this more efficient model on all benchmarks (\cref{tab:s_wm_settings}).

\textbf{With a real camera moved to a novel view, action conditioning again predicts the most faithful future} (\cref{tab:s_wm_real}). We repeat the comparison of Tab.~1 on the real robot, from the canonical camera and from novel views never seen in training (\cref{sec:s_real_setup}). Our world model is best on every metric in both views. Under the novel view, its IF and PA of 85.3 and 73.4, against 81.3 and 69.8 for joint generation, show that its predicted future still carries out the task and obeys physics best. When the camera moves, our lead over joint generation on all four image metrics also grows, most on DINOv2 similarity, which falls by 11.6 points for joint generation versus 4.2 for ours. The finding therefore holds on a real robot, not only in simulation.

\begin{table}[t]
\centering
\caption{\textbf{On Wan2.2-TI2V-5B too, action conditioning predicts the most faithful future.} Same clips as Tab.~1, on the Wan2.2-TI2V-5B backbone~\cite{wan2025wan}. Rollout errors ($\downarrow$), similarity and DreamGen Bench scores ($\uparrow$, IF: instruction following, PA: physics alignment, as \% of the recorded video's score~\cite{bai2025qwen,bansal2025videophy}). Lang.: language-only, Joint: joint video--action generation (X-WAM~\cite{xwam2026}), Ours: action-conditioned. Bold: best per row and view.}
\label{tab:s_wm_wan}
\tabfont
\setlength{\tabcolsep}{1.6pt}
\begin{tabular*}{\columnwidth}{@{\extracolsep{\fill}}lcccccc}
\toprule
 & \multicolumn{6}{c}{All generators: Wan2.2-TI2V-5B} \\
\cmidrule(lr){2-7}
 & \multicolumn{3}{c}{Canonical view} & \multicolumn{3}{c}{\makebox[0pt]{Random-6D novel view}} \\
\cmidrule(lr){2-4}\cmidrule(lr){5-7}
Metric & Lang. & Joint & Ours & Lang. & Joint & Ours \\
\midrule
Motion-weighted MSE $\downarrow$ & 0.181 & 0.0841 & \textbf{0.0351} & 0.227 & 0.0797 & \textbf{0.0716} \\
LPIPS $\downarrow$ & 0.243 & 0.199 & \textbf{0.118} & 0.281 & 0.149 & \textbf{0.141} \\
DINOv2 Sim.\ $\uparrow$ & 54.1 & 63.1 & \textbf{66.9} & 49.8 & 59.9 & \textbf{61.7} \\
SSIM $\uparrow$ & 55.3 & 64.6 & \textbf{73.1} & 54.6 & 68.5 & \textbf{71.6} \\
IF $\uparrow$ & 53.9 & 63.3 & \textbf{78.4} & 51.8 & 65.2 & \textbf{71.9} \\
PA $\uparrow$ & 57.4 & 69.0 & \textbf{69.9} & 41.3 & 56.1 & \textbf{57.7} \\
\bottomrule
\end{tabular*}
\end{table}

\begin{table}[t]
\centering
\caption{\textbf{On the real robot too, action conditioning predicts the most faithful future.} Three real-robot tasks, 10 trajectories per task and view (\cref{sec:s_real_setup}). Rollout errors ($\downarrow$), similarity and DreamGen Bench scores ($\uparrow$, IF: instruction following, PA: physics alignment, as \% of the recorded video's score~\cite{bai2025qwen,bansal2025videophy}). Lang.: language-only, Joint: joint video--action generation (Cosmos-Policy~\cite{kim2026cosmospolicy}), Ours: action-conditioned. Bold: best per row and view.}
\label{tab:s_wm_real}
\tabfont
\setlength{\tabcolsep}{1.6pt}
\begin{tabular*}{\columnwidth}{@{\extracolsep{\fill}}lcccccc}
\toprule
 & \multicolumn{6}{c}{All generators: Cosmos-Predict2-2B} \\
\cmidrule(lr){2-7}
 & \multicolumn{3}{c}{Canonical view} & \multicolumn{3}{c}{Novel view} \\
\cmidrule(lr){2-4}\cmidrule(lr){5-7}
Metric & Lang. & Joint & Ours & Lang. & Joint & Ours \\
\midrule
Motion-weighted MSE $\downarrow$ & 0.124 & 0.0972 & \textbf{0.0446} & 0.145 & 0.115 & \textbf{0.0352} \\
LPIPS $\downarrow$ & 0.318 & 0.275 & \textbf{0.239} & 0.342 & 0.295 & \textbf{0.248} \\
DINOv2 Sim.\ $\uparrow$ & 51.2 & 63.4 & \textbf{68.7} & 48.7 & 51.8 & \textbf{64.5} \\
SSIM $\uparrow$ & 54.6 & 58.7 & \textbf{61.1} & 53.6 & 57.8 & \textbf{61.5} \\
IF $\uparrow$ & 82.4 & 84.4 & \textbf{92.9} & 74.1 & 81.3 & \textbf{85.3} \\
PA $\uparrow$ & 61.3 & 74.4 & \textbf{82.5} & 58.9 & 69.8 & \textbf{73.4} \\
\bottomrule
\end{tabular*}
\end{table}

\begin{table}[t]
\centering
\caption{\textbf{Each link from the world model to the policy passes a direct test} (RoboCasa). Each row tests one property that Sec.~3 asks of a stage. $^\dagger$Random direction.}
\label{tab:s_checks}
\tabfont
\setlength{\tabcolsep}{2pt}
\begin{tabular}{@{}>{\raggedright\arraybackslash}p{0.235\columnwidth}>{\raggedright\arraybackslash}p{0.49\columnwidth}rr@{}}
\toprule
Property & Test & Result & Chance \\
\midrule
\multicolumn{4}{@{}l}{\emph{World model} (Sec.~3.2)}\\
Responds to the action & controls of a predicted future found among five candidates of the same task (384 clips) & 73.7\% & 20\% \\
\midrule
\multicolumn{4}{@{}l}{\emph{Consequence Teacher} (Sec.~3.3)}\\
Specific to the action & consequence closer to the embedding of its own action chunk than to the other's & 81.9\% & 50\% \\
Same from every camera & cosine between the consequences of one state rolled out from the canonical and the moved cameras (1: identical) & 0.96 & -- \\
\midrule
\multicolumn{4}{@{}l}{\emph{Consequence Critic} (Secs.~3.3, 3.4)}\\
Gives the policy a direction & action gradient points toward the demonstrated action (1{,}718 states) & 74.9\% & 47.7\%$^\dagger$ \\
 & a small step along it moves the action closer & 74.0\% & 51.4\%$^\dagger$ \\
\bottomrule
\end{tabular}
\end{table}

\textbf{On the real robot, the world model predicts every stage of the task under a novel view.} \Cref{fig:s_wm_real} extends Fig.~5 (right) to the mug and bottle-cap tasks, with the canonical camera and a novel view. As in Fig.~5, every 1.6\,s chunk restarts from observed frames, because the teacher likewise reads the predicted future of one 1.6\,s action chunk from the current frame (\cref{sec:s_wm_train}). The figure thus tests, under a novel view, the prediction that supervises the policy. The supplementary video plays whole world-model rollouts of all three tasks from both cameras, observed and predicted side by side.

\newlength{\wmh}\setlength{\wmh}{0.104\textwidth}
\newcommand{\wri}[1]{{\setlength{\fboxsep}{0pt}\setlength{\fboxrule}{0.4pt}\fcolorbox{black!30}{white}{\includegraphics[height=\dimexpr\wmh-0.8pt\relax]{sfig/wm_real_b/#1}}}}
\newcommand{\wro}[1]{{\setlength{\fboxsep}{0pt}\setlength{\fboxrule}{0.9pt}\fcolorbox{oursC}{white}{\includegraphics[height=\dimexpr\wmh-1.8pt\relax]{sfig/wm_real/#1}}}}
\newcommand{\wrl}[2]{\rotatebox{90}{\parbox{\wmh}{\centering\scriptsize\bfseries #1\\[-1pt] #2}}}
\newcommand{\wrrows}[1]{%
\wrl{Observed}{\textcolor{cnC}{canonical}} & \wri{#1_canonical_obs_0} & \wri{#1_canonical_obs_1} & \wri{#1_canonical_obs_2} & \wri{#1_canonical_obs_3}\\[1pt]
\wrl{\textcolor{oursC}{Ours}}{\textcolor{cnC}{canonical}} & \wro{#1_canonical_gen_0} & \wro{#1_canonical_gen_1} & \wro{#1_canonical_gen_2} & \wro{#1_canonical_gen_3}\\[1pt]
\wrl{Observed}{\textcolor{nvC}{novel view}} & \wri{#1_novel_obs_0} & \wri{#1_novel_obs_1} & \wri{#1_novel_obs_2} & \wri{#1_novel_obs_3}\\[1pt]
\wrl{\textcolor{oursC}{Ours}}{\textcolor{nvC}{novel view}} & \wro{#1_novel_gen_0} & \wro{#1_novel_gen_1} & \wro{#1_novel_gen_2} & \wro{#1_novel_gen_3}}
\begin{figure*}[t]
\centering
{\footnotesize\setlength{\tabcolsep}{1pt}\renewcommand{\arraystretch}{1.0}%
\begin{tabular}{@{}m{15pt}*{4}{>{\centering\arraybackslash}m{0.9167\wmh}}@{}}
\multicolumn{5}{c}{\small\textbf{Mug}}\\[-1pt]
\multicolumn{5}{c}{\scriptsize``pick up the pink mug from the table and place it in the black mug holder''}\\[1pt]
& grasp & lift & hang & release\\[1pt]
\wrrows{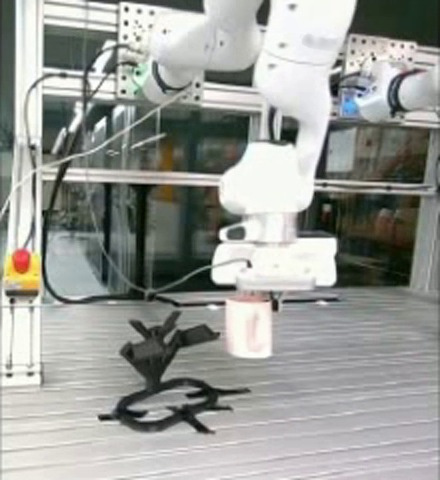}
\end{tabular}\hspace{14pt}%
\begin{tabular}{@{}m{15pt}*{4}{>{\centering\arraybackslash}m{0.9167\wmh}}@{}}
\multicolumn{5}{c}{\small\textbf{Bottle cap}}\\[-1pt]
\multicolumn{5}{c}{\scriptsize``open the bottle by unscrewing the green cap and drop the cap on the table''}\\[1pt]
& grasp & twist & cap off & drop\\[1pt]
\wrrows{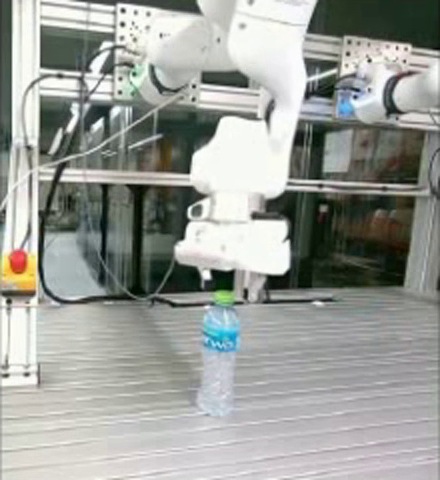}
\end{tabular}}
\caption{\textbf{Given the actions, our world model predicts the mug and bottle-cap tasks under a novel view.} Layout of Fig.~5 (right), with the third-person camera at the canonical pose and in a novel view. Each predicted frame (orange) is 1.5\,s after the last observed frame, and every 1.6\,s chunk restarts from observed frames, as the teacher reads the predicted future of one 1.6\,s action chunk from the current frame (\cref{sec:s_wm_train}). The supplementary video plays whole rollouts of all three tasks from both cameras, observed and predicted side by side.}
\label{fig:s_wm_real}
\end{figure*}

\begin{figure}[t]
\centering
\includegraphics[width=\columnwidth]{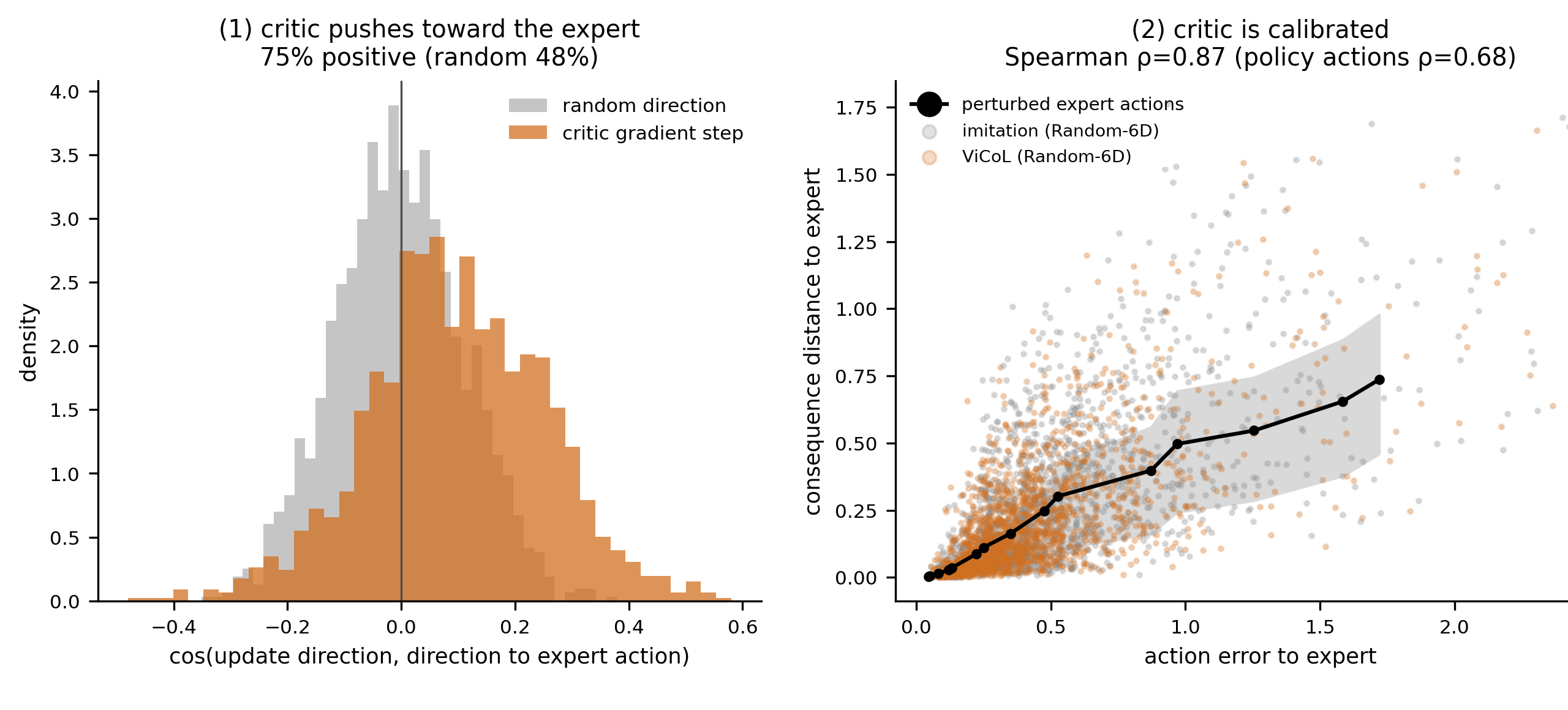}
\caption{\textbf{The frozen critic points the policy toward the demonstrated action} (critic test of \cref{tab:s_checks}, on 1{,}718 demonstration states of CoffeeServeMug, OpenSingleDoor, PnPCabToCounter, PnPCounterToStove and PnPStoveToCounter). (1) Cosine between the update given by the critic's action gradient and the direction to the demonstrated action, against random directions. (2) Consequence distance to the demonstration against action error, for demonstrated actions with added noise (black, mean and spread) and for the novel-view actions of the imitation policy and \method.}
\label{fig:s_critic}
\end{figure}

\textbf{Each link from the world model to the policy passes a direct test} (\cref{tab:s_checks}). Each stage must have one property. The world model must respond to the controls, since an instruction alone does not fix the motion (Sec.~3.2). The teacher's consequence must be specific to the action and the same from every camera (Sec.~3.3). The critic's action gradient must point toward better actions, because the policy learns from this gradient (Sec.~3.4). The tests of the action are far above chance, and the consequence of a state barely changes when the external cameras move. \Cref{fig:s_critic} shows the critic test in detail. It also shows that the critic ranks actions by how wrong they are. The consequence distance it predicts grows with the action error, with a Spearman correlation of 0.87 for demonstrated actions with added noise and 0.68 for the novel-view actions of the imitation policy and \method.

\subsection{Gains and Action Analysis on RoboCasa}
\label{sec:s_analysis}
\definecolor{pcCan}{RGB}{31,119,180}\definecolor{pcMov}{RGB}{214,39,40}\definecolor{bcC}{RGB}{98,155,206}
\newcommand{\spP}[1]{\includegraphics[width=\linewidth]{#1}}
\newcommand{\spT}[3]{\begin{tabular}{@{}c@{}}\includegraphics[height=0.095\textwidth]{#1}\\[-1pt]\textcolor{#2}{\textbf{#3}}\end{tabular}}
\newcommand{\spRow}[1]{\rotatebox{90}{\parbox{0.143\textwidth}{\centering\bfseries #1}}}
\newcommand{\spHd}[3]{\begin{tabular}{@{}c@{}}\textbf{\textcolor{#1}{#2}}\\[-1pt]\textbf{\textcolor{#1}{#3}}\end{tabular}}
\newsavebox{\spbox}
\begin{figure*}[t]
\centering
\sbox{\spbox}{\footnotesize%
\setlength{\tabcolsep}{1.2pt}%
\renewcommand{\arraystretch}{1.0}%
\newcolumntype{P}{>{\centering\arraybackslash}m{0.148\textwidth}}%
\begin{tabular}{@{}m{18pt}PPP@{\hspace{12pt}}PPP@{}}
& \multicolumn{3}{c}{\small\textbf{OpenSingleDoor}} & \multicolumn{3}{c}{\small\textbf{PnPCounterToStove}}\\[-1pt]
& \multicolumn{3}{c}{open a single door} & \multicolumn{3}{c}{move an object from the counter to the stove}\\[1pt]
& \multicolumn{3}{c}{\spT{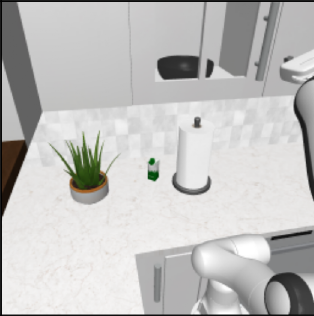}{cnC}{canonical view}\hspace{3pt}\spT{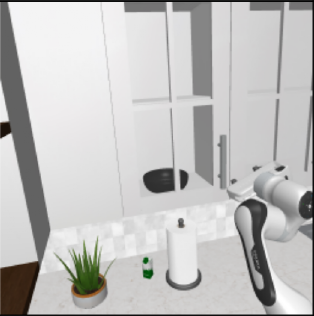}{nvC}{novel view}} & \multicolumn{3}{c}{\spT{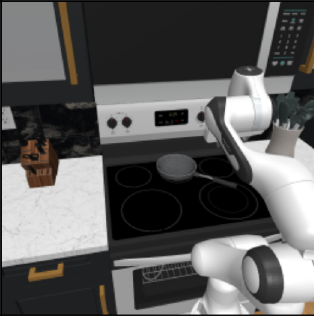}{cnC}{canonical view}\hspace{3pt}\spT{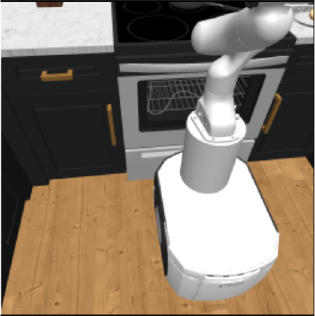}{nvC}{novel view}}\\
\cmidrule(l{0.5em}r{10.2pt}){2-4}\cmidrule(l{4pt}r{0.5em}){5-7}
& \multicolumn{3}{c}{{\color{pcCan}$\bullet$}~canonical vs {\color{pcMov}$\blacktriangle$}~\textcolor{nvC}{\textbf{novel view}}} & \multicolumn{3}{c}{{\color{pcCan}$\bullet$}~canonical vs {\color{pcMov}$\blacktriangle$}~\textcolor{nvC}{\textbf{novel view}}}\\
& \spHd{black!70}{Pretrained}{} & \spHd{bcC!80!black}{Imitation}{fine-tuned} & \spHd{oursC}{+ \method}{(ours)} & \spHd{black!70}{Pretrained}{} & \spHd{bcC!80!black}{Imitation}{fine-tuned} & \spHd{oursC}{+ \method}{(ours)}\\
\spRow{(a) predicted actions} & \spP{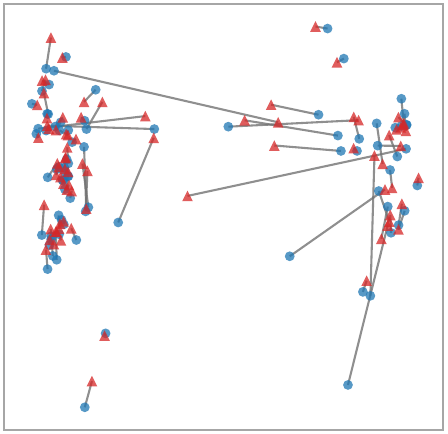} & \spP{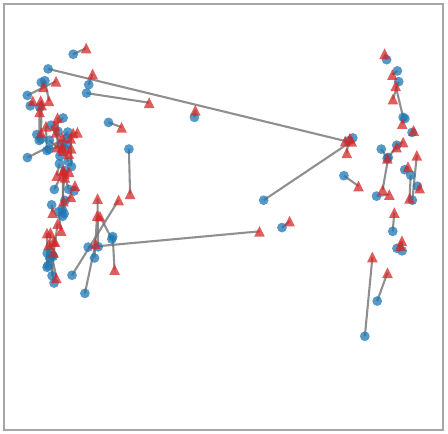} & \spP{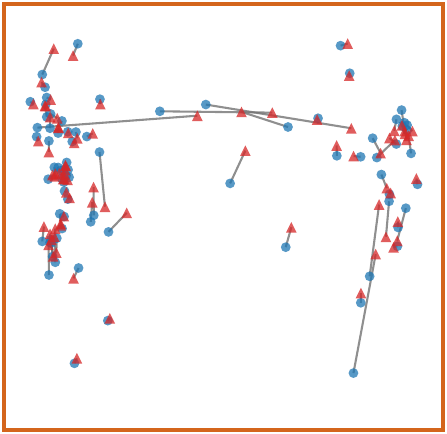} & \spP{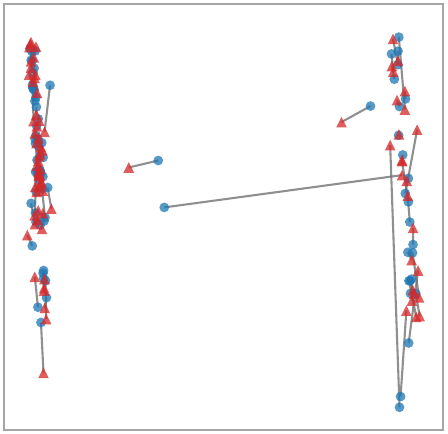} & \spP{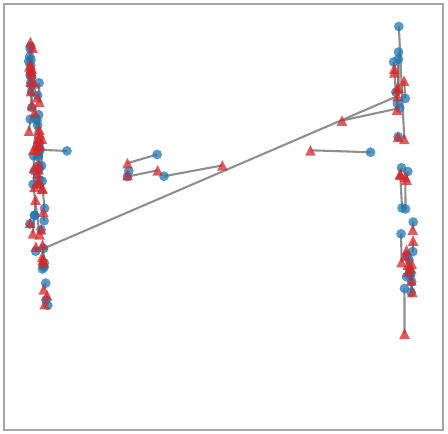} & \spP{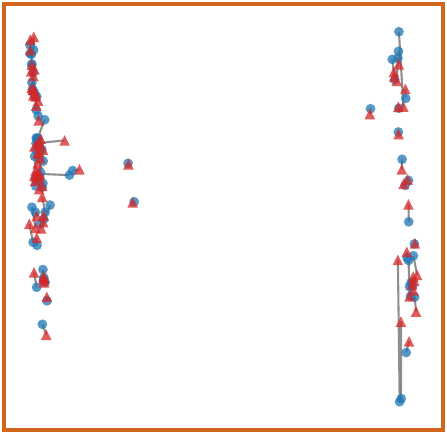}\\[1pt]
\spRow{(b) action distance} & \spP{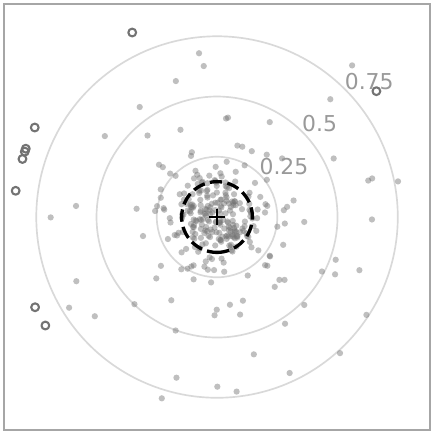} & \spP{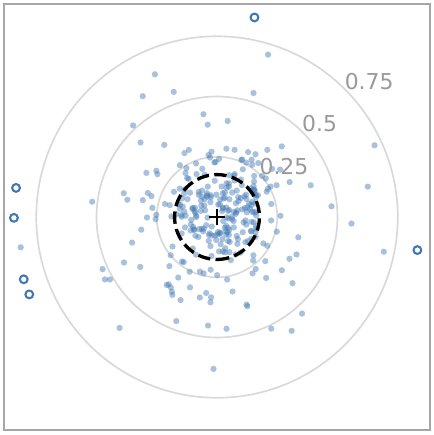} & \spP{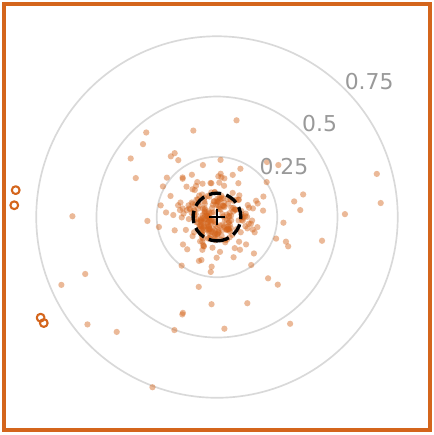} & \spP{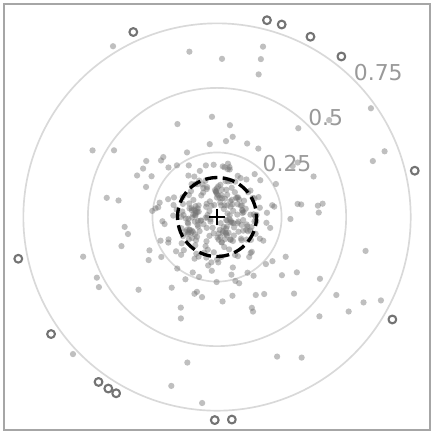} & \spP{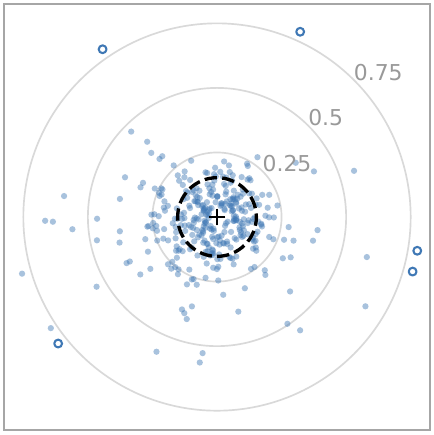} & \spP{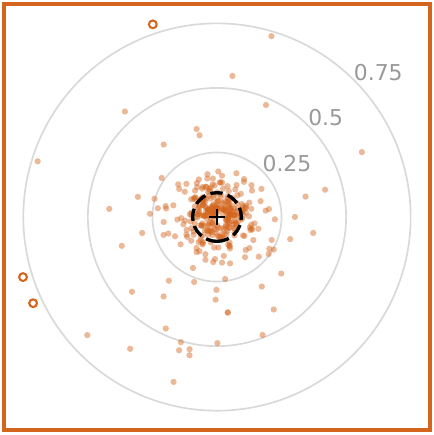}\\[1pt]
& median 0.15 & median 0.18 & \textcolor{oursC}{\textbf{median 0.10}} & median 0.15 & median 0.15 & \textcolor{oursC}{\textbf{median 0.09}}\\
& success 27\% & success 47\% & \textcolor{oursC}{\textbf{success 70\%}} & success 33\% & success 33\% & \textcolor{oursC}{\textbf{success 57\%}}
\end{tabular}}%
\leavevmode\rlap{\hspace{\dimexpr 31.2pt+0.444\textwidth\relax}\textcolor{black!35}{\vrule width 0.5pt height \ht\spbox depth \dp\spbox}}\usebox{\spbox}
\vspace{0.5mm}
\caption{\textbf{Same state, new camera: imitation lets the action drift, \method keeps it close} (OpenSingleDoor and PnPCounterToStove). Each GR00T~N1.6 policy predicts an action for the same robot state from the canonical camera ({\color{pcCan}$\bullet$}) and a novel view ({\color{pcMov}$\blacktriangle$}). (a) A line joins the two actions of a state, in a 2D projection shared by the three policies. (b) Each dot is one state at its action distance (\cref{sec:s_analysis}), dashed circle: median. Imitation fine-tuning and \method use the same data. Layout as in Fig.~7 (left).}
\label{fig:s_pairs_a}
\end{figure*}

\begin{figure*}[t]
\centering
\sbox{\spbox}{\footnotesize%
\setlength{\tabcolsep}{1.2pt}%
\renewcommand{\arraystretch}{1.0}%
\newcolumntype{P}{>{\centering\arraybackslash}m{0.148\textwidth}}%
\begin{tabular}{@{}m{18pt}PPP@{\hspace{12pt}}PPP@{}}
& \multicolumn{3}{c}{\small\textbf{TurnOffSinkFaucet}} & \multicolumn{3}{c}{\small\textbf{TurnOnStove}}\\[-1pt]
& \multicolumn{3}{c}{turn off the sink faucet} & \multicolumn{3}{c}{turn on a burner of the stove}\\[1pt]
& \multicolumn{3}{c}{\spT{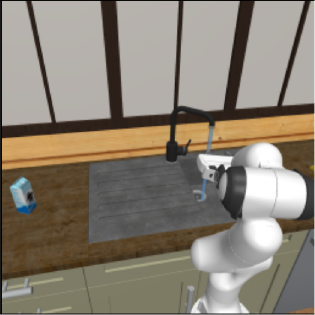}{cnC}{canonical view}\hspace{3pt}\spT{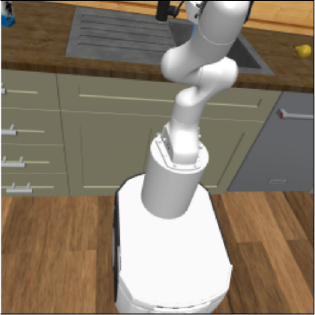}{nvC}{novel view}} & \multicolumn{3}{c}{\spT{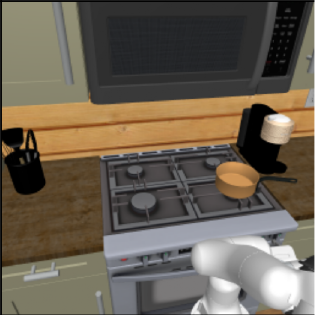}{cnC}{canonical view}\hspace{3pt}\spT{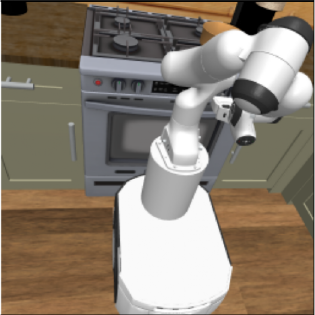}{nvC}{novel view}}\\
\cmidrule(l{0.5em}r{10.2pt}){2-4}\cmidrule(l{4pt}r{0.5em}){5-7}
& \multicolumn{3}{c}{{\color{pcCan}$\bullet$}~canonical vs {\color{pcMov}$\blacktriangle$}~\textcolor{nvC}{\textbf{novel view}}} & \multicolumn{3}{c}{{\color{pcCan}$\bullet$}~canonical vs {\color{pcMov}$\blacktriangle$}~\textcolor{nvC}{\textbf{novel view}}}\\
& \spHd{black!70}{Pretrained}{} & \spHd{bcC!80!black}{Imitation}{fine-tuned} & \spHd{oursC}{+ \method}{(ours)} & \spHd{black!70}{Pretrained}{} & \spHd{bcC!80!black}{Imitation}{fine-tuned} & \spHd{oursC}{+ \method}{(ours)}\\
\spRow{(a) predicted actions} & \spP{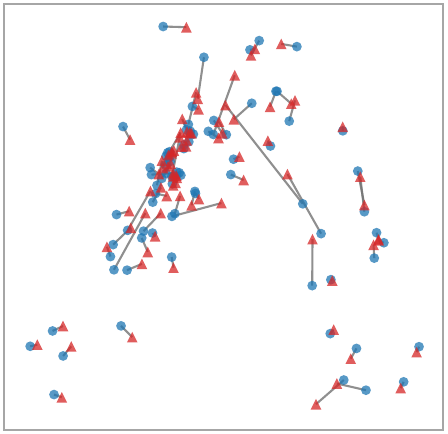} & \spP{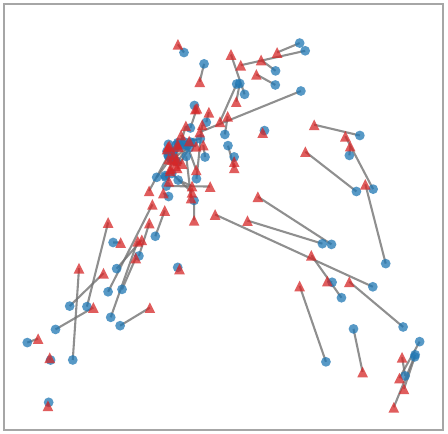} & \spP{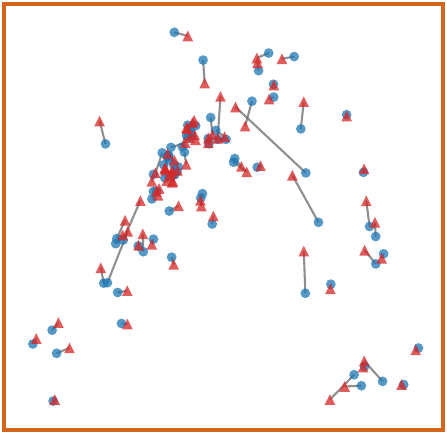} & \spP{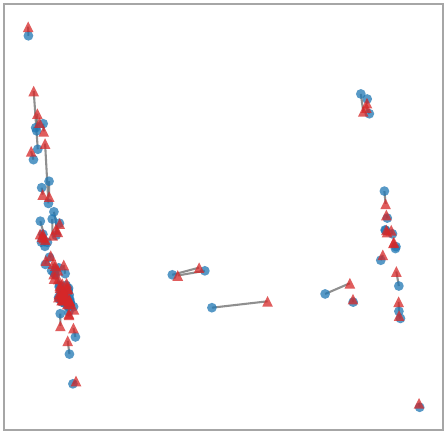} & \spP{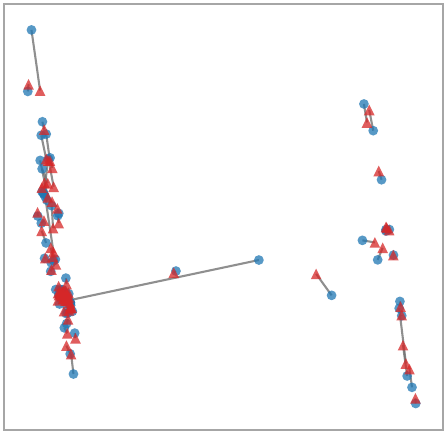} & \spP{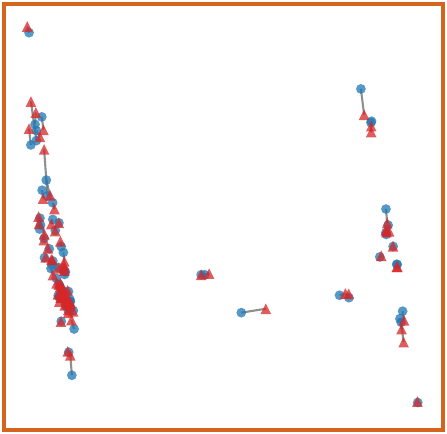}\\[1pt]
\spRow{(b) action distance} & \spP{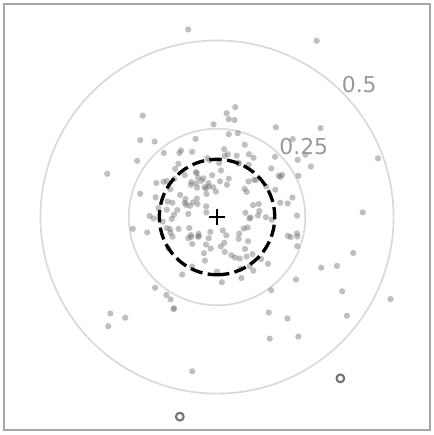} & \spP{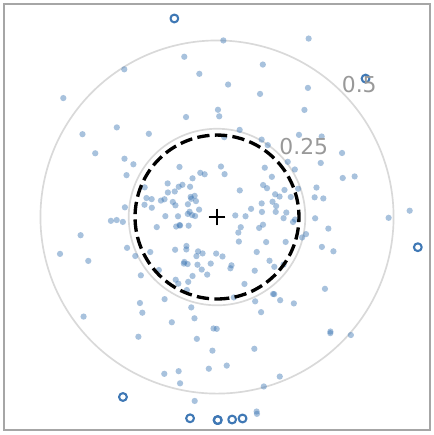} & \spP{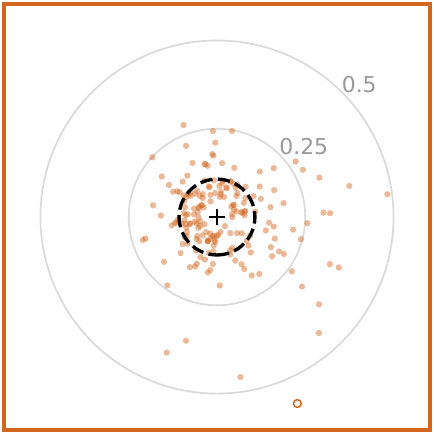} & \spP{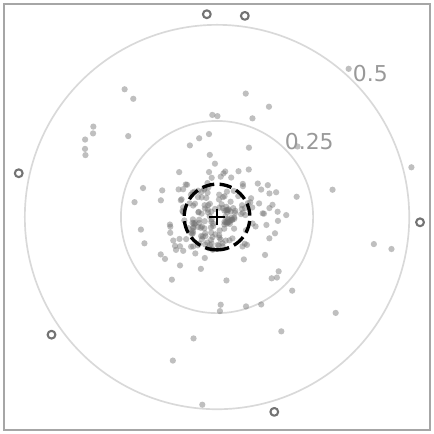} & \spP{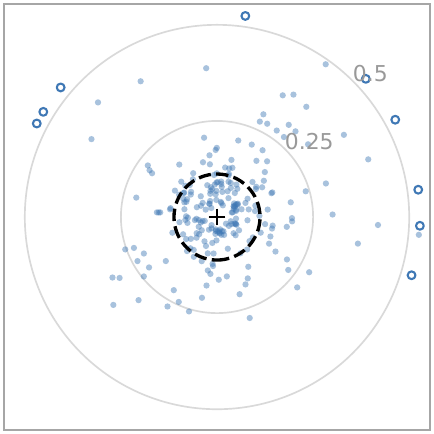} & \spP{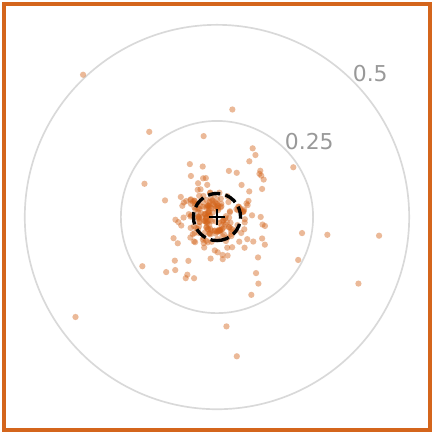}\\[1pt]
& median 0.16 & median 0.23 & \textcolor{oursC}{\textbf{median 0.11}} & median 0.09 & median 0.11 & \textcolor{oursC}{\textbf{median 0.06}}\\
& success 63\% & success 67\% & \textcolor{oursC}{\textbf{success 90\%}} & success 50\% & success 50\% & \textcolor{oursC}{\textbf{success 70\%}}
\end{tabular}}%
\leavevmode\rlap{\hspace{\dimexpr 31.2pt+0.444\textwidth\relax}\textcolor{black!35}{\vrule width 0.5pt height \ht\spbox depth \dp\spbox}}\usebox{\spbox}
\vspace{0.5mm}
\caption{\textbf{Same state, new camera: imitation lets the action drift, \method keeps it close} (TurnOffSinkFaucet and TurnOnStove). Each GR00T~N1.6 policy predicts an action for the same robot state from the canonical camera ({\color{pcCan}$\bullet$}) and a novel view ({\color{pcMov}$\blacktriangle$}). (a) A line joins the two actions of a state, in a 2D projection shared by the three policies. (b) Each dot is one state at its action distance (\cref{sec:s_analysis}), dashed circle: median. Imitation fine-tuning and \method use the same data. Layout as in Fig.~7 (left).}
\label{fig:s_pairs_b}
\end{figure*}
\textbf{On RoboCasa, the novel-view gains of Tab.~2 are not evaluation noise} (\cref{tab:s_ci}). All methods share the three seeds of each task, but not the exact camera poses or the rollouts. On all three backbones, the whole 95\% interval of the novel-view gain over imitation lies above zero. For the canonical change of GR00T~N1.6, the interval includes zero, which is what ``without losing canonical success'' states.

\begin{table}[t]
\centering
\caption{\textbf{Gain of \method over imitation, with 95\% intervals} (points, Tab.~2). Each interval is for the difference between the success rates of the two methods, from 720 episodes each per condition, by Newcombe's method~\cite{newcombe1998interval}, which combines the Wilson score intervals of the two rates.}
\label{tab:s_ci}
\tabfont
\setlength{\tabcolsep}{3pt}
\begin{tabular*}{\columnwidth}{@{\extracolsep{\fill}}lcc}
\toprule
Backbone & Canonical & Novel view \\
\midrule
Diffusion Policy & $+12.6$ \,[$8.3$, $16.8$] & $+23.5$ \,[$19.6$, $27.4$] \\
\pizero & $+9.7$ \,[$4.5$, $14.8$] & $+24.6$ \,[$20.1$, $28.9$] \\
GR00T~N1.6 & $+1.0$ \,[$-3.7$, $5.7$] & $+12.9$ \,[$7.8$, $17.9$] \\
\bottomrule
\end{tabular*}
\end{table}

Sec.~4.4 then tests one explanation of the gain: under a novel view, a policy may mistake the view for a different moment of the task and execute the action of that moment. An action is the first 12 steps of the predicted chunk in the critic's normalized action space. The \emph{action distance} of a state is the distance between its canonical and novel-view actions, divided by the median distance between the canonical actions of two different states of the same task. A distance of 1 thus means as far apart as two different states. As in Sec.~4.4, a state is \emph{mistaken} when its novel-view action is closer to the canonical action of another state than to its own. Another state means another demonstration, or a moment more than 10\% of the task away.

\textbf{\method keeps the novel-view action closest to the canonical one and mistakes the moment least often} (\cref{tab:s_analysis}). On every task of the analysis, imitation fine-tuning raises the share of mistaken states over the pretrained policy, and \method lowers it below the pretrained policy. Imitation sees the same training views, so the difference comes from judging the policy's own actions by their consequences. Fig.~7 (left) shows CloseDoubleDoor, and \cref{fig:s_pairs_a,fig:s_pairs_b} show the other four.

\begin{table}[t]
\centering
\caption{\textbf{Action analysis on the five tasks of Sec.~4.4} (the pretrained, imitation and \method versions of GR00T~N1.6). Distance: median action distance. Mistaken: share of mistaken states. Success: novel view, 30 episodes per task. P: pretrained, I: imitation, V: \method.}
\label{tab:s_analysis}
\tabfont
\setlength{\tabcolsep}{1.6pt}
\begin{tabular*}{\columnwidth}{@{\extracolsep{\fill}}lr ccc ccc ccc}
\toprule
 & & \multicolumn{3}{c}{Distance $\downarrow$} & \multicolumn{3}{c}{Mistaken (\%) $\downarrow$} & \multicolumn{3}{c}{Success (\%) $\uparrow$} \\
\cmidrule(lr){3-5}\cmidrule(lr){6-8}\cmidrule(lr){9-11}
Task & States & P & I & V & P & I & V & P & I & V \\
\midrule
CloseDoubleDoor & 477 & 0.29 & 0.31 & \textbf{0.18} & 44.0 & 54.3 & \textbf{26.2} & 43 & 20 & \textbf{60} \\
OpenSingleDoor & 317 & 0.15 & 0.18 & \textbf{0.10} & 24.6 & 41.0 & \textbf{14.8} & 27 & 47 & \textbf{70} \\
PnPCounterToStove & 361 & 0.15 & 0.15 & \textbf{0.09} & 31.0 & 41.3 & \textbf{16.9} & 33 & 33 & \textbf{57} \\
TurnOffSinkFaucet & 194 & 0.16 & 0.23 & \textbf{0.11} & 12.9 & 39.2 & \textbf{4.6} & 63 & 67 & \textbf{90} \\
TurnOnStove & 249 & 0.09 & 0.11 & \textbf{0.06} & 12.0 & 18.5 & \textbf{6.0} & 50 & 50 & \textbf{70} \\
\midrule
All five & 1{,}598 & & & & 28.5 & 41.3 & \textbf{16.1} & & & \\
\bottomrule
\end{tabular*}
\end{table}

\subsection{Real-Robot Results}
\label{sec:s_real}
\textbf{\method raises success on every task under every camera condition} (\cref{tab:s_real}). The table gives the trials behind Fig.~8, for the three tasks, each with the canonical camera, a novel view and a shaking camera. Neither policy sees a novel or moving camera in training, yet with a novel view success at least triples on every task, and with the shaking camera it rises several-fold. The supplementary video shows the two policies side by side on each task under each camera condition, followed by these success rates.

\begin{table}[!htb]
\centering
\caption{\textbf{Real-robot success} (successful trials out of 50, the data of Fig.~8). FT: GR00T~N1.6 fine-tuned by imitation. V: + \method. The supplementary video shows example trials of each task and condition.}
\label{tab:s_real}
\tabfont
\setlength{\tabcolsep}{3pt}
\begin{tabular*}{\columnwidth}{@{\extracolsep{\fill}}l cc cc cc}
\toprule
 & \multicolumn{2}{c}{Canonical} & \multicolumn{2}{c}{Novel view} & \multicolumn{2}{c}{Shaking} \\
\cmidrule(lr){2-3}\cmidrule(lr){4-5}\cmidrule(lr){6-7}
Task & FT & V & FT & V & FT & V \\
\midrule
Plate & 23 & \textbf{33} & 8 & \textbf{27} & 3 & \textbf{20} \\
Mug & 24 & \textbf{31} & 7 & \textbf{21} & 4 & \textbf{19} \\
Bottle cap & 19 & \textbf{22} & 5 & \textbf{19} & 0 & \textbf{13} \\
\bottomrule
\end{tabular*}
\end{table}

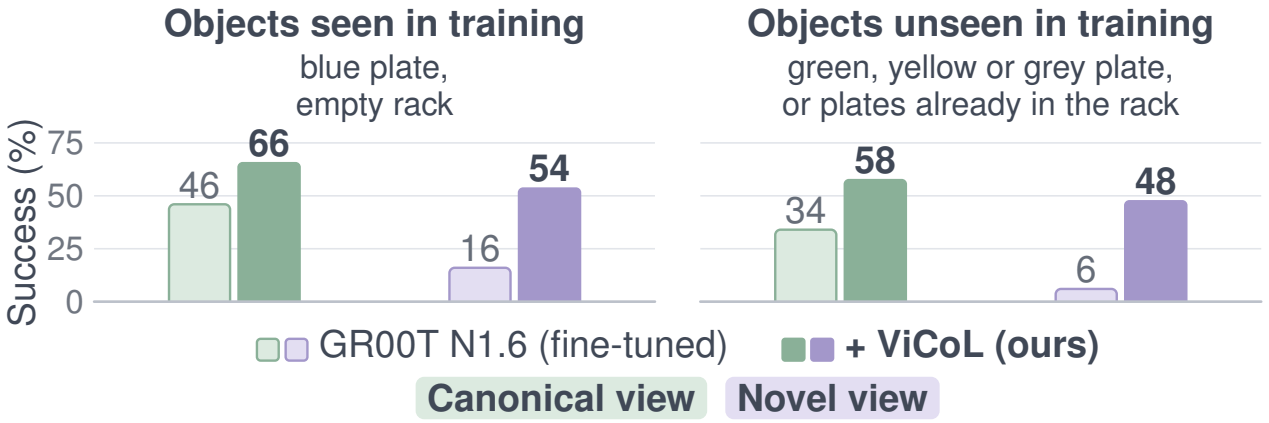
\begin{figure}[!htb]
\centering
\begin{tikzpicture}[x=1cm,y=1cm,font=\sffamily]
\definecolor{rbInk}{RGB}{64,72,86}
\node[rbInk,font=\sffamily\fontsize{7}{7.98}\selectfont,rotate=90,inner sep=0,anchor=north] at (0,0.5250) {Success (\%)};
\node[rbInk!75,font=\sffamily\fontsize{6.2}{7.07}\selectfont,anchor=east,inner sep=0] at (0.5200,0.0000) {0};
\node[rbInk!75,font=\sffamily\fontsize{6.2}{7.07}\selectfont,anchor=east,inner sep=0] at (0.5200,0.3500) {25};
\node[rbInk!75,font=\sffamily\fontsize{6.2}{7.07}\selectfont,anchor=east,inner sep=0] at (0.5200,0.7000) {50};
\node[rbInk!75,font=\sffamily\fontsize{6.2}{7.07}\selectfont,anchor=east,inner sep=0] at (0.5200,1.0500) {75};
\draw[draw={rgb,255:red,226;green,229;blue,234},line width=0.3pt] (0.5800,0.3500) -- (4.2900,0.3500);
\draw[draw={rgb,255:red,226;green,229;blue,234},line width=0.3pt] (0.5800,0.7000) -- (4.2900,0.7000);
\draw[draw={rgb,255:red,226;green,229;blue,234},line width=0.3pt] (0.5800,1.0500) -- (4.2900,1.0500);
\node[rbInk,anchor=south,align=center,inner sep=0,font=\sffamily\fontsize{6.1}{6.95}\selectfont] at (2.4350,1.1800) {{\fontsize{7}{7.98}\selectfont\bfseries Objects seen in training}\\[1pt]blue plate,\\empty rack};
\filldraw[fill={rgb,255:red,220;green,234;blue,224},draw={rgb,255:red,138;green,176;blue,152},line width=0.45pt,line join=round] (1.0755,0) -- (1.0755,0.6090) arc[start angle=180,end angle=90,radius=0.0350] -- (1.4445,0.6440) arc[start angle=90,end angle=0,radius=0.0350] -- (1.4795,0);
\fill[fill={rgb,255:red,138;green,176;blue,152}] (1.5275,0) -- (1.5275,0.8890) arc[start angle=180,end angle=90,radius=0.0350] -- (1.9125,0.9240) arc[start angle=90,end angle=0,radius=0.0350] -- (1.9475,0) -- cycle;
\node[rbInk!80,font=\sffamily\fontsize{7}{7.98}\selectfont,anchor=south,inner sep=0.9pt] at (1.2775,0.6440) {46};
\node[rbInk,font=\sffamily\bfseries\fontsize{7}{7.98}\selectfont,anchor=south,inner sep=0.9pt] at (1.7375,0.9240) {66};
\filldraw[fill={rgb,255:red,227;green,222;blue,242},draw={rgb,255:red,163;green,151;blue,202},line width=0.45pt,line join=round] (2.9305,0) -- (2.9305,0.1890) arc[start angle=180,end angle=90,radius=0.0350] -- (3.2995,0.2240) arc[start angle=90,end angle=0,radius=0.0350] -- (3.3345,0);
\fill[fill={rgb,255:red,163;green,151;blue,202}] (3.3825,0) -- (3.3825,0.7210) arc[start angle=180,end angle=90,radius=0.0350] -- (3.7675,0.7560) arc[start angle=90,end angle=0,radius=0.0350] -- (3.8025,0) -- cycle;
\node[rbInk!80,font=\sffamily\fontsize{7}{7.98}\selectfont,anchor=south,inner sep=0.9pt] at (3.1325,0.2240) {16};
\node[rbInk,font=\sffamily\bfseries\fontsize{7}{7.98}\selectfont,anchor=south,inner sep=0.9pt] at (3.5925,0.7560) {54};
\draw[draw={rgb,255:red,188;green,193;blue,202},line width=0.5pt,line cap=round] (0.5800,0) -- (4.2900,0);
\draw[draw={rgb,255:red,226;green,229;blue,234},line width=0.3pt] (4.5900,0.3500) -- (8.3000,0.3500);
\draw[draw={rgb,255:red,226;green,229;blue,234},line width=0.3pt] (4.5900,0.7000) -- (8.3000,0.7000);
\draw[draw={rgb,255:red,226;green,229;blue,234},line width=0.3pt] (4.5900,1.0500) -- (8.3000,1.0500);
\node[rbInk,anchor=south,align=center,inner sep=0,font=\sffamily\fontsize{6.1}{6.95}\selectfont] at (6.4450,1.1800) {{\fontsize{7}{7.98}\selectfont\bfseries Objects unseen in training}\\[1pt]green, yellow or grey plate,\\or plates already in the rack};
\filldraw[fill={rgb,255:red,220;green,234;blue,224},draw={rgb,255:red,138;green,176;blue,152},line width=0.45pt,line join=round] (5.0855,0) -- (5.0855,0.4410) arc[start angle=180,end angle=90,radius=0.0350] -- (5.4545,0.4760) arc[start angle=90,end angle=0,radius=0.0350] -- (5.4895,0);
\fill[fill={rgb,255:red,138;green,176;blue,152}] (5.5375,0) -- (5.5375,0.7770) arc[start angle=180,end angle=90,radius=0.0350] -- (5.9225,0.8120) arc[start angle=90,end angle=0,radius=0.0350] -- (5.9575,0) -- cycle;
\node[rbInk!80,font=\sffamily\fontsize{7}{7.98}\selectfont,anchor=south,inner sep=0.9pt] at (5.2875,0.4760) {34};
\node[rbInk,font=\sffamily\bfseries\fontsize{7}{7.98}\selectfont,anchor=south,inner sep=0.9pt] at (5.7475,0.8120) {58};
\filldraw[fill={rgb,255:red,227;green,222;blue,242},draw={rgb,255:red,163;green,151;blue,202},line width=0.45pt,line join=round] (6.9405,0) -- (6.9405,0.0490) arc[start angle=180,end angle=90,radius=0.0350] -- (7.3095,0.0840) arc[start angle=90,end angle=0,radius=0.0350] -- (7.3445,0);
\fill[fill={rgb,255:red,163;green,151;blue,202}] (7.3925,0) -- (7.3925,0.6370) arc[start angle=180,end angle=90,radius=0.0350] -- (7.7775,0.6720) arc[start angle=90,end angle=0,radius=0.0350] -- (7.8125,0) -- cycle;
\node[rbInk!80,font=\sffamily\fontsize{7}{7.98}\selectfont,anchor=south,inner sep=0.9pt] at (7.1425,0.0840) {6};
\node[rbInk,font=\sffamily\bfseries\fontsize{7}{7.98}\selectfont,anchor=south,inner sep=0.9pt] at (7.6025,0.6720) {48};
\draw[draw={rgb,255:red,188;green,193;blue,202},line width=0.5pt,line cap=round] (4.5900,0) -- (8.3000,0);
\node[rbInk,inner sep=0,anchor=north,font=\sffamily\fontsize{7}{7.98}\selectfont] at (4.4400,-0.1800) {\tikz[x=1cm,y=1cm,baseline=0.03cm]{\filldraw[fill={rgb,255:red,220;green,234;blue,224},draw={rgb,255:red,138;green,176;blue,152},line width=0.45pt,rounded corners=0.7pt] (0.0080,0.008) rectangle ++(0.1440,0.1440);\filldraw[fill={rgb,255:red,227;green,222;blue,242},draw={rgb,255:red,163;green,151;blue,202},line width=0.45pt,rounded corners=0.7pt] (0.1980,0.008) rectangle ++(0.1440,0.1440);}\hspace{0.07cm}GR00T N1.6 (fine-tuned)\hspace{0.35cm}\tikz[x=1cm,y=1cm,baseline=0.03cm]{\fill[fill={rgb,255:red,138;green,176;blue,152},rounded corners=0.7pt] (0.0000,0) rectangle ++(0.1600,0.1600);\fill[fill={rgb,255:red,163;green,151;blue,202},rounded corners=0.7pt] (0.1900,0) rectangle ++(0.1600,0.1600);}\hspace{0.07cm}\textbf{+ \method{} (ours)}};
\node[inner sep=0,anchor=north] at (4.4400,-0.4900) {\tikz[baseline=(p.base)]{\node[fill={rgb,255:red,220;green,234;blue,224},rounded corners=1.6pt,inner xsep=2.2pt,inner ysep=1.4pt,font=\sffamily\bfseries\fontsize{7}{7.98}\selectfont,text=rbInk] (p) {Canonical view};}\hspace{0.12cm}\tikz[baseline=(p.base)]{\node[fill={rgb,255:red,227;green,222;blue,242},rounded corners=1.6pt,inner xsep=2.2pt,inner ysep=1.4pt,font=\sffamily\bfseries\fontsize{7}{7.98}\selectfont,text=rbInk] (p) {Novel view};}};
\end{tikzpicture}%
\vspace{-1mm}
\caption{\textbf{With objects unseen in training, \method keeps most of its novel-view success, and the baseline loses most of it.} Plate task, 50 trials per bar. Left: the blue plate and empty rack seen in training (the plate results of Fig.~8). Right: a plate of a new color, a rack that already holds plates, or both.}
\label{fig:s_plate_obj_bars}
\end{figure}

\textbf{With objects unseen in training, \method keeps most of its success under a novel view} (\cref{fig:s_plate_obj_bars,fig:s_plate_obj}). LIBERO-Plus shows in simulation that \method helps beyond camera changes (\cref{sec:s_libero}), and we run a similar test on the real robot. Both policies are trained with one blue plate and an empty dish rack. At test time, the plate is green, yellow or grey, the rack already holds other plates, or both. Under a novel view, \method then succeeds in 48\% of the trials and the baseline in 6\%. We attribute the gap to what each policy learns from. Imitation ties the action to the image, which the new objects and the camera both change. \method learns what the action does to the scene, and the outcome of the task, a plate upright in the rack, does not change with its color or with the plates already there. The supplementary video shows such episodes for each new plate color and for the filled rack.

\newlength{\poh}\setlength{\poh}{0.19\textwidth}
\newcommand{\poi}[1]{{\setlength{\fboxsep}{0pt}\setlength{\fboxrule}{0.4pt}\fcolorbox{black!30}{white}{\includegraphics[width=\dimexpr\poh-0.8pt\relax]{sfig/plate_obj/#1}}}}
\newcommand{\pol}[2]{\rotatebox{90}{\parbox{0.92\poh}{\centering\scriptsize\textbf{#1}\\[-1pt] #2}}}
\begin{figure*}[t]
\centering
{\footnotesize\setlength{\tabcolsep}{1.5pt}\renewcommand{\arraystretch}{1.0}%
\begin{tabular}{@{}m{16pt}*{4}{>{\centering\arraybackslash}m{\poh}}@{}}
& grasp & carry & insert & release\\[1pt]
\pol{Green plate}{new color, empty rack} & \poi{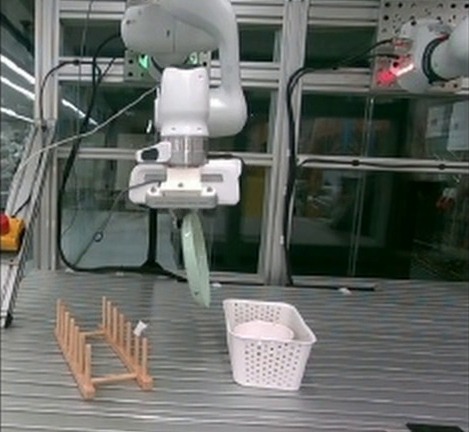} & \poi{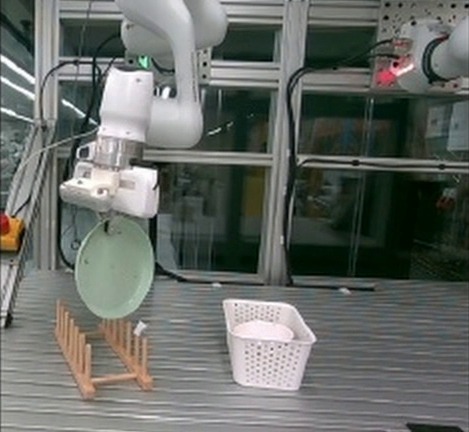} & \poi{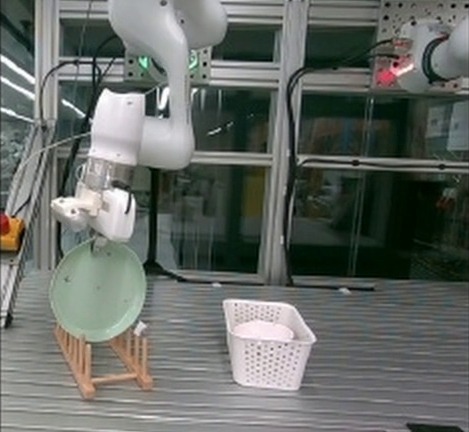} & \poi{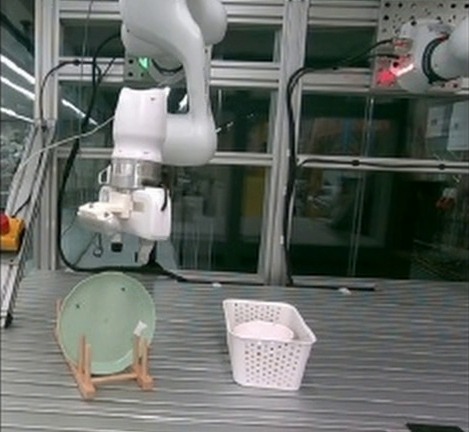}\\[1pt]
\pol{Yellow plate}{new color, empty rack} & \poi{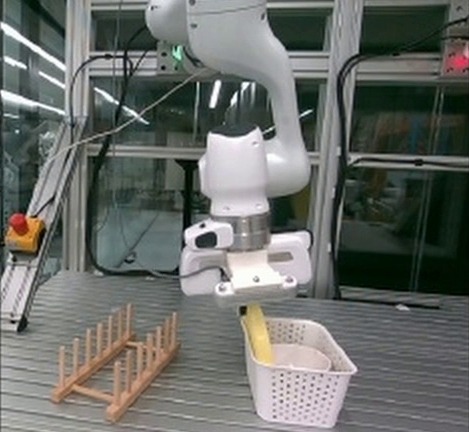} & \poi{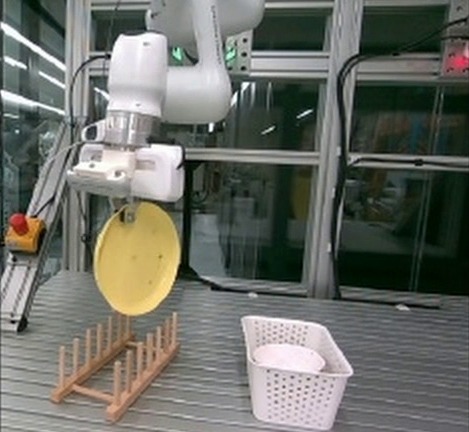} & \poi{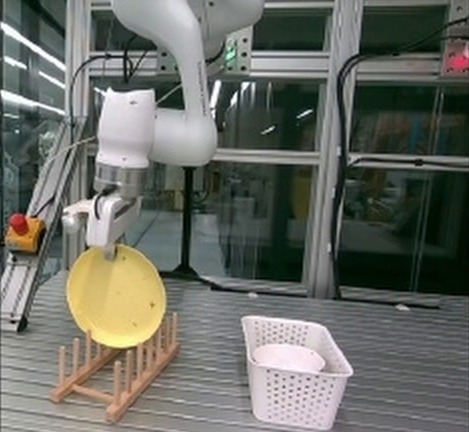} & \poi{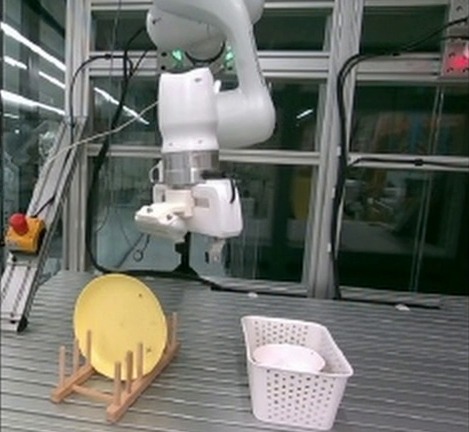}\\[1pt]
\pol{Grey plate}{new color, empty rack} & \poi{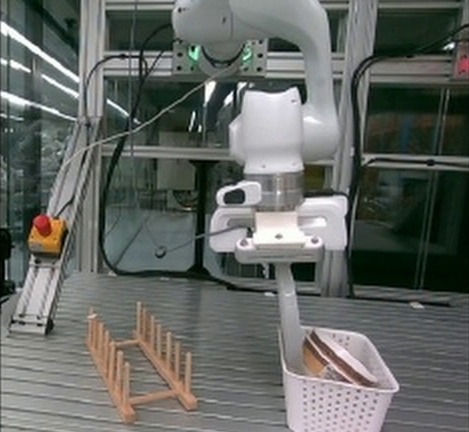} & \poi{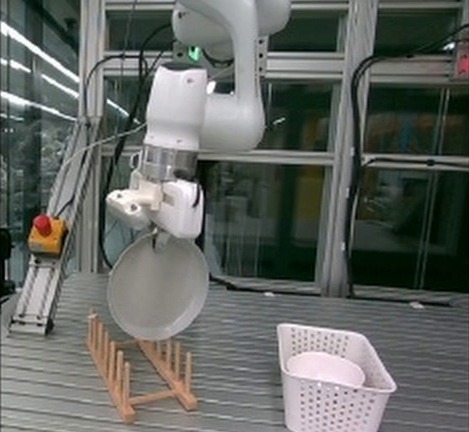} & \poi{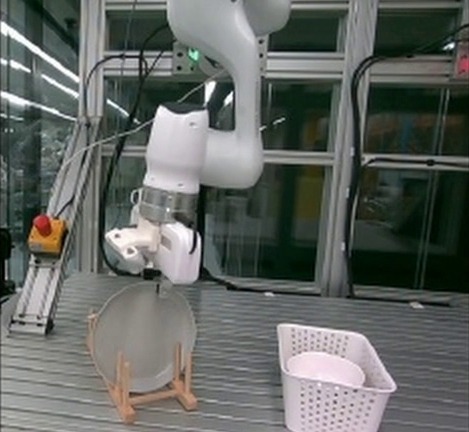} & \poi{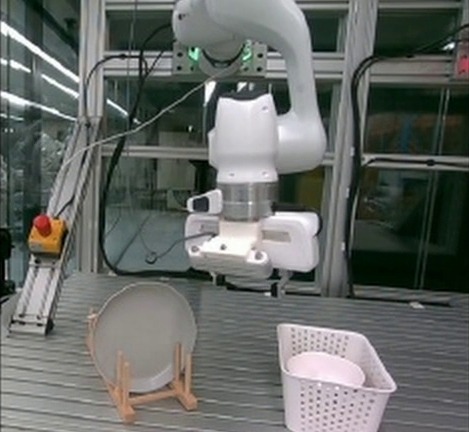}\\[1pt]
\pol{Blue plate}{rack already holds plates} & \poi{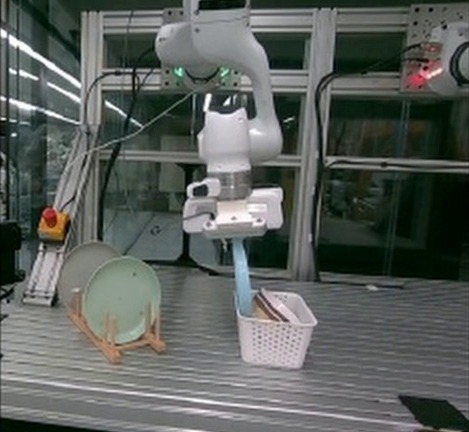} & \poi{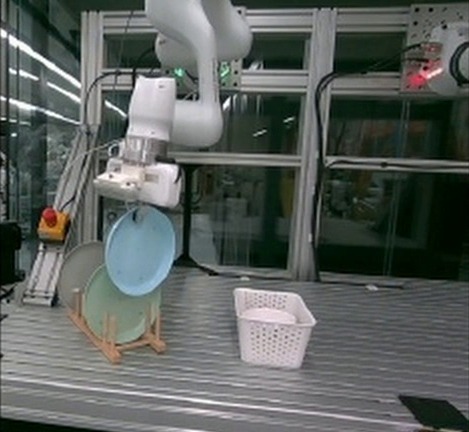} & \poi{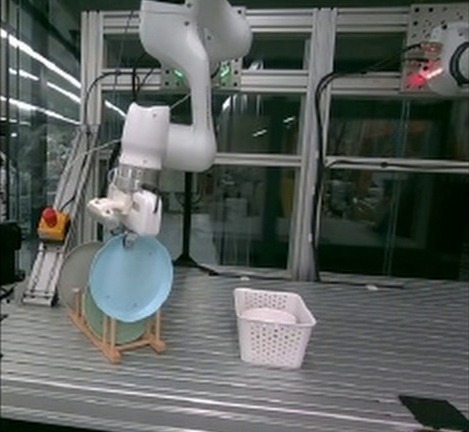} & \poi{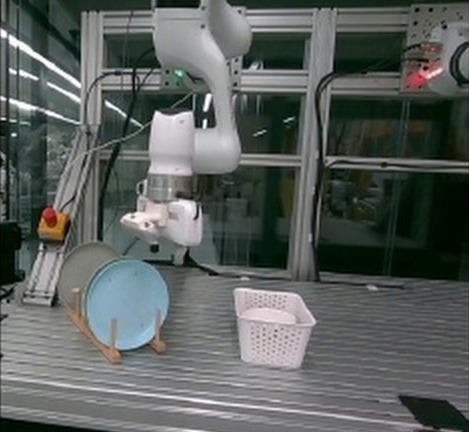}
\end{tabular}}
\caption{\textbf{Under a novel view, \method handles plate colors and a filled rack unseen in training.} GR00T~N1.6 + \method on the plate task, third-person camera. In training, the policy sees only the blue plate and an empty dish rack. Rows 1 to 3: a plate of a new color, with an empty rack. Row 4: the blue plate, with a rack that already holds two plates. Each episode uses a novel view, and in each the plate ends upright in the rack. The supplementary video plays such episodes.}
\label{fig:s_plate_obj}
\end{figure*}

\textbf{In the rollouts of all three tasks, the baseline fails at the grasp or the release} (Fig.~9, \cref{fig:s_mug,fig:s_bottle}). With the novel view, it misplaces the grasp. With the shaking camera, it never lets go of the plate or the mug, and it aims below the bottle cap. Holding on when it should release is the action of an earlier moment, the mistake that \cref{sec:s_analysis} measures in simulation. In the episodes shown, \method completes every stage. The supplementary video plays whole episodes of both policies side by side on each task, with the canonical camera, a novel view and the shaking camera, and each task ends with more \method episodes from other camera positions.

\textbf{On the other two real-robot tasks, \method keeps the action closer under a novel view and a shaking camera} (\cref{fig:s_real_pairs}). The figure repeats Fig.~7 (right) for the mug and bottle-cap tasks. In every condition, both the median and the mean action distance of \method are lower, and its action is the closer one for 62 to 83\% of the states. The closer actions go with higher success under the same cameras (\cref{tab:s_real}).

\definecolor{shC}{RGB}{170,70,100}
\newcommand{\rpRow}[1]{\rotatebox{90}{\parbox{0.104\textwidth}{\centering\bfseries #1}}}
\newsavebox{\rpbox}
\begin{figure*}[t]
\centering
\sbox{\rpbox}{\footnotesize%
\setlength{\tabcolsep}{1.2pt}%
\renewcommand{\arraystretch}{1.0}%
\newcolumntype{P}{>{\centering\arraybackslash}m{0.104\textwidth}}%
\begin{tabular}{@{}m{18pt}PP@{\hspace{6pt}}PP@{\hspace{12pt}}PP@{\hspace{6pt}}PP@{}}
& \multicolumn{4}{c}{\small\textbf{Mug}} & \multicolumn{4}{c}{\small\textbf{Bottle cap}}\\[-1pt]
& \multicolumn{4}{c}{\scriptsize``pick up the pink mug from the table and place it in the black mug holder''} & \multicolumn{4}{c}{\scriptsize``open the bottle by unscrewing the green cap and drop the cap on the table''}\\[1pt]
& \multicolumn{4}{c}{\begin{tabular}{@{}c@{}}\includegraphics[height=0.062\textwidth]{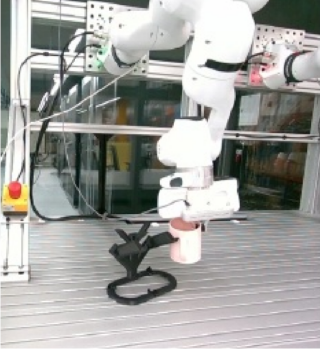}\\[-1pt]\textcolor{cnC}{\textbf{canonical view}}\end{tabular}\hspace{3pt}\begin{tabular}{@{}c@{}}\includegraphics[height=0.062\textwidth]{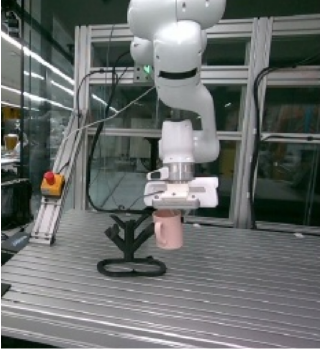}\\[-1pt]\textcolor{nvC}{\textbf{novel view}}\end{tabular}\hspace{3pt}\begin{tabular}{@{}c@{}}\includegraphics[height=0.062\textwidth]{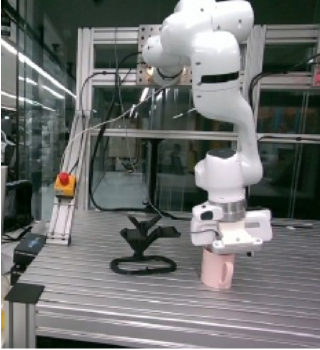}\\[-1pt]\textcolor{shC}{\textbf{shaking camera}}\end{tabular}}
& \multicolumn{4}{c}{\begin{tabular}{@{}c@{}}\includegraphics[height=0.062\textwidth]{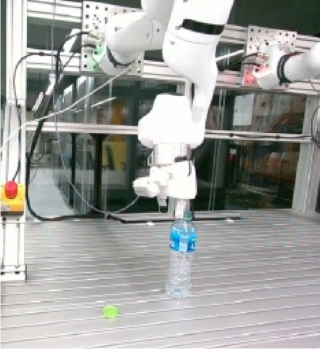}\\[-1pt]\textcolor{cnC}{\textbf{canonical view}}\end{tabular}\hspace{3pt}\begin{tabular}{@{}c@{}}\includegraphics[height=0.062\textwidth]{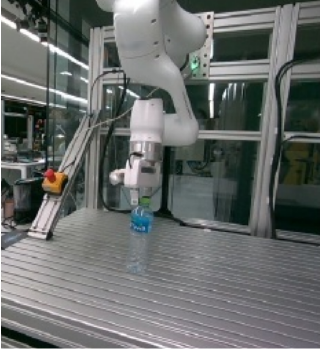}\\[-1pt]\textcolor{nvC}{\textbf{novel view}}\end{tabular}\hspace{3pt}\begin{tabular}{@{}c@{}}\includegraphics[height=0.062\textwidth]{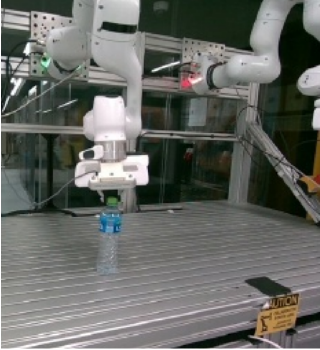}\\[-1pt]\textcolor{shC}{\textbf{shaking camera}}\end{tabular}}\\
\cmidrule(l{0.5em}r{9.2pt}){2-5}\cmidrule(l{3pt}r{0.5em}){6-9}
& \multicolumn{2}{c}{canonical vs \textcolor{nvC}{\textbf{novel view}}} & \multicolumn{2}{c}{canonical vs \textcolor{shC}{\textbf{shaking camera}}} & \multicolumn{2}{c}{canonical vs \textcolor{nvC}{\textbf{novel view}}} & \multicolumn{2}{c}{canonical vs \textcolor{shC}{\textbf{shaking camera}}}\\
& \spHd{bcC!80!black}{Imitation}{fine-tuned} & \spHd{oursC}{+ \method}{(ours)} & \spHd{bcC!80!black}{Imitation}{fine-tuned} & \spHd{oursC}{+ \method}{(ours)} & \spHd{bcC!80!black}{Imitation}{fine-tuned} & \spHd{oursC}{+ \method}{(ours)} & \spHd{bcC!80!black}{Imitation}{fine-tuned} & \spHd{oursC}{+ \method}{(ours)}\\
\rpRow{(a) predicted actions} & \includegraphics[width=\linewidth]{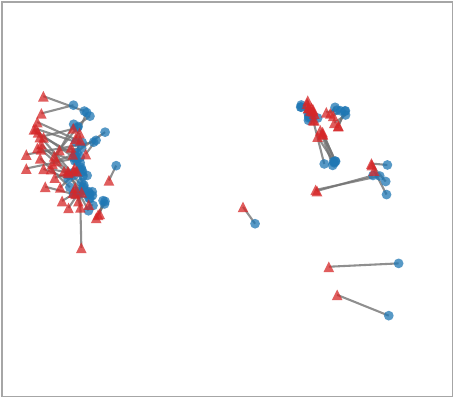} & \includegraphics[width=\linewidth]{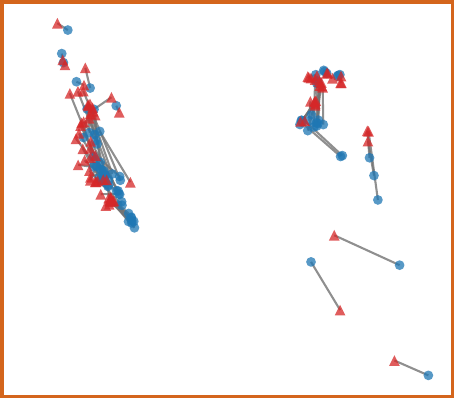} & \includegraphics[width=\linewidth]{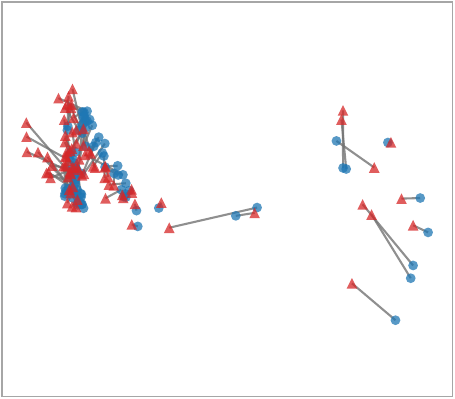} & \includegraphics[width=\linewidth]{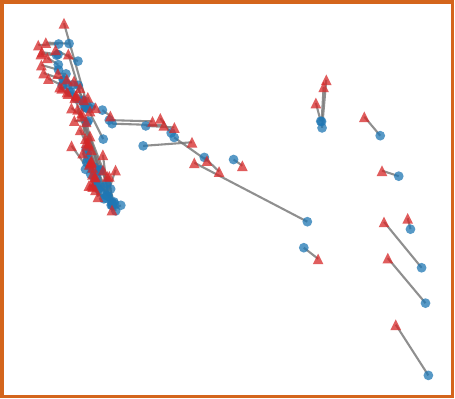} & \includegraphics[width=\linewidth]{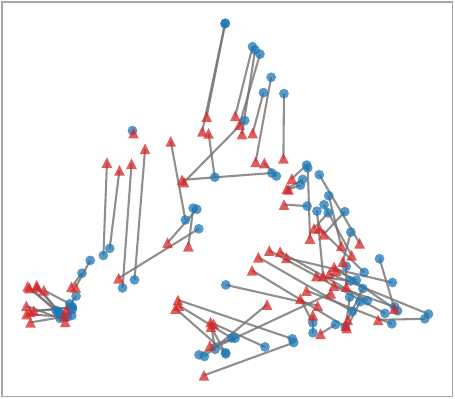} & \includegraphics[width=\linewidth]{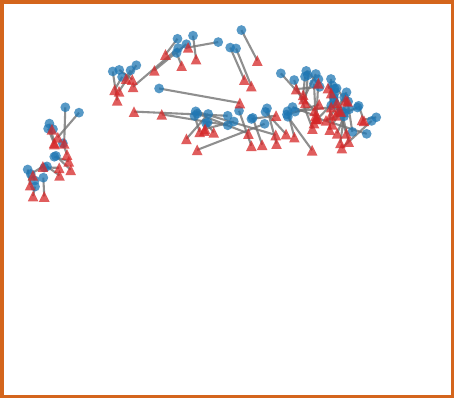} & \includegraphics[width=\linewidth]{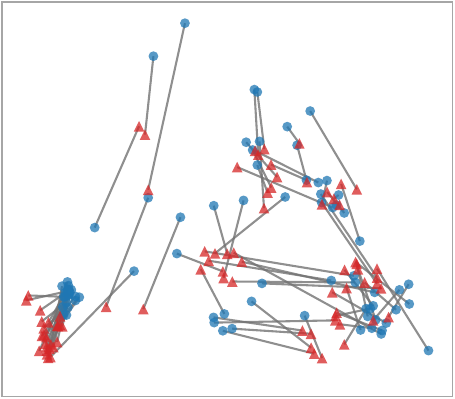} & \includegraphics[width=\linewidth]{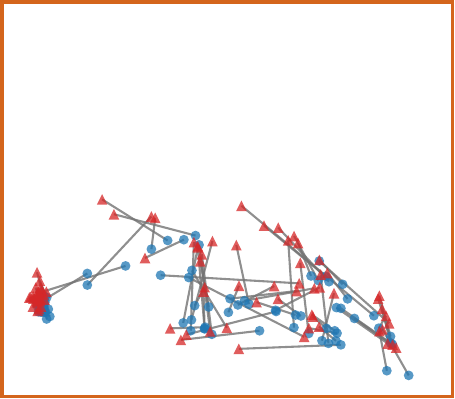}\\[1pt]
\rpRow{(b) action distance} & \includegraphics[width=\linewidth]{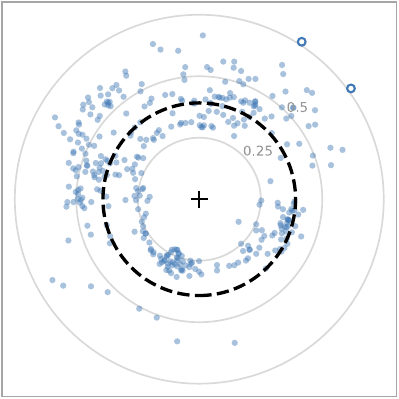} & \includegraphics[width=\linewidth]{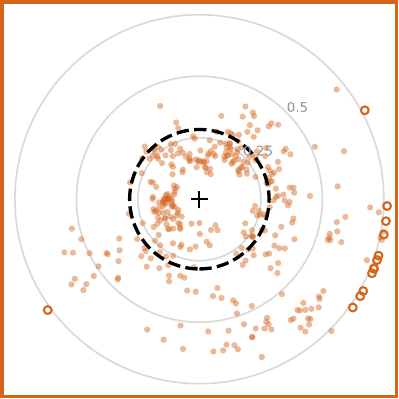} & \includegraphics[width=\linewidth]{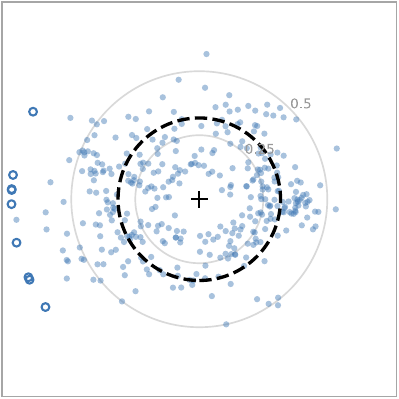} & \includegraphics[width=\linewidth]{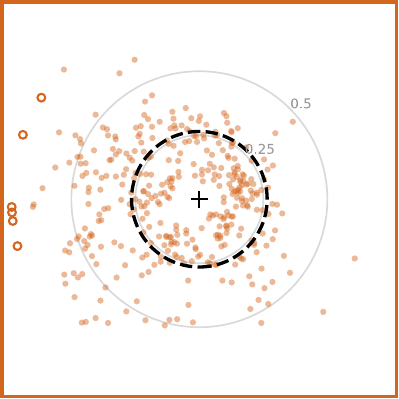} & \includegraphics[width=\linewidth]{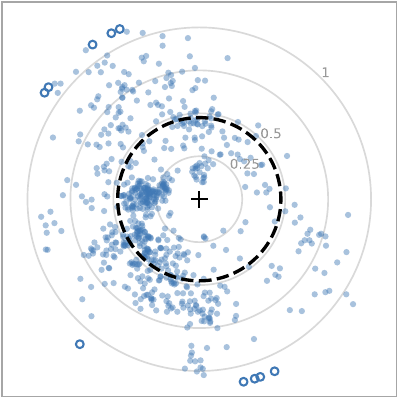} & \includegraphics[width=\linewidth]{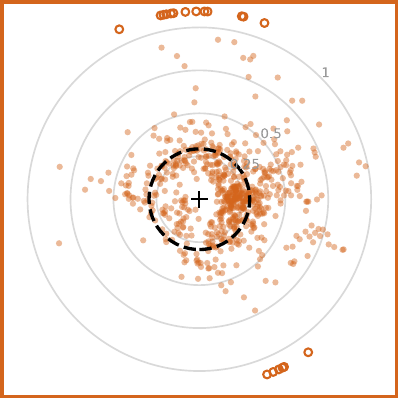} & \includegraphics[width=\linewidth]{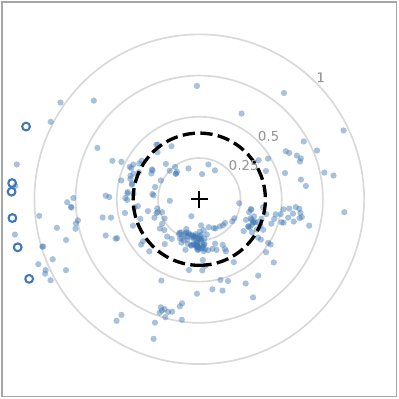} & \includegraphics[width=\linewidth]{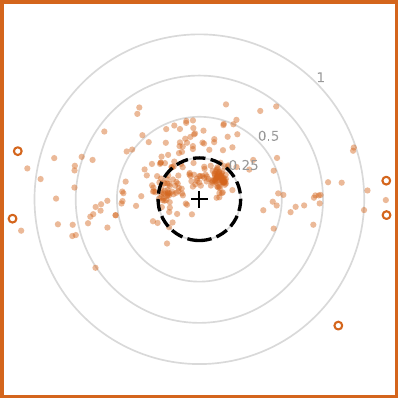}\\[1pt]
& median 0.39 & \textcolor{oursC}{\textbf{median 0.28}} & median 0.32 & \textcolor{oursC}{\textbf{median 0.26}} & median 0.48 & \textcolor{oursC}{\textbf{median 0.29}} & median 0.40 & \textcolor{oursC}{\textbf{median 0.25}}\\
& success 14\% & \textcolor{oursC}{\textbf{success 42\%}} & success 8\% & \textcolor{oursC}{\textbf{success 38\%}} & success 10\% & \textcolor{oursC}{\textbf{success 38\%}} & success 0\% & \textcolor{oursC}{\textbf{success 26\%}}
\end{tabular}}%
\leavevmode\rlap{\hspace{\dimexpr 30.2pt+0.416\textwidth+12.8pt\relax}\textcolor{black!35}{\vrule width 0.5pt height \ht\rpbox depth \dp\rpbox}}\usebox{\rpbox}
\vspace{0.5mm}
\caption{\textbf{On the mug and bottle-cap tasks, \method keeps the action closer under a novel view and a shaking camera.} Layout of Fig.~7 (right). GR00T~N1.6 fine-tuned by imitation and + \method predict an action for the same robot state from a canonical-camera frame ({\color{pcCan}$\bullet$}) and from a novel-view or shaking-camera frame ({\color{pcMov}$\blacktriangle$}). (a) A line joins the two actions of a state, in a 2D projection shared by the two policies. (b) Each dot is one state at its action distance (1: as far apart as two different states), dashed circle: median. Success: Fig.~8. Bold: lower median and higher success per condition.}
\label{fig:s_real_pairs}
\end{figure*}

\begin{figure*}[t]
\centering
\includegraphics[width=0.82\textwidth]{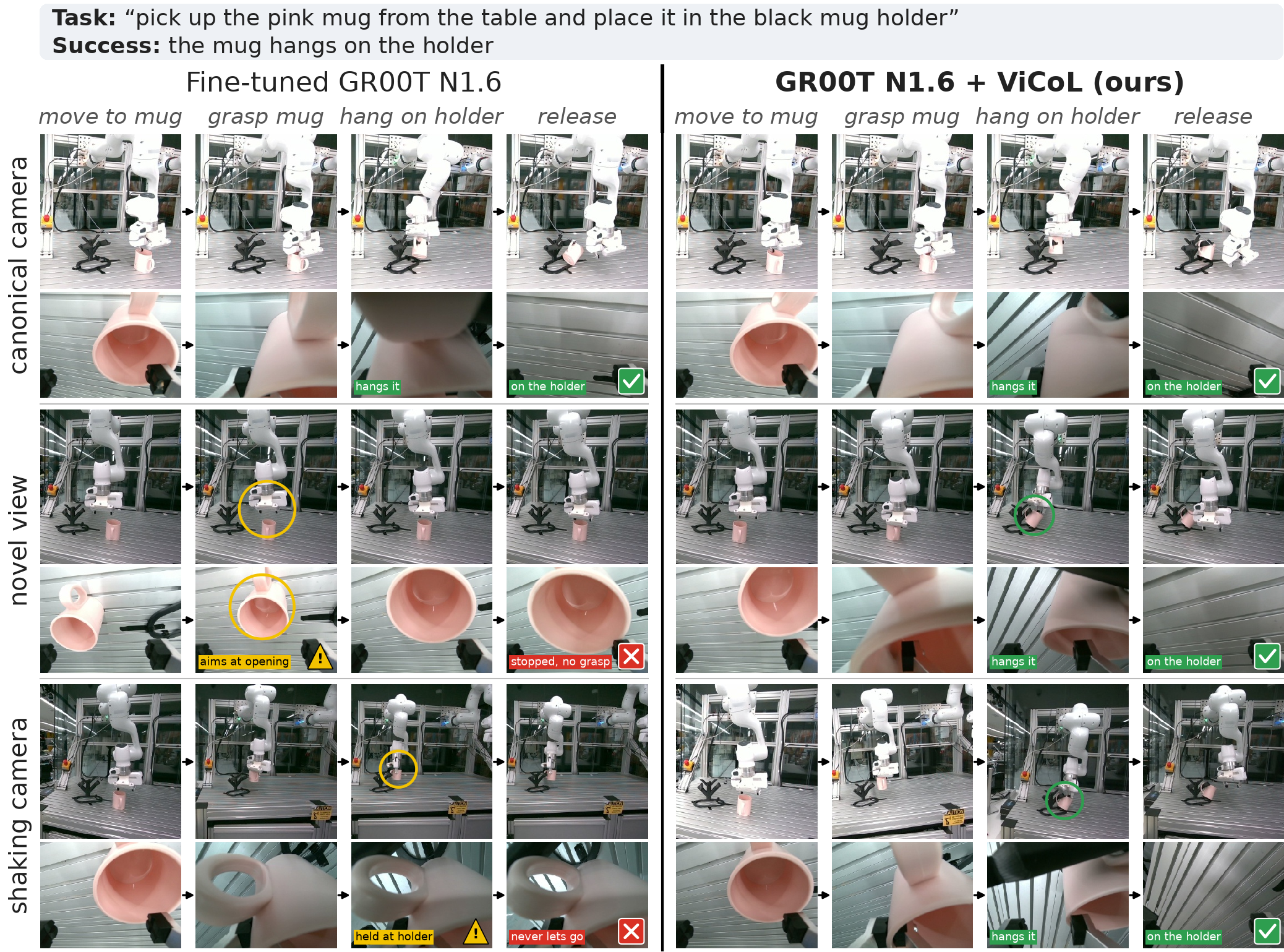}
\caption{\textbf{Under a moved or shaking camera, the fine-tuned GR00T~N1.6 misses the handle or never lets go of the mug, whereas \method hangs it on the holder.} Left: GR00T~N1.6 fine-tuned by imitation. Right: + \method. Rows: canonical camera, novel view and shaking camera, each with the third-person (top) and wrist view (bottom). Yellow: where the baseline goes wrong. Green: the same stage with \method. The supplementary video plays whole episodes of both policies.}
\label{fig:s_mug}
\end{figure*}

\begin{figure*}[tp]
\centering
\includegraphics[width=0.82\textwidth]{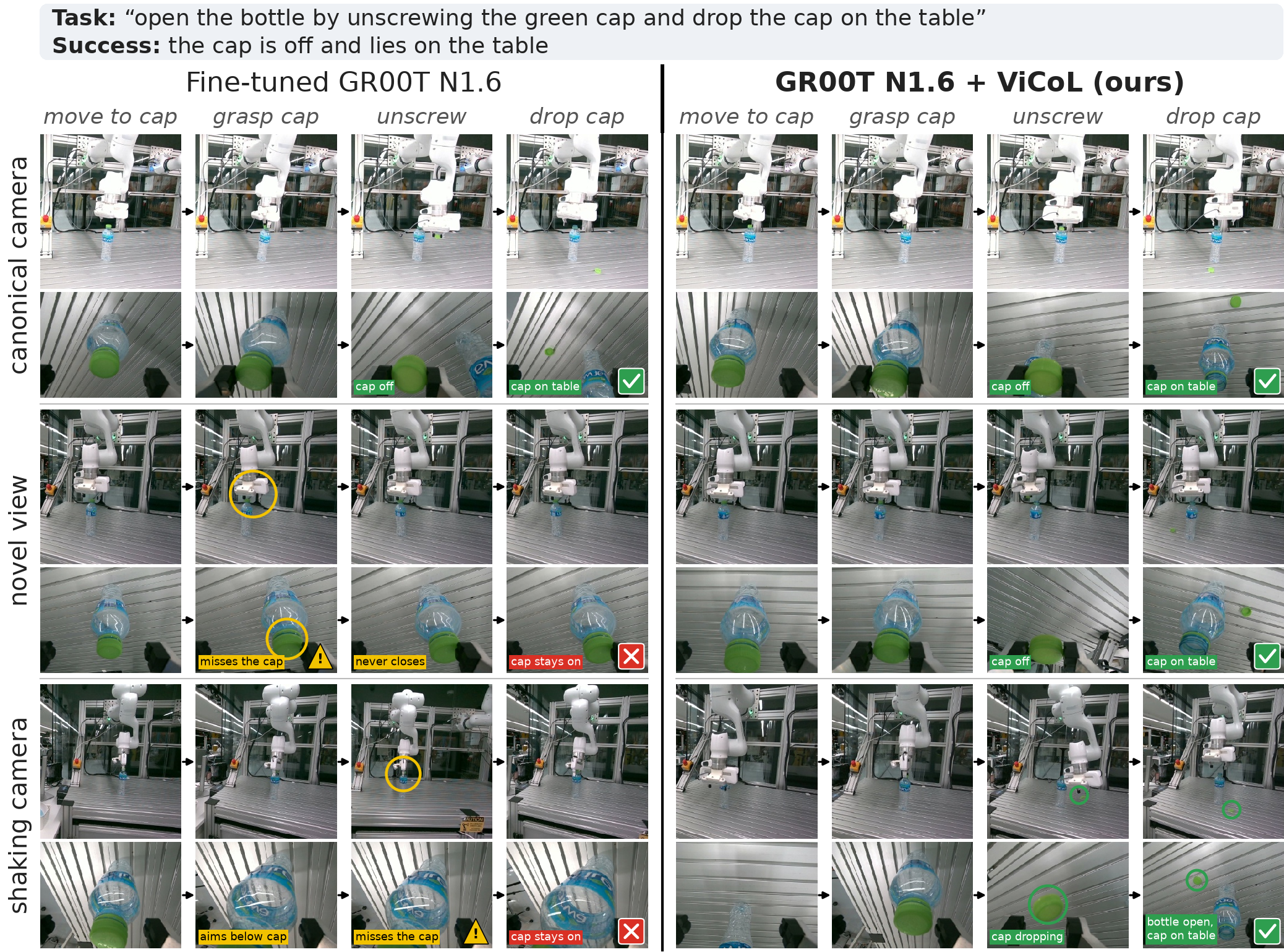}
\caption{\textbf{Under a moved or shaking camera, the fine-tuned GR00T~N1.6 misses the cap, whereas \method unscrews it.} Layout as in \cref{fig:s_mug}. With the novel view, the baseline never closes the gripper on the cap. With the shaking camera, it aims below the cap. The supplementary video plays whole episodes of both policies.}
\label{fig:s_bottle}
\end{figure*}

\section{Implementation Details}
\label{sec:s_impl}
\method trains in the three stages of Eq.~1. The world model predicts what an action does, the Consequence Teacher and Critic turn these predictions into a view-independent consequence, and the policy learns from the frozen critic. This section gives the settings of each stage and the reason for each design choice.

\subsection{Action-Conditioned World Model}
\label{sec:s_wm_train}
\begin{figure*}[tp]
\centering
\includegraphics[width=0.92\textwidth]{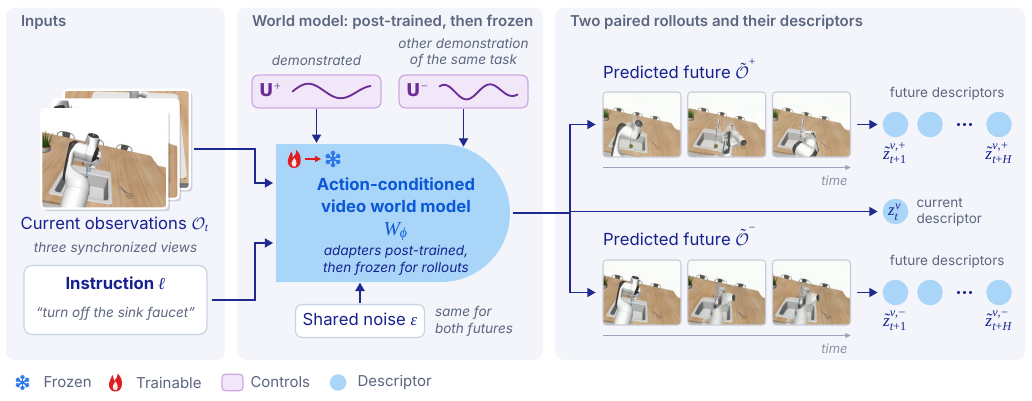}
\caption{\textbf{Action-conditioned world rollout} (Sec.~3.2). The action adapters of the world model $W_\phi$ are post-trained with \cref{eq:s_wm} and then frozen for the rollouts. From the current observations $\mathcal O_t$ (three views), the instruction $\ell$ and shared noise $\epsilon$, the frozen model predicts the future $\widetilde{\mathcal O}^{k}$ of the demonstrated controls $\mathbf U^{+}$ and of alternative (negative) controls $\mathbf U^{-}$, so the two futures differ only through the controls. The action chunks of $\mathbf U^{+}$ and $\mathbf U^{-}$ are the $a^{+}$ and $a^{-}$ of Figs.~3 and 4. Their descriptors $\widetilde{\mathbf z}^{v,k}_{t+h}$ feed the Consequence Teacher as the changes $\Delta^{v,k}_{t+h}=\widetilde{\mathbf z}^{v,k}_{t+h}-\mathbf z^v_t$ of Eq.~2, drawn as $\Delta_{t+h}$ in Figs.~3 and 4. Photos as in Fig.~3.}
\label{fig:s_rollout}
\end{figure*}

\begin{table*}[t]
\centering
\caption{\textbf{Post-training of the action-conditioned world model on each benchmark.} All three models use the same adapters and the loss of \cref{eq:s_wm}, and controls are scaled to $[-1,1]$.}
\label{tab:s_wm_settings}
\tabfont
\setlength{\tabcolsep}{4pt}
\begin{tabular}{@{}>{\raggedright\arraybackslash}p{0.12\textwidth}>{\raggedright\arraybackslash}p{0.27\textwidth}>{\raggedright\arraybackslash}p{0.27\textwidth}>{\raggedright\arraybackslash}p{0.27\textwidth}@{}}
\toprule
 & RoboCasa & LIBERO-Plus & Real robot \\
\midrule
Backbone & Cosmos-Predict2-2B & Cosmos-Predict2-2B & Cosmos-Predict2-2B \\
Data & canonical demonstrations of the 24 tasks (Sec.~4.1) & the training views of LIBERO-Plus, 40 tasks (\cref{sec:s_libero_setup}) & demonstrations of the 3 tasks from one of the two canonical poses (Sec.~4.1) \\
Views & left, right, wrist & third-person, wrist & third-person, wrist \\
Controls per step & end-effector translation and rotation, gripper & end-effector position and orientation, gripper & 7 joint changes, gripper opening \\
Clips & 25{,}723 of 93 frames, 20\,fps & 116{,}379 of 93 frames, 20\,fps & 43{,}219 of 17 frames, 10\,fps \\
Teacher rollout & 12 controls, $H=12$ & 12 controls, $H=12$ & 16 controls, $H=16$ \\
$\lambda_a$ / $m_a$ & 0.5 / 0.1 & 1.0 / 0.1 & 1.0 / 0.1 \\
Updates & $10^4$, 4 clips each & $1.05\times10^4$, 4 clips each & $2\times10^4$, 4 clips each \\
Learning rate & $5\times10^{-5}$ & $10^{-4}$ & $10^{-4}$ \\
\bottomrule
\end{tabular}
\end{table*}
\begin{table*}[t]
\centering
\caption{\textbf{Architecture of the Consequence Teacher and Critic.} LN: layer normalization. Transformer layers are pre-norm, with GELU and no dropout. $v$: view, $k$: candidate, $h$: future step.}
\label{tab:s_arch}
\tabfont
\setlength{\tabcolsep}{4pt}
\renewcommand{\arraystretch}{1.08}
\begin{tabular}{@{}>{\raggedright\arraybackslash}p{0.15\textwidth}>{\raggedright\arraybackslash}p{0.66\textwidth}>{\raggedright\arraybackslash}p{0.13\textwidth}@{}}
\toprule
Module & Layers & Output \\
\midrule
\multicolumn{3}{@{}l}{\emph{Consequence Teacher} $T_\psi$ (weights shared by all views and both candidates)} \\
Token & $[\mathbf z^v_t,\ \Delta^{v,k}_h,\ \Delta^{v,k}_h-\Delta^{v,k}_{h-1},\ \mathbf z^v_t\odot\Delta^{v,k}_h,\ \|\Delta^{v,k}_h\|,\ \|\Delta^{v,k}_h-\Delta^{v,k}_{h-1}\|,\ \cos(\mathbf z^v_t,\Delta^{v,k}_h)]$, with $\mathbf z,\Delta\in\mathbb R^{16}$ and $\Delta_0=\mathbf 0$ & $12\times67$ per view \\
Embedding & LN $\to$ Linear(67, 384) $\to$ GELU $\to$ LN, plus a learned position embedding & $12\times384$ \\
Encoder $F_\psi$ & 3 Transformer layers, width 384, 6 heads, feed-forward 1{,}536, causal mask over the steps & $12\times384$ \\
Step pooling & attention over the 12 steps: LN $\to$ Linear(384, 1) $\to$ softmax & $\mathbf f^{v,k}\in\mathbb R^{384}$ \\
View pooling $P_\psi$ & consensus $\mathbf c$ = mean of the kept $\mathbf f^{v,k}$. Logit of view $v$: MLP$([\mathbf f,\mathbf c,|\mathbf f-\mathbf c|,\mathbf f\odot\mathbf c])+\cos(\mathbf f,\mathbf c)$, MLP = LN $\to$ Linear(1{,}536, 384) $\to$ GELU $\to$ Linear(384, 1). Softmax over views, weighted sum. Order-free, two or three views & $\mathbb R^{384}$ \\
Head $G_\psi$ & LN $\to$ Linear(384, 384) $\to$ GELU $\to$ Linear(384, 96) $\to$ L2 normalization & $\mathbf e^k\in\mathbb R^{96}$ \\
Heads of the losses & per-view head and per-step head (as $G_\psi$), giving $\mathbf e^{v,k}$ and $\mathbf p^{v,k}_h$. Two token decoders (LN $\to$ 384 $\to$ GELU $\to$ 16) rebuild $\Delta_h$ and $\Delta_h-\Delta_{h-1}$. A decoder from $\mathbf e^k$ alone (LN $\to$ 384 $\to$ GELU $\to$ $12\times16$) rebuilds the change path. A view classifier (LN $\to$ 64 $\to$ SiLU $\to$ 3) sits behind gradient reversal & not used at test \\
\midrule
\multicolumn{3}{@{}l}{\emph{Consequence Critic} $C_\chi$} \\
Action token & $[\mathbf a_h,\ \tfrac1h\sum_{i\le h}\mathbf a_i,\ \mathbf a_h-\mathbf a_{h-1}]$, actions z-scored per coordinate & $12\times21$ \\
Action encoder & LN $\to$ Linear(21, 256) $\to$ GELU $\to$ LN, plus a learned position embedding. 3 Transformer layers, width 256, 8 heads, feed-forward 1{,}024, bidirectional. Attention pooling over the steps, joined with the last token & $\mathbb R^{256}$ \\
State encoder & $\mathbf s\in\mathbb R^{48}$, L2-normalized $\to$ LN $\to$ Linear(48, 256) $\to$ GELU $\to$ LN & $\mathbb R^{256}$ \\
Head & $[\text{state},\ \text{action},\ \text{state}\odot\text{action}]$ $\to$ LN $\to$ Linear(768, 512) $\to$ GELU $\to$ Linear(512, 96) $\to$ L2 normalization & $\mathbf q^k\in\mathbb R^{96}$ \\
\bottomrule
\end{tabular}
\end{table*}
A consequence is useful only if it depends on the action (Sec.~3.2). A video generator can learn to ignore the controls, since the instruction already describes the task, so we add action adapters and train them to prefer the demonstrated controls over an alternative (tested in \cref{tab:s_checks}). \Cref{fig:s_rollout} shows one prediction step. On each benchmark, we start from Cosmos-Predict2-2B Video2World~\cite{nvidia2025cosmos} and add a temporal action adapter and rank-16 low-rank adapters~\cite{hu2022lora} on the adaLN modulation of all 28 blocks (1.86M and 11.7M parameters on RoboCasa). The adapter reads the normalized controls of each step, and a causal mask lets each latent frame see only earlier controls. The base video weights, the tokenizer and the text pathway stay frozen, and the camera views are tiled into one frame. \Cref{tab:s_wm_settings} gives the backbone, data, controls and rollout length of each benchmark. With $\ell(\mathbf U)$ the flow-matching loss of the video model for controls $\mathbf U$, post-training minimizes
\begin{equation}
\mathcal L_{\mathrm{WM}}=\ell(\mathbf U^{+})+\lambda_{a}\Big[m_{a}+\frac{\ell(\mathbf U^{+})-\ell(\mathbf U^{-})}{s}\Big]_{+},
\label{eq:s_wm}
\end{equation}
where $\mathbf U^{-}$ is the phase-matched chunk of another demonstration of the same task, scored under the same frame, instruction and noise as $\mathbf U^{+}$, $s=\sg\big(\tfrac12(\ell(\mathbf U^{+})+\ell(\mathbf U^{-}))\big)$ is the mean loss, and $\sg$ stops the gradient. The demonstrated controls must thus lower the loss by at least a fraction $m_a$ of the mean loss (\cref{tab:s_wm_settings}). Because of the causal mask, editing later controls cannot change earlier frames. On RoboCasa and the real robot, the world model is trained on one canonical view only, the canonical one of the two training views of Sec.~4.1 on RoboCasa and one of the two canonical poses of the third-person camera on the real robot. Any other view is a novel view for it. On LIBERO-Plus, the world model trains on the training views of LIBERO-Plus, the same data as imitation, and every test task, of all seven perturbation types, is novel (\cref{sec:s_libero_setup}).

\textbf{Rollouts for the teacher.} The frozen model predicts both futures with shared noise and gives $H$ future descriptors per view ($H=12$ in simulation, 0.6\,s, and $H=16$ on the robot, 1.6\,s). Each rollout starts from one frame of a demonstration state. On RoboCasa this frame comes from either training view, the canonical one or the second (\cref{sec:s_teacher}). On the real robot it comes from the demonstrations of either canonical pose of the third-person camera (\cref{sec:s_real_setup}), so, as on RoboCasa, one of the two is a novel view for the world model. On LIBERO-Plus it comes from the training views (\cref{sec:s_libero_setup}). A descriptor $\mathbf z$ is the 16-channel latent of the frozen tokenizer, averaged over the view's tile of the final denoised latent, before decoding, and the $H$ descriptors are interpolated in time from the generated latent frames.

\subsection{Consequence Teacher and Critic}
\label{sec:s_teacher}
\textbf{Teacher.} The teacher must turn predicted futures, which change with the camera, into one consequence that does not (Sec.~3.3). For view $v$ and candidate $k$, Eq.~2 is applied to $H$ tokens, one per future step, built from the current descriptor $\mathbf z^v_t$ and the predicted change $\Delta^{v,k}_{h}$ (\cref{tab:s_arch}). The actions are never an input of the teacher. They enter only as fixed targets: a fixed random projection with orthonormal rows maps each normalized action chunk to a unit embedding $\mathbf b^k$, and $\mathbf b^k_h$ is the same embedding with the actions after step $h$ set to zero. $F_\psi$ is a causal Transformer shared by all views, and $P_\psi$ weights each view by how well it agrees with the mean of the views, so it accepts two or three views in any order. $G_\psi$ outputs the unit consequence $\mathbf e^k$, and extra heads give the per-view consequences $\mathbf e^{v,k}$ used by the losses.

\begin{table}[t]
\centering
\caption{\textbf{Training settings of the Consequence Teacher and Critic} (RoboCasa). Architectures in \cref{tab:s_arch}.}
\label{tab:s_teacher}
\tabfont
\setlength{\tabcolsep}{2pt}
\begin{tabular}{@{}>{\raggedright\arraybackslash}p{0.18\columnwidth}>{\raggedright\arraybackslash}p{0.43\columnwidth}>{\raggedright\arraybackslash}p{0.35\columnwidth}@{}}
\toprule
 & Teacher $T_\psi$ & Critic $C_\chi$ \\
\midrule
Data & 67{,}821 world-model rollouts of canonical demonstration states, from either training view & same rollouts, targets of the frozen teacher \\
Loss weights & $\mathcal L_{\mathrm{agr}}$: views 10, steps 10, second training view 5. $\mathcal L_{\mathrm{cam}}$: mean 20, standard deviation 2, classifier 0.2. $\mathcal L_{\mathrm{act}}$: embeddings 10, InfoNCE 3, separation 2. $\mathcal L_{\mathrm{tmp}}$: prefixes 2, path 5, order 1. Other terms 0.25 to 5 & matching 1, ranking 1, $\lambda_{\mathrm{sep}}=0.5$ \\
Margins & InfoNCE temperature 0.1, separation cap 0.5, order margin 0.02, $\delta=0.1$, gradient reversal 0.2 & $m_c=0.1$ \\
Confidence & floor 0.25 & $c_0=0.25$, $\delta=0.1$ \\
Learning rate & $2\times10^{-4}$, weight decay $10^{-4}$ & $3\times10^{-4}$, weight decay $10^{-4}$ \\
Updates, batch & 20{,}000, 128 & 20{,}000, 112 \\
\bottomrule
\end{tabular}
\end{table}

\textbf{Training data.} On RoboCasa, as in Sec.~4.1, every demonstration and every action that trains the world model, teacher and critic is canonical, and the world model is trained on one canonical view only (\cref{sec:s_wm_train}). The teacher never reads a demonstration directly. It reads only the futures that the frozen world model predicts for the action pair, each starting from one frame of a canonical demonstration state. So that the teacher learns that the consequence does not change with the camera, this frame shows the state from either training view of Sec.~4.1, from the canonical cameras or from the rendered copy, in which the external cameras are moved. The world model predicts every later frame itself. Like every view other than the canonical one, the second training view is a novel view for the world model (\cref{sec:s_wm_train}), and these rollouts rely on the answer to RQ1: trained on canonical views only, the world model still predicts what the action does from a novel view (Sec.~4.2). For the teacher, frames of the second training view only start rollouts and carry no actions, and as in Sec.~4.1 none of them is among the views of the Random-6D novel-view test (\cref{tab:s_offsets}). The policy reads the teacher's targets only for the canonical frames, imitates only the canonical demonstrations and sees the rendered copy only as its second view $o^2$, never as an action target, as in Sec.~4.1. \method thus uses no data beyond the two training views that imitation also sees. Each consequence is computed from all three cameras or from two of them.

\textbf{Objectives.} A consequence must be the same from every camera and specific to the action. The first requirement alone has a trivial solution. Trained only to agree across views, the teacher ignores the action: it gives $\mathbf e^{+}=\mathbf e^{-}$ and picks the right action embedding at chance (50.0\%, the test of \cref{tab:s_checks}). The teacher therefore minimizes
\begin{equation}
\mathcal L_{T}=\underbrace{\mathcal L_{\mathrm{agr}}+\mathcal L_{\mathrm{cam}}}_{\text{same for every camera}}+\underbrace{\mathcal L_{\mathrm{act}}+\mathcal L_{\mathrm{tmp}}}_{\text{specific to the action}},
\label{eq:s_teacher}
\end{equation}
summed over both candidates. $\mathcal L_{\mathrm{agr}}$ pulls each per-view consequence, at the end and after every future step, toward the pooled one, and the consequence of a rollout from the second training view toward that of the same state rolled out from the canonical cameras. $\mathcal L_{\mathrm{cam}}$ matches the batch mean and standard deviation of the per-view consequences across views, and trains a view classifier against the teacher through gradient reversal. $\mathcal L_{\mathrm{act}}$ pulls each consequence toward the embedding of its own action chunk, asks it to pick that embedding over the one of the other candidate with InfoNCE~\cite{oord2018cpc}, and asks $\mathbf e^{+}$ and $\mathbf e^{-}$ to be at least as far apart as their action embeddings. This required distance is capped at 0.5, so that two very different actions are not forced toward opposite consequences. $\mathcal L_{\mathrm{tmp}}$ gives the consequence the timing of the action. After each future step it matches the embedding $\mathbf b^k_h$ of the action prefix, and a decoder must rebuild the predicted change path from the consequence alone, closer to the true path than to the path reversed in time. All terms use the cosine distance $D(\mathbf x,\mathbf y)=1-\cos(\mathbf x,\mathbf y)$, and their weights and margins are in \cref{tab:s_teacher}. Each state is weighted by a confidence that is high when its views predict the same change and its two action chunks differ.

\textbf{Critic.} The world model never rolls out the policy's own actions, so the critic must predict their consequence from the state and action alone (Sec.~3.3). $C_\chi$ encodes the 12-step action chunk with a bidirectional Transformer and the 48-dimensional state descriptor $\mathbf s$ of the current image with an MLP, and outputs a unit consequence $\mathbf q^k$ (\cref{tab:s_arch}). Its targets $\mathbf e^k$ are computed once by the frozen teacher with all views. With $D$ as above and $\bar k$ the other candidate, Eq.~3 in full reads
\begin{equation}
\mathcal L_{\mathrm{critic}}=\sum_{k\in\{+,-\}}\big(D(\mathbf q^{k},\mathbf e^{k})+R^{k}\big)+\lambda_{\mathrm{sep}}\mathcal L_{\mathrm{sep}},
\label{eq:s_critic}
\end{equation}
where $R^{k}=\big[m_c+\cos(\mathbf q^{k},\mathbf e^{\bar k})-\cos(\mathbf q^{k},\mathbf e^{k})\big]_+$ ranks the right target first by a margin $m_c$, and $\mathcal L_{\mathrm{sep}}$ asks $\mathbf q^{+}-\mathbf q^{-}$ to point along $\mathbf e^{+}-\mathbf e^{-}$ and $\mathbf q^{\pm}$ to be as far apart as $\mathbf e^{\pm}$. Each state is weighted by its confidence $c$ below. The critic trains on all rollouts of the teacher.

\begin{table*}[t]
\centering
\caption{\textbf{Main policy settings of \method.}}
\label{tab:s_hparams}
\tabfont
\setlength{\tabcolsep}{4pt}
\begin{tabular}{@{}>{\raggedright\arraybackslash}p{0.14\textwidth}>{\raggedright\arraybackslash}p{0.27\textwidth}>{\raggedright\arraybackslash}p{0.29\textwidth}>{\raggedright\arraybackslash}p{0.23\textwidth}@{}}
\toprule
 & GR00T N1.6 & \pizero & Diffusion Policy \\
\midrule
Trained & SigLIP2, \texttt{mlp1}, Qwen3 layers 0--15 & SigLIP, projector, Gemma layers 0--16, key/value projections and input norm of layer 17 & all of the Diffusion Transformer (horizon 10) \\
Parameters trained & 1.23B & 2.29B & all \\
Frozen action module & DiT action head & action expert and heads & none \\
Optimizer & AdamW (0.9, 0.95), clip 1.0 & AdamW with Kahan compensation (0.9, 0.95), clip 1.0 & AdamW (0.9, 0.95), clip 1.0, weight decay $10^{-3}$ / $10^{-6}$ (transformer / observation encoder) \\
Learning rate & vision $1.2\times10^{-5}$, language $8\times10^{-6}$ & vision $1.2\times10^{-5}$, language $8\times10^{-6}$ & $10^{-4}$ \\
Schedule & warm-up 500, constant, cosine decay to 10\% & warm-up 500, constant, cosine decay to 10\% & warm-up 1{,}000, cosine decay \\
Batch & 64 & 64 & 16 \\
Sampler / scored steps & 4 / 4 & 10 / 5 & 8 / 8 \\
Anchor & adaptive, target drift 0.004 & adaptive, target drift 0.004 & none \\
\bottomrule
\end{tabular}
\end{table*}

\textbf{Reliability.} Not every state gives a useful target, so Eq.~5 weights each state by the reliability $\rho$ that the critic stage assigns (Sec.~3.3). It is a fixed function of the teacher's targets and the action pair, computed once per state:
\begin{equation}
c=c_0+(1-c_0)\,\big(\bar d_{\mathbf e}\,\bar d_{\mathbf a}\,\bar r\big)^{1/3},
\label{eq:s_rho}
\end{equation}
where $c_0$ is a floor, $\bar d_{\mathbf e}$ is $D(\mathbf e^{+},\mathbf e^{-})$ and $\bar d_{\mathbf a}$ the RMS difference of the two action chunks, each divided by $\delta$ and clipped to $[0,1]$, and $\bar r$ the mean at steps 4, 8 and 12 of $r_h=\min\big(1,D(\mathbf b^{+}_h,\mathbf b^{-}_h)/\delta\big)$, which tells whether the two action prefixes already differ. Then $\rho=c$ above a fixed cutoff and $\rho=0$ below it. A state is trusted when the teacher separates the two candidates, the actions differ, and they already differ early. A state below the cutoff still trains by imitation, but its consequence targets are not used.

\textbf{Optimization.} Both models are trained with AdamW, cosine decay and gradient clipping, and we use their final step (\cref{tab:s_teacher}).

\subsection{Policy Training}
\label{sec:s_policy}
\method keeps the imitation loss and adds the consequence terms of Eq.~5, which the frozen critic computes from both training views. As in Sec.~3.4, the imitation loss uses the canonical cameras, and on LIBERO-Plus the training views of LIBERO-Plus. \Cref{alg:s_update} gives one update and \cref{tab:s_hparams} the main settings. As in Sec.~3.4, only the vision encoder and the lower language layers of GR00T~N1.6 and \pizero are trained. Diffusion Policy has no language model and is trained in full. As in Sec.~3.4, the second training view $o^2$ is only an observation of the policy, never an action target, and apart from the velocity agreement of Eq.~5, the gradient of $\mathcal C$ reaches the policy only through the action input of the frozen critic. The critic scores the clean chunk implied at each sampler step. The consequence terms of Eq.~5 are weighted by the reliability $\rho$ and by how well the teacher separates the two candidates.

\textbf{Weight and anchor.} The consequence terms must not overwhelm imitation at the start, and the policy must not drift far from the actions it already produces. The weight $s(u)$ ramps the consequence terms in over the first 500 updates. Its scale makes their gradient start at the size of the imitation gradient, which gives 0.046 for GR00T~N1.6 and 0.094 for \pizero. The anchor $\mathcal A$ keeps the velocity field $v_\theta$ close to its frozen initialization at the imitation and sampler points, with a weight that adapts toward a target drift of 0.004.

\begin{algorithm}[t]
\caption{One \method update of the policy}
\label{alg:s_update}
\small
\begin{algorithmic}[1]
\Require batch of states with canonical view $o^1$, second training view $o^2$, state descriptor $\mathbf s$, teacher consequences $\mathbf e^{\pm}$, reliability $\rho$
\State $\mathcal L_{\mathrm{BC}}\gets$ native flow loss on $o^1$ and the demonstrated chunk
\State $\{(x_n,t_n)\}_{n=1}^{K}\gets\sg\big(\mathrm{Sampler}_\theta(o^1,\epsilon)\big)$ \Comment{no gradient}
\For{$n=1,\dots,K$ and $j\in\{1,2\}$}
  \State $v^j_n\gets v_\theta(x_n,t_n\mid o^j)$, \ $\mathbf q^j_n\gets\operatorname{norm}C_\chi\big(\mathbf s,\hat a(x_n,t_n,v^j_n)\big)$
\EndFor
\State $\mathcal C\gets$ mean over $n$ and batch of $\mathcal L^n_{\mathrm{match}}+\mathcal L^n_{\mathrm{rank}}+\mathcal L^n_{\mathrm{view}}$ \Comment{Eq.~5}
\State $\mathcal A\gets$ anchor at the imitation and sampler points \Comment{keeps $v_\theta$ near its initialization}
\State update the trained layers with $\nabla_\theta\big(\mathcal L_{\mathrm{BC}}+s(u)\,\mathcal C+\mathcal A\big)$ (critic and teacher frozen)
\end{algorithmic}
\end{algorithm}

\begin{table}[t]
\centering
\caption{\textbf{The five base offsets of Random-6D} (meters and degrees, in the frame of the first external camera). Each test episode adds Gaussian jitter to one of them.}
\label{tab:s_offsets}
\tabfont
\setlength{\tabcolsep}{3pt}
\begin{tabular*}{\columnwidth}{@{\extracolsep{\fill}}lcc}
\toprule
Offset & $(r_0,u_0,f_0)$ & $(\psi_0,\theta_0,\phi_0)$ \\
\midrule
Lateral left & $(-0.38,\,0,\,0)$ & $(22,\,0,\,0)$ \\
Lateral right & $(0.38,\,0,\,0)$ & $(-22,\,0,\,0)$ \\
Raised & $(0,\,0.28,\,0)$ & $(0,\,-18,\,0)$ \\
Farther & $(0,\,0,\,-0.44)$ & $(0,\,16,\,0)$ \\
Composite & $(0.34,\,0.26,\,-0.34)$ & $(-30,\,-20,\,0)$ \\
\bottomrule
\end{tabular*}
\end{table}
\begin{table*}[t]
\centering
\caption{\textbf{Protocol of each compared method} on RoboCasa. As in Sec.~4.1, imitation baselines and prior methods are fine-tuned on both training views.}
\label{tab:s_baselines}
\tabfont
\setlength{\tabcolsep}{4pt}
\begin{tabular}{@{}>{\raggedright\arraybackslash}p{0.15\textwidth}>{\raggedright\arraybackslash}p{0.19\textwidth}>{\raggedright\arraybackslash}p{0.45\textwidth}>{\raggedright\arraybackslash}p{0.14\textwidth}@{}}
\toprule
Method & Backbone & Training & Test-time extra \\
\midrule
Diffusion Policy & own & from the released RoboCasa model & none \\
ReViWo / VILA & Diffusion Transformer policy & representation on the same world-model rollouts as our teacher, then the policy & none \\
Imitation fine-tuning & GR00T~N1.6, \pizero & fine-tuned on both training views & none \\
AnyCamVLA & GR00T~N1.6, \pizero & view-synthesis model trained on 546 RoboCasa scenes $\times$ 64 views, policies unchanged & view synthesis \\
Spatial Forcing & GR00T~N1.6, \pizero & fine-tuned with image tokens aligned to VGGT features & none \\
Cosmos-Policy & Cosmos-Predict2-2B & from the released RoboCasa model & video generation \\
X-WAM & Wan2.2-TI2V-5B & from the released RoboCasa model & video generation \\
DreamGen & GR00T~N1.6 & fine-tuned on videos generated by the DreamGen video world model, with actions labelled by its inverse dynamics model & none \\
\method (ours) & GR00T~N1.6, \pizero, Diffusion Policy & \cref{tab:s_hparams} & none \\
\bottomrule
\end{tabular}
\end{table*}

\section{Experiment Details}
\label{sec:s_exp}

\subsection{Simulation Evaluation}
\label{sec:s_eval}
\textbf{Random-6D novel-view test on RoboCasa.} For each test episode, the base offset $\boldsymbol\delta_0$ of Eq.~7 is drawn at random from the five large displacements of \cref{tab:s_offsets}, in the frame of the first external camera, and the Gaussian jitter ($0.02$\,m, $2^\circ$) is added on top. All external cameras move together, and the wrist camera never moves. The 720 episodes are 24 tasks $\times$ 3 seeds $\times$ 10 episodes. All methods share the three seeds, but not the exact camera poses. No test pose is a training view, so the test measures how well a policy acts from viewpoints never seen in training, as RQ2 asks.

\textbf{Training views.} As in Sec.~4.1, every demonstration also has a copy rendered from its own random 6-DoF camera pose, drawn once, kept fixed for training and never used in the Random-6D novel-view test. The canonical demonstrations and this copy are the two training views. The imitation policy and the \method policy see the same two training views, so their comparison isolates what each learns from them. Every demonstration and action that trains the world model, teacher and critic of \method is canonical. Frames of the copy, also a novel view for the world model, start rollouts of the frozen world model for the teacher, but they carry no actions, so the copy is never an action target (\cref{sec:s_teacher}).

\textbf{Baselines.} Each prior method follows its own protocol (\cref{tab:s_baselines}) and, as in Sec.~4.1, is fine-tuned on both training views. Diffusion Policy, Cosmos-Policy and X-WAM start from their released RoboCasa models. ReViWo and VILA learn their representation on the same world-model rollouts as our teacher. AnyCamVLA re-renders each test image to the canonical view with a view-synthesis model trained on RoboCasa scenes, and leaves the policies unchanged.

\textbf{World-model metrics.} Tab.~1 compares the generators on ten demonstrations per task, replayed from the canonical view and one Random-6D novel view (240 clips per condition). Recordings and predictions run at 20\,fps, and each generator continues from its own predictions to the end of the demonstration. All metrics compare matched keyframes: frame 0, then every 32 frames (1.6\,s), and the last frame. Frame 0 is given and not scored, which leaves 3 to 26 keyframes per clip (median 8). Motion-weighted MSE~\cite{xue2026acwmphys} and LPIPS~\cite{zhang2018perceptual} use the two external views, and SSIM~\cite{wang2004ssim} and DINOv2 similarity~\cite{oquab2024dinov2} the left, right and wrist views. IF and PA are the DreamGen Bench scores~\cite{jang2025dreamgen} for instruction following and physics alignment, given as a percentage of the score of the recorded demonstration. The judge~\cite{bai2025qwen} sees the same keyframes as a 4\,fps video next to the recorded demonstration cut to the same steps.

\subsection{LIBERO-Plus Setup}
\label{sec:s_libero_setup}
\textbf{Data.} Our policies, \pizero and GR00T~N1.6 with imitation and with \method (bottom rows of \cref{tab:s_libero7}), train on the training views of LIBERO-Plus, the 13{,}672 episodes of its public training set for the 40 tasks of the four LIBERO suites, recorded at 20\,fps by a third-person and a wrist camera at $256\times256$. They are 2{,}354 canonical demonstrations, 4{,}124 copies of these demonstrations under a moved camera, and 7{,}194 under changed lighting, background or sensor noise. Training uses the original task instructions. One model covers all four suites. The 10{,}030 test tasks form a novel set, separate from the training set: none of them, in any of the seven types, is among these training views, so a camera test always shows a novel view. The baselines in the top rows of \cref{tab:s_libero7} are instead fine-tuned on the original LIBERO suites, and OpenVLA-OFT$_m$ + PT also on its 22{,}400 perturbed trajectories.

\textbf{Inputs and actions.} Each policy receives the third-person and wrist images, the robot state (end-effector position and axis-angle orientation, and the two gripper joints) and the instruction, and predicts chunks of end-effector actions (position, orientation and gripper). GR00T~N1.6 predicts 16 actions and executes the first 8 before the next query. On each backbone, imitation and \method use the same image processing and augmentations.

\begin{figure}[t]
\centering
\includegraphics[width=\columnwidth]{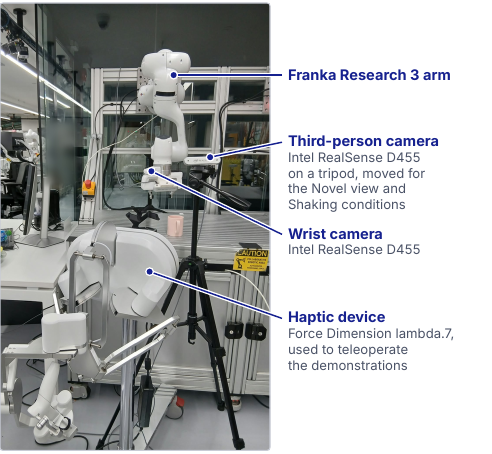}
\caption{\textbf{Real-robot setup.} A wrist camera and a third-person camera on a tripod observe the arm. The pink mug and black holder of the mug task stand on the table.}
\label{fig:s_setup}
\end{figure}
\textbf{Imitation and \method.} Both use the same data, the training views of LIBERO-Plus. Each backbone is first fine-tuned by imitation on all of them, GR00T~N1.6 starting from a public checkpoint fine-tuned on LIBERO~\cite{bjorck2025groot}. On each backbone, \method then continues from this imitation model. It keeps the imitation loss, adds the consequence terms of Eq.~5 and, as on RoboCasa, trains the vision encoder and the lower language layers while the action module stays frozen (\cref{tab:s_hparams}). The second training view $o^2$ is the LIBERO-Plus copy of the same state, with the same robot state and actions, under a moved camera or a visual change. As on RoboCasa, it is never an action target.

\textbf{World model, teacher and critic.} They follow \cref{sec:s_impl} and train on the training views of LIBERO-Plus, the same data as imitation, with the settings of the LIBERO-Plus column of \cref{tab:s_wm_settings} and of \cref{tab:s_teacher}. The teacher reads rollouts from the third-person and wrist views, each started from a frame of the training views. As on RoboCasa, a state below the reliability cutoff still trains by imitation, without its consequence targets.

\textbf{Evaluation.} Each of the 10{,}030 test tasks is one episode of at most 720 steps from the task's own initial state, with seed 7. An episode succeeds when the task's success check in the simulator holds. All policies face the same tasks, instructions and initial states, and run the same evaluation code on the public LIBERO-Plus benchmark (robosuite 1.4.0, MuJoCo 3.2.3). The seven types have 1{,}599 (camera), 1{,}550 (robot), 1{,}537 (language), 1{,}142 (light), 1{,}076 (background), 1{,}601 (noise) and 1{,}525 (layout) tasks. Total success is the share of all 10{,}030 tasks solved, as in Table~2 of~\cite{fei2026liberoplus}. The intervals of \cref{fig:s_libero_gain} are computed as in \cref{tab:s_ci}, from the task counts of each type.

\subsection{Real-Robot Setup}
\label{sec:s_real_setup}
\textbf{Hardware.} A Franka Research~3 arm is observed by a wrist camera and a third-person camera on a tripod, both Intel RealSense D455 (\cref{fig:s_setup}). Images are captured at $640\times480$ and 30\,fps, recorded at 10\,Hz, and given to the policy at $256\times256$ per view. The policy predicts chunks of 16 actions at 10\,Hz (1.6\,s), each with seven joint targets relative to the current joints and the gripper opening, and is queried again after each reply. The joint targets are streamed at 100\,Hz to the robot's 1\,kHz joint-position controller.

\textbf{Data.} Each task has 40 demonstrations, teleoperated with a Force Dimension lambda.7 haptic device, 20 from each of the two canonical poses of the third-person camera.

\textbf{Tasks.} \emph{Plate}: ``pick up the blue plate from the white basket and place it in the dish rack'', success when the plate stands upright in the rack. \emph{Mug}: ``pick up the pink mug from the table and place it in the black mug holder'', success when the mug hangs on the holder by its handle. \emph{Bottle cap}: ``open the bottle by unscrewing the green cap and drop the cap on the table'', success when the cap is off and lies on the table. Each task ends in a tight placement or a contact-rich motion that a small error defeats: the thin plate must enter a narrow slot upright, the mug handle must hook onto the holder, and the cap must be turned until it comes free. With demonstrations from only two camera poses, the policy must find these targets from views it never saw.

\textbf{Conditions.} \emph{Canonical} keeps the camera at a training pose, \emph{Novel view} moves it before each episode to a random new position, and in \emph{Shaking} an operator moves it during execution. The supplementary video shows the setup and each condition in the task rollouts.

\textbf{Objects unseen in training.} Both policies are trained on plate demonstrations with one blue plate and an empty dish rack. In this test (\cref{fig:s_plate_obj_bars}), the plate is green, yellow or grey, the rack already holds other plates, or both. Each policy runs 50 trials with the canonical camera and 50 with a novel view.

\textbf{World-model evaluation.} \Cref{tab:s_wm_real} compares the three generators of Tab.~1, each post-trained on the real-robot demonstrations from one canonical pose, on 10 recorded trajectories per task from the canonical camera and 10 from novel views. As in the rollouts for the teacher (\cref{sec:s_wm_train}), each generator predicts from a recorded frame, not from its own earlier predictions. It restarts every 8 frames (0.8\,s) and is scored on the frame 0.7\,s after each restart. IF and PA are given as a percentage of the score of the recorded trajectory, as in Tab.~1.

\begin{figure}[t]
\centering
{\footnotesize\setlength{\tabcolsep}{1pt}\renewcommand{\arraystretch}{1.0}%
\setlength{\wmh}{0.30\columnwidth}%
\begin{tabular}{@{}m{12pt}*{3}{>{\centering\arraybackslash}m{0.9167\wmh}}@{}}
& \shortstack{(a) Mug\\canonical} & \shortstack{(b) Mug\\canonical} & \shortstack{(c) Bottle cap\\novel view}\\[1pt]
\rotatebox{90}{\parbox{\wmh}{\centering\scriptsize\bfseries Observed}} & \wri{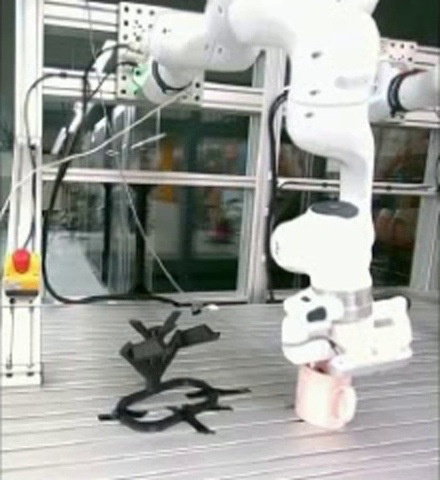} & \wri{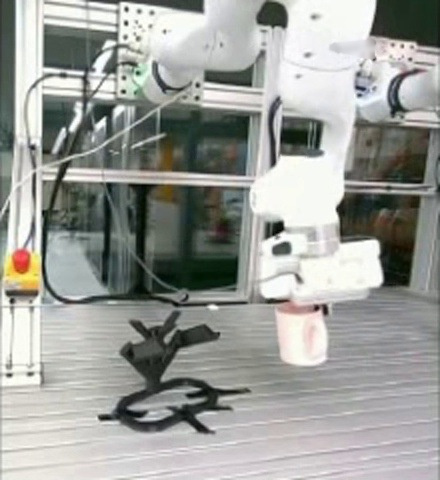} & \wri{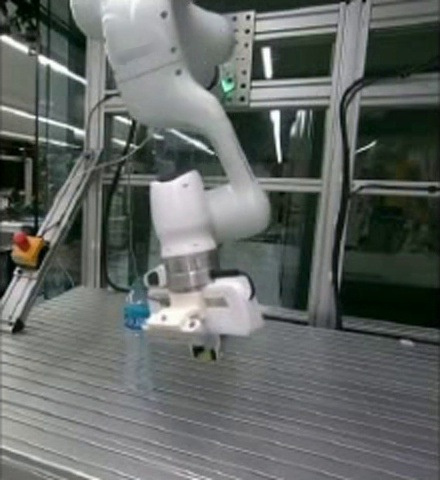}\\[1pt]
\rotatebox{90}{\parbox{\wmh}{\centering\scriptsize\bfseries\textcolor{oursC}{Ours}}} & \wro{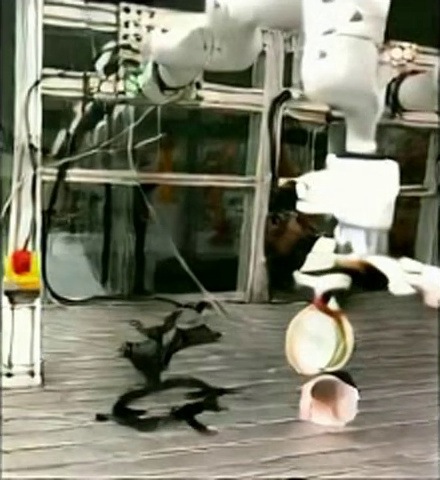} & \wro{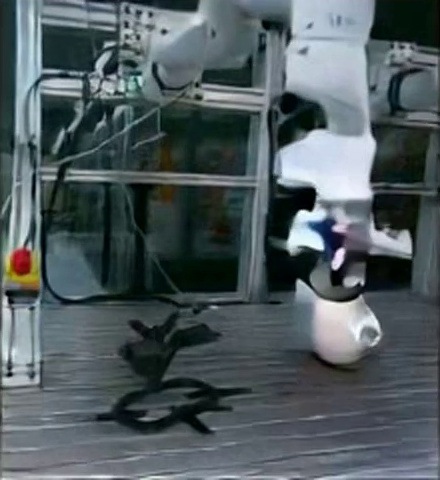} & \wro{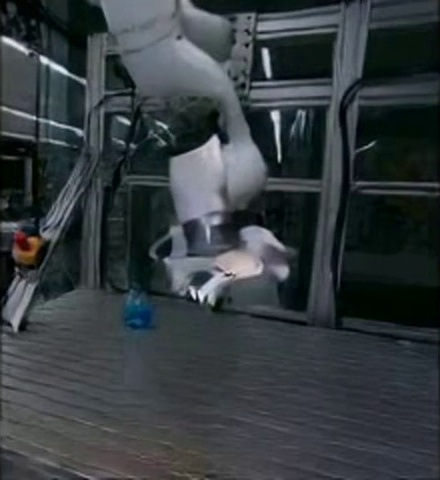}
\end{tabular}}
\caption{\textbf{Failure cases of the world model} (layout of \cref{fig:s_wm_real}, 1.5\,s after the last observed frame). (a) The gripper deforms and the mug appears twice. (b) The mug turns white and the gripper deforms. (c) The gripper is blurred and does not match its recorded pose.}
\label{fig:s_wm_fail}
\end{figure}

\section{Limitations and Future Work}
\label{sec:s_limits}

\textbf{A camera that moves during execution is the hardest case we test, and it leaves the most room to grow.} With the shaking camera, \method raises success several-fold on every real-robot task, yet more than half of its trials still fail (\cref{tab:s_real}). Robots whose cameras move with them, such as mobile manipulators and humanoids, see a new view at every step, so they stand to gain the most from consequences that every camera shares.

\textbf{\method needs only short rollouts, so it should grow stronger as video world models improve.} The teacher reads rollouts of 0.6\,s in simulation and 1.6\,s on the robot, each starting from an observed frame. Over such chunks, the predictions follow the recorded frames from the canonical camera and a novel view (Fig.~5, \cref{fig:s_wm_real}), although the model sometimes still deforms the gripper or the object (\cref{fig:s_wm_fail}). A world model that stays accurate over longer horizons would let the teacher judge longer actions.

\textbf{Future work.} The frozen critic judges any action from the state alone. It could therefore also guide the robot while it acts, and let it keep learning from its own practice.

\FloatBarrier

\end{document}